\documentclass{article} 
\usepackage{iclr2027_conference,times}

\usepackage{amsmath,amsfonts,bm}

\def\eqref#1{equation~\ref{#1}}

\def\1{\bm{1}}

\DeclareMathAlphabet{\mathsfit}{\encodingdefault}{\sfdefault}{m}{sl}
\SetMathAlphabet{\mathsfit}{bold}{\encodingdefault}{\sfdefault}{bx}{n}

\newcommand{\R}{\mathbb{R}}

\usepackage{hyperref}
\usepackage{url}
\usepackage{amsmath}
\usepackage{amssymb}
\usepackage{mathtools}
\usepackage{amsthm}
\usepackage{booktabs}
\usepackage{todonotes}
\usepackage{graphicx}
\usepackage{float}
\usepackage{adjustbox}
\usepackage{multirow}
\usepackage{wrapfig}
\usepackage{etoolbox}

\newsavebox{\tablebox}
\newcommand{\fitwidth}[1]{%
  \sbox{\tablebox}{#1}%
  \ifdim\wd\tablebox>\textwidth
    \resizebox{\textwidth}{!}{\usebox{\tablebox}}%
  \else
    \usebox{\tablebox}%
  \fi
}

\newtheorem{theorem}{Theorem}[section]
\newtheorem{proposition}[theorem]{Proposition}

\title{WeLD: Label-Free Distillation of Weak-Form Estimators for Physical World Models}

\author{Cedrique Shum-Tim \thanks{Equal contributions} \\
McGill University\\
Mila -- Quebec AI Institute\\
\And
Shayan Hajhashemi \textbf{$^*$}\\
McGill University\\
Mila -- Quebec AI Institute\\
\And
Satya Prakash $^{\dagger}$ \\
McGill University \\
\And
Amin Emad \thanks{Co-corresponding authors}\\
McGill University\\
Mila -- Quebec AI Institute\\
}

\iclrfinalcopy 
\begin{document}

\maketitle
\raggedbottom

\begin{abstract}
Physical world models must often adapt to unknown episode-specific dynamics such as wave speeds, diffusivity, or dispersion from sparse, noisy observations in order to predict how a new state will evolve. Supervised neural inverse maps require ground-truth labels and degrade on unseen initial conditions (ICs), whereas classical weak-form estimators require long windows and frequently become ill-conditioned or undefined on two noisy frames. We introduce \emph{Weak-form Label-free Distillation} (\textbf{WeLD}), which combines label-free full-trajectory weak-form distillation with scale-safe and, on periodic domains, exact translation-invariant harmonic weighting to extract transferable scalar PDE parameters from two noisy observations. Rather than rolling out in an abstract latent embedding, WeLD maps physical-field snapshots into explicit scalar PDE coefficients and forecasts directly in physical field space. WeLD significantly improves upon classical two-frame weak estimators across moderate-to-heavy-noise ($20\%$--$80\%$) world-model forecasting regimes, cutting frozen \texttt{FNO-FiLM} $H{=}500$ error by $5.3\%$--$38.3\%$ below \texttt{WENDy-IRLS} and $18.9\%$--$66.3\%$ below same-bank \texttt{Fourier-OLS} while improving explicit-solver usable coverage by $2.4$pp--$12.2$pp. WeLD also preserves accurate recovery under unseen ICs and coefficient distribution shifts where supervised \texttt{FNO} and \texttt{JEPA + Probe} collapse.
\end{abstract}

\section{Introduction}
\label{sec:intro}

\begin{figure*}[t]
  \centering
  \includegraphics[width=0.95\textwidth]{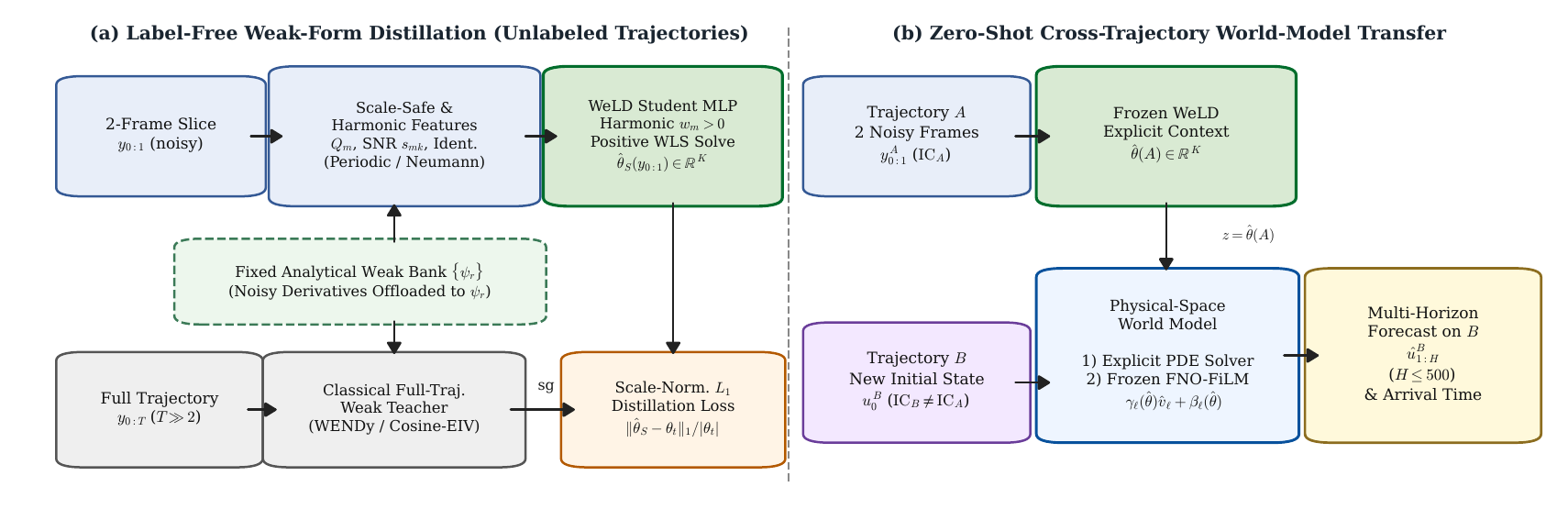}
  \caption{\textbf{WeLD for physical world modeling.} \textbf{(a)} On unlabeled physical-field trajectories, a classical full-trajectory weak teacher produces stop-gradient scalar PDE parameters $\theta_t \in \R^K$, distilling a two-frame student that maps scale-safe, harmonic-invariant ($Q_m$), bounded-SNR ($s_{mk}$), and identifiability features to strictly positive harmonic weights $w_m > 0$ inside an analytical WLS solve (no parameter-prior shrinkage). \textbf{(b)} At inference, frozen WeLD extracts explicit scalar parameters $\widehat{\theta}(A) \in \R^K$ from two noisy frames of $A$ to condition an explicit PDE solver or frozen \texttt{FNO-FiLM} operator on a distinct-IC Trajectory $B$ directly in physical field space ($\hat{u}_{1:H}^B$).}
  \label{fig:pipeline}
\end{figure*}

Forecasting the future evolution of a continuous physical system from a new initial state calls for a description of its dynamical parameters. In fluid transport, diffusion, wave propagation, and pattern formation, the system's parameters differ on an episodic basis and are often unlabelled. Consequently, a world model is faced with the challenge of the form: \emph{given two consecutive frames of the noisy field from trajectory $A$, when does enough transferable physical information exist to improve multi-horizon forecasts of the system's future evolution for another distinct initial condition $B$, and what kind of model allows for extracting the latter?}

Current approaches have identifiable gaps in this area. Supervised inverse maps and in-context models \citep{li2020fourier, goel2026pdeinvbench, seifner2026context} require labeled simulations and entangle dynamics with training initial condition (IC) geometry, degrading on out-of-distribution (OOD) ICs or OOD parameter regimes. On the other hand, classical weak-form solvers such as Weak SINDy \citep{messenger2021weak}, WENDy \citep{bortz2023direct}, and errors-in-variables (EIV) estimators \citep{soderstrom2007errors} do not require parameter labels and achieve sub-percent trajectory errors, but fail for two consecutive frames due to problems with high frequency test modes amplifying derivative noise, non-periodic test grids causing loss of translation symmetries, and indefinite noise covariance matrix due to subtraction in the strict EIV framework for up to $40\%$ of high-noise episodes. Conversely, training the black box context encoder end-to-end with a neural operator leads to memorizing the parameter prior.

We propose \textbf{Weak-form Label-free Distillation (WeLD)}, which distills full-trajectory weak estimation into a two-frame physical context module (Figure~\ref{fig:pipeline}). The teacher network assigns scalar partial differential equation (PDE) coefficients $\theta_t \in \R^K$ for unlabelled trajectories, while the student learns mode weights by solving analytical weighted least squares from unit-normalized two-frame weak moments. Following the Joint-Embedding Predictive Architecture (JEPA) principle \citep{lecun2022path, assran2023self} of aligning partial-context and full-target encoders, WeLD ensures observations and forecasts are in physical fields space, whereas the distilled context is in the scalar PDE parameter space. At test time, WeLD predicts the shared PDE coefficients $\widehat{\theta}(A)$ from two noisy samples of trajectory $A$. In predicting trajectory $B$ conditioned on a different IC, the predicted coefficients can be used as either the numerical PDE integrator's parameters or as the input to a frozen FNO-FiLM \citep{perez2018film, shen2026fnofilm}.

Our contributions are as follows: \textbf{(1)} we derive WeLD in parameter space, prove equivalency between weak-residual excess over full trajectory and teacher-agreement (Proposition~\ref{prop:loss}), prove positive weight-scale invariance, scalar convex-hull bound, OOD features under $b^c \mapsto \kappa b^c$ transformation, and \emph{periodic circular shift invariance} $\widehat{\theta}_S(\mathcal{S}_\delta y_{0:1}) = \widehat{\theta}_S(y_{0:1})$ (Proposition~\ref{prop:convex}); \textbf{(2)} in six tested 1D PDE systems, WeLD outperforms classical two-frame weak solvers in frozen \texttt{FNO-FiLM} forecasting, while robustly transferring to chaotic Kuramoto--Sivashinsky and coefficient-shifted OOD trajectories where neural inverse baselines fail; \textbf{(3)} oracle-weight ceilings, circular-shift tests, mode-weight profiles, and a 3-seed ablation identify \emph{harmonic invariance} as the principal driver of standalone accuracy, while Appendix~\ref{app:eb} characterizes optional teacher-calibrated Empirical-Bayes (EB) regularization as a complementary severe-ID variance stabilizer that can degrade parameter-shift extrapolation; and \textbf{(4)} WeLD matches supervised training of the same architecture and beats classical two-frame solvers by several orders of magnitude in test error reduction in clean OOD conditions  on 2D FitzHugh--Nagumo (Neumann, non-periodic) and unforced 2D Navier--Stokes (periodic, $\mathrm{Re}$).

\section{Related Work}
\label{sec:related}

\textbf{Weak-Form Identification and Errors-in-Variables.} Strong-form PDE discovery \citep{brunton2016discovering, rudy2017data} differentiates noisy measurements directly, amplifying grid noise. Weak-form (modulating-function) methods \citep{shinbrot1954analysis, gurevich2019robust, reinbold2020using, reinbold2021robust, messenger2021weak, tang2023weakident, messenger2024weakform} instead integrate the PDE against smooth test functions via integration by parts, shifting all derivatives analytically onto the test functions so each quadrature acts as a low-pass filter and yields a linear system $\mathbf{G}\theta \approx \mathbf{b}$ without differentiating corrupted data. Given active equation terms (e.g.\ from a denoised support selector such as UNIDE \citep{xie2026unide}), WENDy \citep{bortz2023direct, rummel2025wendy} applies iteratively reweighted least squares (IRLS) with a linearized residual covariance, while related works optimize test functions \citep{tran2026weak} or heuristic row weights \citep{cheng2025identification}. When measurement noise also corrupts the design matrix $G$, ordinary least squares suffers \emph{errors-in-variables (EIV) attenuation bias}, shrinking coefficients toward zero \citep{soderstrom2007errors}. Instrumental variables \citep{young1970instrumental, angrist1995split, schorsch2013instrumental, kuang2025instrumental, wanner2023higher} and noise-subtracted EIV estimators remove bias on long trajectories, yet covariance subtraction on two noisy frames frequently produces indefinite normal matrices ($23\%$--$40\%$ undefined), whereas WeLD's positive weights guarantee $100\%$ well-posed solves.

\textbf{Amortized Inverse Maps, JEPAs, and Conditioned Neural Operators.} Supervised inverse operators \citep{kamyab2022deep, karumuri2024learning, goel2026pdeinvbench} and in-context equation models \citep{d2024odeformer, berghaus2024foundation, seifner2026context} rely on labeled simulations to amortize parameter inference. Self-supervised JEPAs \citep{lecun2022path, assran2023self, assran2025v, qu2026representation} align context and target representations in an abstract latent space without labels, but these latents still entangle dynamics with IC geometry. Fourier Neural Operators (FNO; \citealt{li2020fourier}), bundled pushforward rollouts \citep{brandstetter2022message}, and Feature-wise Linear Modulation (FNO-FiLM; \citealt{perez2018film, shen2026fnofilm}) are neural forward surrogates that accurately forecast physical fields given episode parameters.

\section{Method: Label-Free Distillation}
\label{sec:method}

\subsection{Representation Spaces and Multi-Term Two-Frame Weak Formulation}
\label{sec:weak-form}

For this problem, we observe discretized spatiotemporal fields in physical space ($y_t \in \R^{N_x}$ in 1D; $y_t \in \R^{2\times N_x\times N_y}$ in 2D) corrupted by additive zero-mean Gaussian noise. Each episode obeys a PDE on an active support of $K$ spatial operators with unknown \emph{scalar} episode parameters $\theta^\star \in \R^K$ ($K \in \{1,2,3\}$ in 1D; $K=1$ in 2D):
\begin{equation}
  \partial_t u + r_0(u, v) = \sum_{k=1}^{K} \theta_k^\star \mathcal{D}_k(u, v),
  \label{eq:general-pde}
\end{equation}
where $r_0$ is any known parameter-free reaction or nonlocal advection term ($r_0 \equiv 0$ in 1D; $r_0 = u^3 - u + v + k$ in 2D FitzHugh--Nagumo; $r_0 = \nabla\cdot(\mathbf{u}\omega)$ with $\mathbf{u} = \nabla^\perp(-\Delta)^{-1}\omega$ in 2D Navier--Stokes) and each $\mathcal{D}_k$ is a divergence-form operator ($\partial_x^{d_k} f_k(u)$ or $\Delta u$). Given two consecutive noisy field samples $y_{0:1}^A$ of Trajectory $A$ ($\Delta t = t_1 - t_0$), a world model must forecast $H$ future physical-field frames $\hat{u}_{1:H}^B$ of a distinct-IC Trajectory $B$ ($u_0^B \ne u_0^A$) sharing true $\theta^\star$. Observations $y_t$ and forecasts $\hat{u}_{1:H}^B$ remain in physical field space, while the distilled context $\widehat{\theta}(A) \in \R^K$ lives in an scalar PDE coefficient space.

Projecting Eq.~\ref{eq:general-pde} onto $R$ smooth spatial test functions $\{\psi_r\}_{r=1}^R$ that satisfy the boundary conditions, integrating over $[t_0, t_1]$ with the trapezoidal rule, and integrating by parts shifts each spatial derivative onto its analytical adjoint $\mathcal{D}_k^\dagger \psi_r = (-1)^{d_k}\partial^{d_k}_{x} \psi_r$ with boundary terms vanishing under periodic or Neumann BCs, giving $G^c \theta \approx b^c$ ($b^c \in \R^R$, $G^c \in \R^{R\times K}$):
\begin{equation}
  b_r^c = \langle \psi_r, y_1 - y_0 \rangle_h + \frac{\Delta t}{2}\langle \psi_r, \widetilde{r}_0(y_0) + \widetilde{r}_0(y_1) \rangle_h, \qquad
  G_{rk}^c = \frac{\Delta t}{2}\langle \mathcal{D}_k^\dagger \psi_r, f_k(y_0) + f_k(y_1) \rangle_h,
  \label{eq:two-frame}
\end{equation}
using conservative fluxes ($\frac{1}{2}\partial_x(u^2) = u u_x$, $\frac{1}{3}\partial_x(u^3) = u^2 u_x$) so no noisy spatial finite differences are taken. We estimate observation noise std $\widehat{\sigma}$ blindly from high-pass spatial contrasts via normalized median absolute deviation (MAD) and apply Hermite debiasing $\widetilde{y^3} = y^3 - 3\widehat{\sigma}_u^2 y$ to cubic reactions. On periodic 2D Navier--Stokes, the odd wavenumber parity of Biot--Savart yields $\mathbb{E}[\mathbf{u}(\epsilon)\epsilon] \equiv 0$ identically. On 1D periodic domains ($N_x=128$), $\{\psi_r\}$ consists of $M=24$ real Fourier cosine/sine pairs ($R=2M=48$) on active supports supplied once per trajectory by a fixed pretrained two-frame selector (\texttt{UNIDE-2F}; \citealt{xie2026unide}) shared identically across all 1D baselines. This isolates the evaluation to parameter inference and transfer. On 2D Neumann domains of FitzHugh--Nagumo, $\{\psi_r\}$ comprises $R=18$ discrete-Laplacian cosine modes ($0 < m^2+n^2 \le 17$) for $\theta^\star = D_u$. On 2D periodic domains of Navier--Stokes, $\{\psi_r\}$ comprises $M=36$ half-plane cosine/sine wavevector pairs ($1 \le m_x^2 + m_y^2 \le 25$, $R=72$) for kinematic viscosity $\theta^\star = \nu$.

\subsection{Label-Free Full-Trajectory Teachers and the JEPA Correspondence}
\label{sec:teachers}

During offline training on unlabeled trajectories $y_{0:T}$ ($T \gg 2$), WeLD mirrors the three-part JEPA structure while replacing the latent target space with explicit physics: the two-frame student acts as the \emph{context encoder} ($y_{0:1} \mapsto \widehat{\theta}_S \in \R^K$), a frozen classical full-trajectory weak estimator acts as the \emph{target encoder} ($y_{0:T} \mapsto \theta_t \in \R^K$), and the downstream world model acts as the \emph{predictor} rolling out $(u_0^B, \widehat{\theta}_S(A)) \mapsto \hat{u}_{1:H}^B$ directly in physical field space. Using space--time test functions $\phi_r(t,x) = \eta_r(t)\psi_r(x)$ with compact temporal bumps $\eta_r(t) = (1-s_r(t)^2)_+^p$, the teacher builds an overdetermined system $G^t\theta \approx b^t$ ($R_t \gg K$) and solves it via \texttt{WENDy-IRLS} \citep{bortz2023direct} or full-trajectory \texttt{Cosine-EIV} to emit a detached target $\theta_t$. Proposition~\ref{prop:loss} shows that matching $\theta_t$ directly minimizes full-trajectory weak-residual excess. To resist heavy-tailed teacher outliers and balance multi-scale PDE coefficients, we minimize the detached scale-normalized $L_1$ loss $\mathcal{L}_{\mathrm{WeLD}}(\omega) = \frac{1}{|\mathcal{B}|}\sum_{i\in\mathcal{B}} \frac{1}{|A_i|}\sum_{k\in A_i} |\widehat{\theta}_{S,ik}(\omega) - \operatorname{sg}(\theta_{t,ik})| / \max(|\operatorname{sg}(\theta_{t,ik})|, \theta_{\min})$. We hold $\{\psi_r\}$ fixed because jointly training test functions under student--teacher agreement induces correlated-bias collapse with $3\times$--$6\times$ worse error (Appendix~\ref{app:learned-bank}).

\subsection{Scale-Safe and Translation-Invariant Harmonic WeLD Student}
\label{sec:student}

On two noisy frames, spatial modes vary widely in signal-to-noise ratios and discretization errors since high wavenumbers amplify $p$-th derivative noise as $k^p$, while low modes can suffer $O(\Delta t^2)$ quadrature bias or weak excitation depending on the state. WeLD therefore predicts strictly positive row weights $w = \operatorname{softplus}(f_\omega(z^c)) \in \R_+^R$ and solves the weighted normal equations using \emph{unscaled} physical $(b^c, G^c)$:
\begin{equation}
     \widehat{\theta}_S(w) = \bigl((G^c)^\top \operatorname{diag}(w) G^c + \lambda_{\mathrm{reg}} s_G \mathrm{I}_K\bigr)^{-1} (G^c)^\top \operatorname{diag}(w) b^c,
    \label{eq:student-solve}
\end{equation}

where $s_G$ scales $\lambda_{\mathrm{reg}}=10^{-12}$ to the mean diagonal of the column-normalized Gram matrix. To achieve both scale-safe OOD generalization and exact translation invariance on periodic domains without prior shrinkage, WeLD constructs $z^c$ from four bounded, dimensionless building blocks (all standardized using training-only statistics):

\textbf{(1) Scale-Safe Unit-Shape Normalization (\texttt{V0}).} We normalize weak targets, columns of $G^c$, uniform-OLS residuals $e^c = G^c\widehat{\theta}_{\mathrm{unif}} - b^c$, and mode amplitudes $a^c$ to unit $L_2$ norm:
\begin{equation}
  \hat{b}^c = \frac{b^c}{\|b^c\|_2 + \varepsilon}, \quad
  \hat{G}_{:,k}^c = \frac{G_{:,k}^c}{\|G_{:,k}^c\|_2 + \varepsilon}, \quad
  \hat{e}^c = \frac{G^c\widehat{\theta}_{\mathrm{unif}} - b^c}{\|b^c\|_2 + \varepsilon}, \quad
  \hat{a}^c = \frac{a^c}{\|a^c\|_2 + \varepsilon},
  \label{eq:unit-shape}
\end{equation}
retaining physical magnitudes exclusively inside Eq.~\eqref{eq:student-solve}.

\textbf{(2) Bounded Regressor SNR Features (\texttt{V1}).} Propagating the blind MAD noise estimate $\widehat{\sigma}$ analytically through the weak operators yields per-row regressor variances $\widehat{\operatorname{Var}}(G_{rk}^c)$ (Appendix~\ref{app:arch}). On periodic domains, we sum signal energy and noise variance across each $(\cos, \sin)$ pair to form bounded, dimensionless reliability scores strictly independent of $b^c$:
\begin{equation}
  q_{mk} = \frac{(G_{m,\cos,k}^c)^2 + (G_{m,\sin,k}^c)^2}{\widehat{\operatorname{Var}}(G_{m,\cos,k}^c) + \widehat{\operatorname{Var}}(G_{m,\sin,k}^c) + \varepsilon}, \qquad
  s_{mk} = \frac{q_{mk}}{1 + q_{mk}} \in [0, 1),
  \label{eq:snr-feat}
\end{equation}
with per-row $q_{rk} = (G_{rk}^c)^2 / (\widehat{\operatorname{Var}}(G_{rk}^c) + \varepsilon)$ on Neumann domains.

\textbf{(3) Periodic Harmonic-Pair Weight Sharing and Phase-Invariant Features (\texttt{V2}).} Feeding signed $(\cos, \sin)$ rows directly into $f_\omega$ (as in \texttt{V0}) exposes the student to arbitrary Fourier phase, allowing it to assign unequal weights to the cosine and sine rows of the same wavevector $\mathbf{k}_m$. On periodic domains ($R=2M$ cosine/sine pairs), WeLD enforces shared harmonic weights $w_{m,\cos} = w_{m,\sin} = w_m > 0$ ($m=1,\dots,M$) and replaces signed rows in $z^c$ with the upper triangle of each $2\times (1+K)$ harmonic block Gram matrix $Q_m = M_m^\top M_m$, where $M_m = [\hat{b}_{m}^c, \hat{G}_{m,:}^c] \in \R^{2\times(1+K)}$, together with harmonic magnitudes $(\|\hat{b}_m^c\|_2, \|\hat{G}_{m,k}^c\|_2, \|\hat{e}_m^c\|_2, \hat{a}_m^c)$. On non-periodic Neumann domains (\texttt{RD-FHN}), where discrete cosine modes lack quadrature sine partners, harmonic pairing is automatically omitted and Eq.~\eqref{eq:unit-shape} is retained directly.

\textbf{(4) Gram-Leverage Identifiability Features (\texttt{V3}).} From the normalized Gram matrix $\widetilde{H} = (\hat{G}^c)^\top \hat{G}^c \in \R^{K\times K}$, we append bounded summaries of multi-term conditioning---sorted normalized eigenvalues $\lambda_j(\widetilde{H})/K$, bounded log-condition number $\log(1+\kappa)/(1+\log(1+\kappa))$, off-diagonal correlations $|\widetilde{H}_{jk}|$, per-harmonic (or per-row) Gram leverage $\ell_m = \frac{1}{K}\operatorname{tr}(\hat{G}_m^c (\widetilde{H}+10^{-3}\mathrm{I}_K)^{-1}(\hat{G}_m^c)^\top)$, column-summed bounded SNR, and normalized derivative orders $d_k/4$---all bounded in $[0,1]$ and independent of $b^c$.

Our final \textbf{WeLD} student (\texttt{V5}) combines all four above blocks and is trained with the detached scale-normalized $L_1$ distillation loss $\mathcal{L}_{\mathrm{WeLD}}$ of Section~\ref{sec:teachers}. We also evaluate auxiliary training-objective regularizers during development, which are reported in the ablation study (Appendix~\ref{app:ablation}).

\subsection{Physical-Space World Models: Frozen \texttt{FNO-FiLM} and Label-Free \texttt{WeLD-EB}}
\label{sec:world-model}

Given $\widehat{\theta}(A) \in \R^K$ inferred from Trajectory $A$, we condition two physical-space forecasters on clean $u_0^B \mapsto \hat{u}_{1:H}^B$: (1) an \textbf{Explicit PDE Integrator} ETDRK2 \citealt{cox2002exponential}, and (2) a \textbf{Frozen Teacher-Conditioned \texttt{FNO-FiLM}} \citep{shen2026fnofilm, brandstetter2022message} trained once per 1D family strictly on unlabeled trajectories using 501-frame teacher targets $z = \theta_t$. Standardized $\tilde{z}$ enters via input concatenation and per-layer pre-activation FiLM $\tilde{v}_\ell = \gamma_\ell(\tilde{z})\odot\hat{v}_\ell + \beta_\ell(\tilde{z})$ inside the Fourier layers before decoding back to physical field snapshots $\hat{u}_{t+1:t+25}$ (Appendix~\ref{app:arch}). At test time, \texttt{FNO-FiLM} is frozen and only $z = \widehat{\theta}(A)$ is swapped across estimators.

In Appendix~\ref{app:eb}, we additionally evaluate optional label-free teacher-calibrated EB shrinkage (\texttt{+EB}) applied identically across all weak and neural baselines to quantify its complementary variance stabilization under in-distribution noise alongside its extrapolation bias under parameter shifts.

\section{Experimental Setup}
\label{sec:setup}

\subsection{Physical Systems, Inferred Scalar Parameters, and Evaluation Splits}
\label{sec:setup-systems}

\begin{table}[t]
    \caption{\textbf{Physical PDE systems and inferred scalar parameters.} All 1D benchmarks use periodic grids ($N_x{=}128$, $501$ frames, random 5-mode Fourier ICs); 2D FitzHugh--Nagumo uses Neumann boundaries on $[-1,1]^2$ ($128^2$, $99$ frames); unforced 2D Navier--Stokes uses periodic $(0,1)^2$ ($64^2$, $64$ frames over $3\text{s}$).}
    \label{tab:systems}
    \centering
    \setlength{\tabcolsep}{2.8pt}
    \renewcommand{\arraystretch}{0.95}
    \fitwidth{%
        \begin{tabular}{@{}llll@{}}
            \toprule
            System (Acronym) & Governing PDE &Inferred Scalar $\theta^\star$ ($K$) \\
            \midrule
            Advection (Adv.) & $u_t = a u_x$ & $a \in \pm(0.05,1)$ ($K{=}1$) \\
            Diffusion (Diff.) & $u_t = \nu u_{xx}$ & $\nu \in (0.003,0.015)$ ($K{=}1$) \\
            Adv.--Diff. & $u_t = a u_x + \nu u_{xx}$ & $a \in (-0.5,-0.1)$, $\nu \in (.003,.012)$ ($K{=}2$) \\
            Burgers (BE) & $u_t = -b u u_x + \nu u_{xx}$ & $b \in (0.1,0.5)$, $\nu \in (.001,.005)$ ($K{=}2$) \\
            Korteweg–De Vries (KdV) & $u_t = c u u_x + d u_{xxx} + e u_{xxxx}$ & $c \in (-8,-2)$, $d \in (-2,-0.5)$, $e{=}{-}0.125$ ($3$) \\
            Kuramoto Sivashinsky (KS) & $u_t = -b u u_x + \alpha u_{xx} + \beta u_{xxxx}$ & $b \in (1,4)$, $\alpha \in (-1.2,-.5)$, $\beta \in (-.8,-.4)$ ($3$) \\
            \midrule
            2D FitzHugh--Nagumo & $u_t = D_u\Delta u + u - u^3 - k - v$ & Activator $D_u \in [.022,.464]$ ($K{=}1$) \\
            \quad (FHN) & $v_t = D_v\Delta v + u - v$ & \quad given known $(D_v, k)$ and noisy $(u,v)$ \\
            2D Navier--Stokes & $\omega_t + \mathbf{u}\cdot\nabla\omega = \nu\Delta\omega$ & Kinematic viscosity $\nu \in [10^{-4},10^{-2}]$ ($K{=}1$) \\
            \quad (NS) & $\Delta\psi = -\omega,\;\mathbf{u}=(\psi_y,-\psi_x)$ & \quad ($\mathrm{Re} = 0.8/\nu \in [80, 8{,}000]$) \\
            \bottomrule
        \end{tabular}%
    }
\end{table}

We evaluate across eight PDE systems spanning linear transport, diffusion, nonlinear shocks, dispersive waves, chaos, 2D reaction--diffusion pattern formation, and 2D incompressible vortex dynamics (Table~\ref{tab:systems}). In every system, $\theta^\star \in \R^K$ is a vector of \emph{constant scalar PDE coefficients} per episode, while initial conditions $u_0$ vary across trajectories. Noisy trajectories add i.i.d.\ Gaussian noise with std $\sigma \cdot \operatorname{RMS}(u_{\mathrm{clean}})$ for $\sigma$ noise level; weak estimators estimate $\widehat{\sigma}$ blindly at test time. For \emph{cross-trajectory transfer} ($A[0{:}2] \to B[0{:}H]$), each test trajectory $B$ is paired 1-to-1 with a distinct-IC trajectory $A$ sharing identical $\theta^\star$ ($\|u_0^A - u_0^B\|_2 > 0$). In \textbf{1D PDEs}, we evaluate: (i) \emph{In-Distribution (ID)} random trajectory pairs; (ii) \emph{OOD Coefficient Extrapolation}; and (iii) \emph{Fresh Extreme-OOD} newly simulated pairs at $1.45\times$--$2.10\times$ above benchmark ceilings. In \textbf{FHN}, we evaluate: (i) \emph{Clean Seen-IC Test}, \emph{Clean OOD} and \emph{Corner-Extreme} pairs in held-out $D_u$; (ii) \emph{5-Fold Leave-One-IC-Out (\texttt{LOIO})}, separating zero-shot unseen-IC generalization from 50-epoch unlabeled adaptation; and (iii) a \emph{Noisy 2D Sweep}. In \textbf{NS}, we evaluate: (i) \emph{ID}, \emph{OOD-Mid}, and \emph{OOD-Extreme}; (ii) \emph{5-Fold \texttt{LOIO}} across five distinct fluid-flow IC topologies (Gaussian random fields, double shear layers, elliptical vortex dipoles, Taylor--Green lattices, and Lamb--Oseen vortex clusters); and (iii) a \emph{Noisy 2D Sweep}. The 1D systems follow the setup from \cite{xie2026unide}, the 2D systems follow the setup from \texttt{PDEInvBench} \cite{takamoto2022pdebench, goel2026pdeinvbench}.

\subsection{Compared Estimators, Metrics, and Statistical Protocol}
\label{sec:setup-baselines}

Throughout our testing, we compare the following methods. \textbf{Training Prior (0 obs.)} ignores $A$ and outputs the training set mean. \textbf{Unconditioned FNO} is FNO-FiLM without FiLM conditioning. Among classical weak solvers: \textbf{Fourier-OLS} and \textbf{Uniform Cosine-OLS} run unweighted OLS on WeLD's exact test bank; \textbf{WENDy-IRLS} applies IRLS covariance weighting over localized polynomial bumps \citep{bortz2023direct}; \textbf{Cosine-GLS} runs one-step feasible GLS on the Fourier/cosine bank; and \textbf{Cosine-EIV} subtracts estimated regressor noise covariance from $G^\top W G$ (reported as \emph{strict} when indefinite matrices are undefined, or \emph{fallback} to GLS). For WeLD, we evaluate our final method \textbf{WeLD} (\texttt{V5}), the un-tied \textbf{WeLD (\texttt{V0})} ablation baseline, and all intermediate variants alongside the full-trajectory teacher ceiling. Across the entire 1D and 2D suite, we also train two neural inverse baselines at each split and noise level: (1) \textbf{FNO} \citep{goel2026pdeinvbench}, a 4-layer FNO with strong-form finite-difference channels trained on ground-truth $\theta^\star$; and (2) \textbf{JEPA + Probe} \citep{qu2026representation}, a 4-stage spatiotemporal ConvNeXt pretrained via VICReg followed by a supervised linear probe fit to $\theta^\star$. In 1D \texttt{FNO-FiLM}, we also compare \textbf{End-to-End 2f-CNN + FNO-FiLM}, a 4-block periodic dilated ResNet conditioning \texttt{FNO-FiLM} at test noise $\sigma$.

All rollouts are scored in physical field space against clean $u^B$: (1) \textbf{Defined Rate (\texttt{Def\%})} is the fraction yielding finite, valid parameters; (2) \textbf{Usable Forecast Coverage (\texttt{Cov500})} is the fraction defined on $A$ and completing $H$ steps on $B$ without divergence ($\max_x|u| < 100$); (3) \textbf{Trajectory Relative $L_2$ (\%)} is $100\|\hat{u}_{1:H}^B - u_{1:H}^B\|_2/\|u_{1:H}^B\|_2$ over $H$, summarized over the \emph{common-usable intersection} of always-defined methods to prevent survivorship bias; (4) \textbf{Virtual-Sensor Peak Arrival Error (\texttt{Arr\%})}; and (5) \textbf{Parameter Relative Error} defined as $100|\widehat{\theta}_k - \theta_k^\star|/|\theta_k^\star|$, median or mean absolute relative error (MARE).

\begin{figure*}[t]
  \centering
  \includegraphics[width=\textwidth]{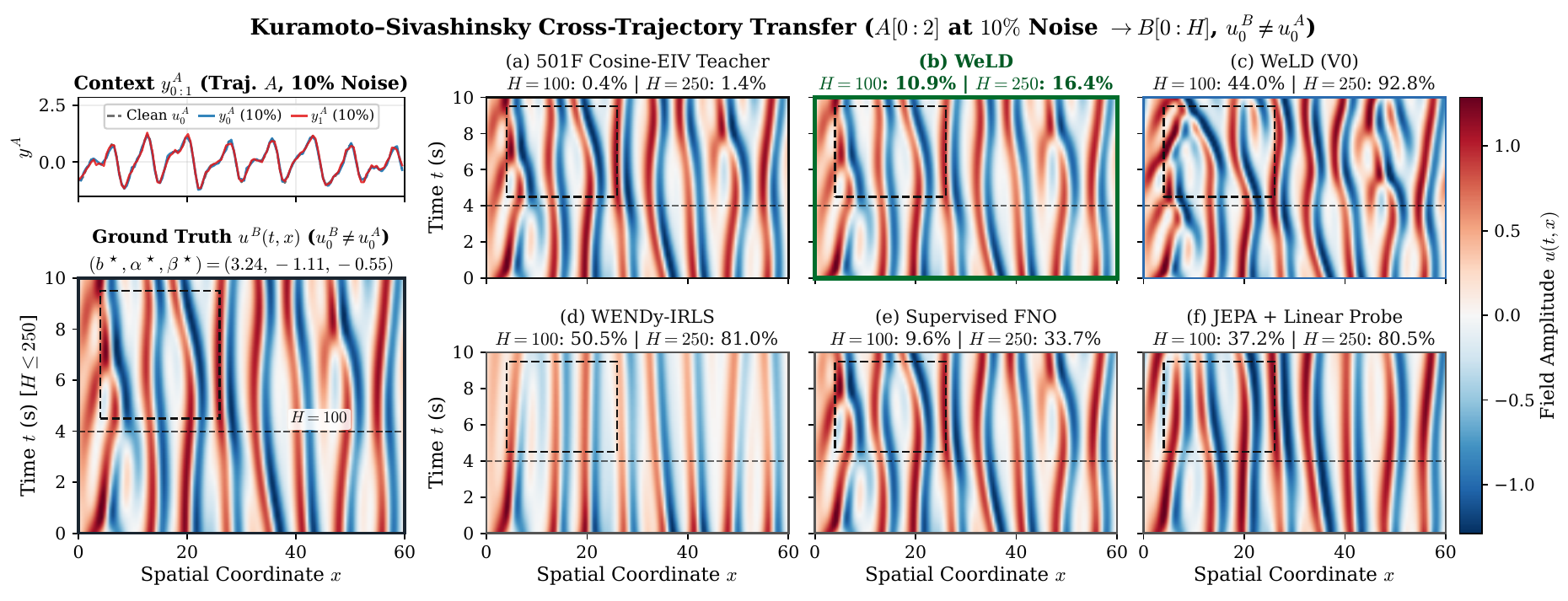}
  \caption{\textbf{Chaotic Kuramoto--Sivashinsky cross-trajectory transfer at $10\%$ noise ($A[0{:}2] \to B[0{:}250]$).} \textbf{Left:} Two noisy frames from $A$ and clean ground-truth unseen Trajectory $B$. \textbf{Right:} \texttt{WeLD} is able to recreate the chaotic wave bifurcation (dashed box) where \texttt{WeLD (V0)}, \texttt{WENDy-IRLS}, \texttt{FNO}, and \texttt{JEPA + Probe} lose phase coherence or amplitude.}
  \label{fig:ks_showcase}
\end{figure*}

\section{Results}
\label{sec:results}

\begin{figure*}[t]
  \centering
  \includegraphics[width=\textwidth]{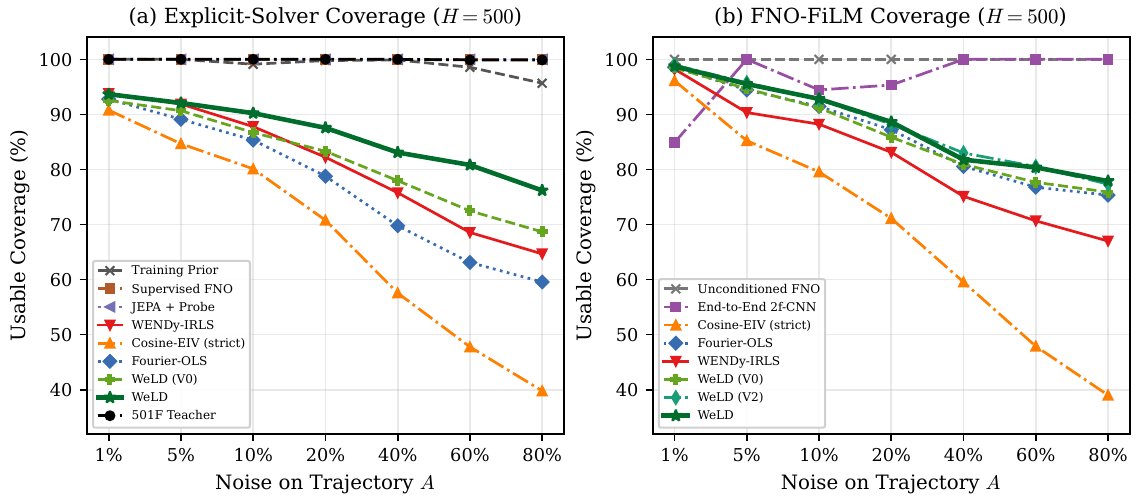}
  \caption{\textbf{1D explicit-solver and frozen \texttt{FNO-FiLM} neural world-model cross-trajectory transfer ($A[0{:}2] \to B[0{:}H]$).} \textbf{(a)} \texttt{WeLD} maintints the highest weak-form usable coverage across $10\%$--$80\%$ noise. \textbf{(b)} Similar behaviour can be seen in the \texttt{FNO-FiLM} world model.}
  \label{fig:stage12}
\end{figure*}

\subsection{Explicit Physical-Solver Transfer and Prior Crossover}
\label{sec:stage1}

Figure~\ref{fig:stage12}a and Appendix Table~\ref{tab:app_stage1_full} evaluate $A[0{:}2] \to B[0{:}H]$ via the exact 1D numerical PDE integrator. Figure~\ref{fig:ks_showcase} illustrates an example on $10\%$-noisy chaotic Kuramoto--Sivashinsky transfer episode. Here, the methods are given two noisy frames of Trajectory $A$, infers the system parameters, and forward solves those inferred parameters with the IC from Trajectory $B$. \texttt{WeLD} tracks chaotic crest splitting and phase evolution on unseen Trajectory $B$ with $10.9\%$ $H{=}100$ and $16.4\%$ $H{=}250$ rollout $L_2$, cutting $H{=}250$ forecast error $5.7\times$ below \texttt{WeLD (V0)}, $4.9\times$ below \texttt{WENDy-IRLS}, $2.1\times$ below \texttt{FNO}, and $4.9\times$ below \texttt{JEPA + Probe}.

\begin{wraptable}{R}{7cm} 
    \vspace{-30pt}
    \caption{\textbf{1D frozen \texttt{FNO-FiLM} world-model transfer ($A[0{:}2] \to B[0{:}H]$).} Per-family $H{=}100$ median $L_2$ (\%) at $40\%$ ID and $10\%$ OOD.}
    \label{tab:stage2_fnofilm}
    \footnotesize
        \begin{tabular*}{7cm}{@{}lcccccc@{}}
            \toprule
             & WENDy-IRLS & WeLD (\texttt{V0}) & \textbf{WeLD} \\
            \midrule
            \multicolumn{7}{@{}l}{\textit{In-Distribution, $40\%$ Noise}} \\
            Adv. & \textbf{120.8} & 124 & 126\\
            Diff. & 21.4 & 16.0 & \textbf{10.7}\\
            Adv.-Diff. & \textbf{26.6} & 27.9 & \textbf{26.6}\\
            BE & 35.5 & 31.0 & \textbf{26.0}\\
            KdV & 642 & 286 & \textbf{211}\\
            KS & 241 & 251 & \textbf{177}\\
            \midrule
            \multicolumn{7}{@{}l}{\textit{OOD Coefficient Extrapolation, $10\%$ Noise}} \\
            Adv. & 128 & \textbf{126} & 127\\
            Diff. & 5.0 & \textbf{4.0} & 5.7\\
            Adv.-Diff. & 16.8 & 17.4 & \textbf{16.6}\\
            BE & \textbf{8.7} & 9.6 & 9.8\\
            KdV & 638 & 281 & \textbf{161}\\
            KS & 167 & 150 & \textbf{140}\\
            \bottomrule
        \end{tabular*}
\end{wraptable}

Pooled across all six 1D families (Appendix Figure~\ref{fig:stage1_full}, Table~\ref{tab:app_stage1_full}), \textbf{WeLD} delivers the highest explicit-solver usable coverage of any two-frame weak estimator from $10\%$ through $80\%$ noise, rescuing $10$pp--$36$pp of episodes over strict \textbf{Cosine-EIV}. In-distribution, \textbf{WeLD} significantly outperforms \texttt{Fourier-OLS} across $0\%$ and $10\%$--$80\%$ noise, significantly beats \textbf{WENDy-IRLS} at $H{=}100$ under $20\%$ and $40\%$ noise, and beats \textbf{WeLD} \texttt{V0}. On $10\%$ OOD coefficient extrapolation, \textbf{FNO} and \textbf{JEPA + Probe} collapse toward the training prior, whereas \textbf{WeLD} achieves the highest weak-form coverage and lowest 4-target-PDE OOD parameter error. Distilling WeLD from \textbf{501F WENDy-IRLS} vs.\ \textbf{501F Cosine-EIV} teachers yields statistically indistinguishable students across all splits (every paired $95\%$ CI straddles $0\%$).

\subsection{1D Frozen \texttt{FNO-FiLM} World Model Conditioning}
\label{sec:stage2}

Conditioning \texttt{FNO-FiLM} on unlabeled 501-frame teacher targets cuts validation $H=100$ error $8\times$--$122\times$ vs.\ \texttt{Unconditioned FNO} (Appendix~\ref{app:arch}). Freezing \texttt{FNO-FiLM} and swapping only the two-frame estimator at test time (Figure~\ref{fig:stage12}b, Appendix Table~\ref{tab:app_stage2_full}), \textbf{WeLD} yields dramatic, statistically significant improvements over every classical two-frame weak solver and \textbf{WeLD} \texttt{V0} across moderate-to-heavy noise:
\begin{itemize}
  \item At moderate-to-heavy ID noise ($20\%$--$80\%$), \textbf{WeLD} achieves the highest weak-form coverage and significantly cuts $H{=}500$ forecast error across every level. Per-family inspection at $40\%$ ID (Table~\ref{tab:stage2_fnofilm}) confirms gains on Diff., BE, KdV, and KS.
  \item Conditioning frozen \texttt{FNO-FiLM} on \textbf{FNO} or \textbf{JEPA + Probe} trails \textbf{WeLD} by $\sim 50\times$ at $0\%$, $\sim 1.9\times$ at $10\%$ ID, and $>2.3\times$ on $10\%$ OOD. While \textbf{End-to-End 2f-CNN} achieves strong ID forecasts by memorizing the training prior, it suffers $100\%$ blow-up on OOD Adv. and $3.8\times$ worse OOD Adv.--Diff.. Under \emph{Fresh Extreme-OOD}, \textbf{WeLD} delivers the lowest \texttt{FNO-FiLM} $H{=}500$ error across $10\%$--$40\%$ noise.
\end{itemize}
At ID noise $\ge 20\%$, fourth-order KdV/KS variance still pushes unshrunk \texttt{FNO-FiLM} error above the training prior (Appendix~\ref{app:eb}), applying optional teacher-calibrated EB shrinkage (\texttt{+EB}) lifts ID coverage to $99.9\%$--$100\%$ and lowers $40\%$ ID error to $43.7\%$ (equalizing \textbf{WeLD+EB} with classical weak \texttt{+EB} solvers), at the cost of inflating $10\%$ OOD \texttt{FNO-FiLM} error and Extreme-OOD parameter error $3.5\times$--$6\times$.

\subsection{2D Reaction--Diffusion Transfer and Unseen ICs}
\label{sec:stage45}

\begin{figure*}[t]
  \centering
  \includegraphics[width=\textwidth]{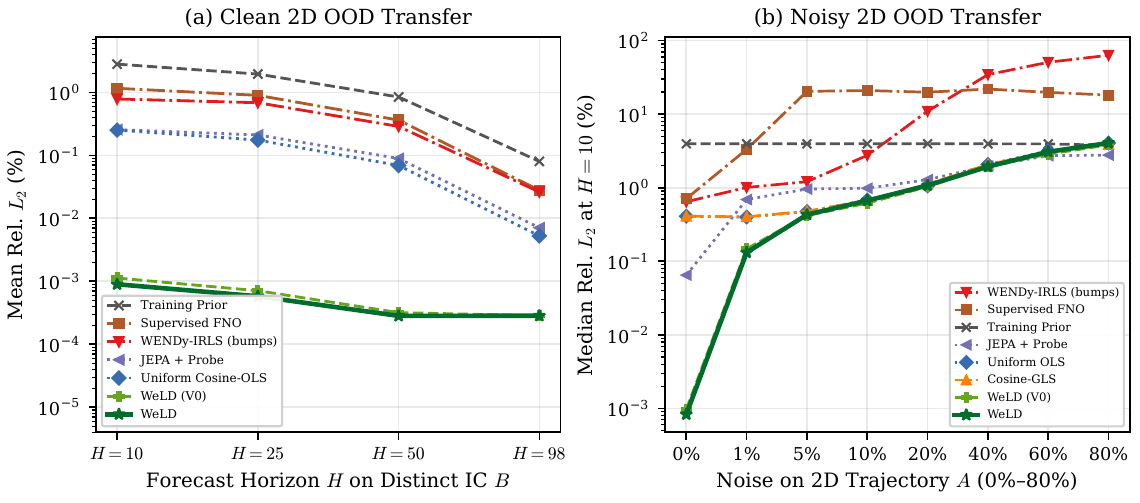}
  \caption{\textbf{2D FitzHugh--Nagumo cross-IC transfer ($\mathrm{IC}_A[0{:}2] \to \mathrm{IC}_B[0{:}H]$).} \textbf{(a)} Clean OOD transfer shows $280\times$--$1{,}290\times$ lower forecast error for \texttt{WeLD} over other methods. \textbf{(b)} OOD noise sweep transfer shows \texttt{FNO} and \texttt{WENDy-IRLS} degrade sharply, while \texttt{WeLD} tracks better.}
  \label{fig:rd2d_2}
\end{figure*}

Figure~\ref{fig:rd2d_2} and Table~\ref{tab:app_rd2d_noisy} evaluate cross-trajectory transfer ($A[0{:}2] \to B[0{:}H]$) for FHN using two transient frames ($t=0.10\text{s}$). Since the homogeneous Neumann boundary condition uses only the cosine eigenfunctions and not the sine, WeLD does not pair harmonics and instead uses a scale-safe \texttt{unit\_shape}, Laplacian-MAD SNR, and Gram-leverage features. On \texttt{Clean Seen-IC} and \texttt{OOD} splits, \texttt{WeLD} matches supervised training of the same architecture but achieves forecast error $280\times$--$1{,}290\times$ below \textbf{Uniform OLS}, \textbf{JEPA + Probe}, \textbf{WENDy-IRLS}, and \textbf{FNO}. In the low-diffusivity \texttt{Corner-Extreme} case, the clamp blows up \textbf{FNO} and \textbf{JEPA + Probe} errors; and \texttt{WENDy-IRLS} incurs $0.980\%$, whereas \texttt{WeLD} stays at $0.038\%$ $H{=}10$ $L_2$. Across 5-fold \texttt{LOIO}, \textbf{FNO} and \textbf{JEPA + Probe} are severely degraded, whereas zero-shot \textbf{WeLD} remains $100\%$ diffusive, and 50 epochs of \emph{unlabeled adaptation} cut error in half. Across the entire noise range (Appendix Figure~\ref{fig:rd2d}c; Appendix Table~\ref{tab:app_rd2d_noisy}), \textbf{FNO} and \textbf{WENDy-IRLS} degrade rapidly, while \texttt{WeLD} \texttt{V0} is better than \textbf{Uniform OLS} at \emph{all} noise levels for both ID and OOD, and actually edges out \texttt{JEPA + Probe}.

\subsection{Unforced 2D Navier--Stokes Transfer and Fluid-IC Generalization}
\label{sec:ns2d}

\begin{figure*}[t]
  \centering
  \includegraphics[width=0.9\textwidth]{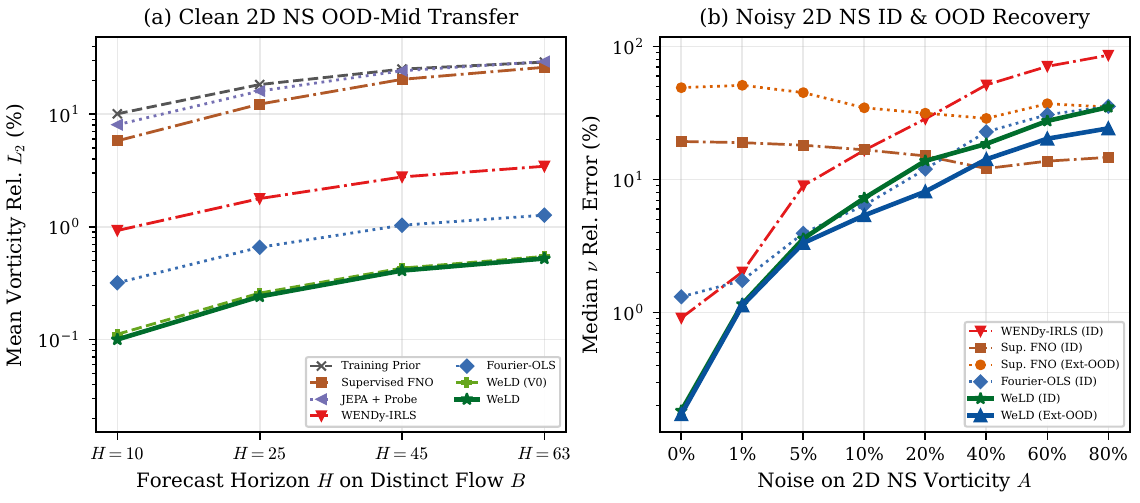}
  \caption{\textbf{Unforced 2D Navier--Stokes cross-trajectory transfer ($A[0{:}2] \to B[0{:}H]$).} \textbf{(a)} Clean \texttt{OOD-Mid} shows harmonic \texttt{WeLD} cutting vorticity rollout error substantially below baseline methods. \textbf{(b)} OOD noise sweep transfer shows \texttt{WeLD} beats \texttt{WENDy-IRLS} by $2\times$--$3\times$ and beats \texttt{FNO} at every noise level.}
  \label{fig:ns2d_2}
\end{figure*}

Figure~\ref{fig:ns2d_2} and Table~\ref{tab:app_ns2d_noisy} evaluate the ($A[0{:}2] \to B[0{:}H]$) unforced NS. The recovery of viscosity from two frames is difficult due to (i) the non-local vortex advection term $|\mathbf{u}\cdot\nabla\omega|$ being $30\times$--$300\times$ larger than $|\nu\Delta\omega|$ at $\mathrm{Re} \in [1{,}000, 8{,}000]$ causing $O(\Delta t^2)$ advection quadrature errors to leak into the viscosity residual, and (ii) the large variation in $\nu$ leading to a $581.0\%$ median error on \texttt{OOD-Extreme}. Due to the doubly-periodic domain, WeLD enforces full 2D harmonic-pair weight sharing across all $M{=}36$ half-plane wavevector pairs ($R{=}72$), leading to exact 2D torus translation invariance. Three findings we identify are:
(1) The harmonic \textbf{WeLD} distilled on the temporal-bump teacher matches supervised training of the same architecture but reduces viscosity MARE by $3.5\times$--$7.2\times$ versus same-bank \textbf{Fourier-OLS}, $10.4\times$--$13.2\times$ versus \textbf{WENDy-IRLS}, and $12\%$--$19\%$ versus \textbf{WeLD} \texttt{V0}. It also preserves $100\%$ positive $\nu$ on \texttt{OOD-Extreme}, where advection truncation gives $-2.1\%$ in \texttt{Fourier-OLS}.
(2) With entire families of flows left out (i.e. double shear layers, vortex dipoles, Taylor--Green lattices, Lamb--Oseen clusters), \textbf{JEPA + Probe} gives anti-viscous $\widehat{\nu} < 0$ blow-up on $18.4\%$--$28.0\%$ of episodes. \textbf{FNO} degrades to $39.1\%$--$46.4\%$ MARE. Zero-shot harmonic \textbf{WeLD} performs $2.5\times$--$3.0\times$ better than \textbf{Fourier-OLS}, $5.6\times$--$6.1\times$ better than \textbf{WENDy-IRLS}, and improves upon \textbf{WeLD} \texttt{V0} after 50 epochs of unlabeled adaptation.
(3) Harmonic \textbf{WeLD} is $2\times$--$3\times$ better than \textbf{WENDy-IRLS} for all noise levels. It's also better than same-bank \textbf{Fourier-OLS} and \textbf{WeLD} \texttt{V0} at $0\%, 1\%, 5\%$, and $40\%$--$80\%$ ID. It's better than \textbf{FNO} on \texttt{OOD-Extreme} for all noise levels. The application of shrinkage \texttt{+EB} inflates $60\%$--$80\%$ \texttt{OOD-Extreme} error (Appendix Table~\ref{tab:app_ns2d_noisy}).

\section{Discussion, Limitations, and Conclusion}
\label{sec:conclusion}

In eight 1/2D PDE systems, WeLD uses label-free weak form distillation along with scale-safe, translation-invariant, periodic, harmonic weighting to extract transferable physical parameters from two noisy observations. \textbf{WeLD} performs much better than classical weak estimators in the moderate-to-high noise world model forecasts. It increases the explicit solver coverage by up to $12.2\%$ and works even for accurate zero-shot recovery of 2D reaction/fluid ICs when the coefficients shift where other methods fail. Through our rigorous testing/ablations, we show that harmonic invariance gives the biggest boost in performance. Teacher corrected EB (Appendix~\ref{app:eb}) provides another means of variance stability in sever noise levels with tradeoffs. We identify four main limitations: (i) WeLD uses a fixed, analytical bank of test functions; (ii) for $20\%$--$40\%$ \texttt{Fresh Extreme-OOD}, harmonic WeLD has highest coverage and lowest error in FNO-FiLM but localized-bump WENDy and \texttt{V0} lower explicit solver error in Adv./BE (Appendix~\ref{app:stage3}); (iii) for noise $>40\%$ \texttt{Seen-IC} ID, supervised methods (+EB) perform better; and (iv) we deal with passive world model forecasting without touching control.

\newpage
\bibliography{iclr2027_conference}
\bibliographystyle{iclr2027_conference}

\newpage
\appendix

\section{Mathematical Propositions}

\begin{proposition}[Weak residual excess and teacher agreement]
\label{prop:loss}
Let $b^t \in \R^{R_t}$, $G^t \in \R^{R_t\times K}$, and $W \succ 0$ satisfy $H = (G^t)^\top W G^t \succ 0$. For $\theta_t = H^{-1}(G^t)^\top W b^t$ and $\mathcal{R}(\theta) = (b^t - G^t\theta)^\top W(b^t - G^t\theta)$, every $\theta \in \R^K$ satisfies $\mathcal{R}(\theta) - \mathcal{R}(\theta_t) = (\theta - \theta_t)^\top H (\theta - \theta_t)$.
\end{proposition}
\begin{proof}
Expanding $b^t - G^t\theta = (b^t - G^t\theta_t) - G^t(\theta - \theta_t)$ cancels the cross term by $(G^t)^\top W(b^t - G^t\theta_t)=0$.
\end{proof}

\begin{proposition}[Scale invariance, scalar convex-hull bound, and OOD input boundedness]
\label{prop:convex}
For $\lambda_{\mathrm{reg}}=0$ and $(G^c)^\top\operatorname{diag}(w)G^c \succ 0$ with $w \in \R_+^R$: (1) $\widehat{\theta}_S(\alpha w) = \widehat{\theta}_S(w)$ for all $\alpha > 0$ and $K \ge 1$; (2) when $K=1$, $\widehat{\theta}_S(w) = \sum_{r: G_r^c \ne 0} \gamma_r (b_r^c / G_r^c)$ with $\gamma_r = w_r(G_r^c)^2 / \sum_j w_j(G_j^c)^2 \ge 0$ and $\sum_r \gamma_r = 1$, confining $\widehat{\theta}_S(w)$ to $[\min_r(b_r^c/G_r^c), \max_r(b_r^c/G_r^c)]$ for any $\omega$ and IC; and (3) under Eq.~\ref{eq:unit-shape}, $\|\hat{b}^c\|_2 \le 1$, $\|\hat{G}_{:,k}^c\|_2 \le 1$, and $\|\hat{a}^c\|_2 \le 1$ remain invariant under arbitrary positive scaling $(b^c, G^c) \mapsto (\kappa b^c, G^c)$ ($\kappa > 0$).
\end{proposition}
\begin{proof}
(1) follows from $(\alpha M)^{-1}(\alpha v)=M^{-1}v$; (2) from setting $K=1$ in Eq.~\ref{eq:student-solve}; (3) by positive norm homogeneity of $\hat{b}^c$, $\hat{G}_{:,k}^c$, and $\hat{e}^c$ (since $\widehat{\theta}_{\mathrm{unif}}$ scales by $\kappa$).
\end{proof}

\section{Architecture Details and Complete 1D Transfer Sweep Tables}
\label{app:arch}
\label{app:stage12}

\subsection{Implementation Details for WeLD and Periodic \texttt{FNO-FiLM}}
\textbf{Discrete Weak Banks and Blind Noise Estimation.} On 1D periodic domains ($L \in \{1, 50, 60\}$, $N_x = 128$), the WeLD spatial test bank uses $M = 24$ real Fourier modes $\{\cos(2\pi m x / L), \sin(2\pi m x / L)\}_{m=1}^{24}$ ($R = 48$ rows), where spatial derivatives of orders $1$--$4$ act exact-spectrally on the test functions. Observation noise standard deviation $\widehat{\sigma}$ is estimated blindly per trajectory from high-frequency spatial differences via normalized MAD. On 2D homogeneous Neumann domains ($[-1, 1]^2$, $128\times128$ cell-centered grid), test functions use orthonormalized discrete cosine modes $\psi_{mn}(x,y) = c_m c_n \cos(m\pi(x+1)/2)\cos(n\pi(y+1)/2)$ ($c_0 = 2^{-1/2}$, $c_j = 1$ for $j>0$) with exact five-point discrete Laplacian eigenvalues $\lambda_{mn}^h = \frac{4}{h_x^2}\sin^2(\frac{m\pi}{2N_x}) + \frac{4}{h_y^2}\sin^2(\frac{n\pi}{2N_y})$ over the $R=18$ modes satisfying $0 < m^2 + n^2 \le 17$. The student encoder $f_\omega$ is a two-hidden-layer GELU MLP (hidden width $64$) trained and evaluated in float64.

\textbf{Periodic 1D \texttt{FNO-FiLM}, \texttt{Unconditioned FNO}, and \texttt{End-to-End 2f-CNN}.} Following \citet{shen2026fnofilm}, \citet{li2020fourier}, \citet{perez2018film}, and \citet{brandstetter2022message}, each family's \texttt{PeriodicFNOFiLM1D} maps $(u_t, \tilde{z}) \mapsto \hat{u}_{t+1:t+25}$ ($\Delta\tau = 25$ bundled steps, $L_{\mathrm{fno}} = 4$ Fourier layers, channel width $64$, $32$ retained complex modes, $\mathrm{SiLU}$ activations, trained for $160$ epochs with AdamW at learning rate $10^{-3}$ and two-step pushforward weight $0.5$). Conditioning inputs $z = \theta_t$ (from the 501-frame \texttt{Cosine-EIV} teacher on unlabeled training trajectories) are standardized using a scale-aware floor $z_{\mathrm{std}} = \max(\operatorname{std}(z_{\mathrm{tr}}), 0.2|z_{\mathrm{mean}}|, 10^{-3})$ so family-constant terms such as stabilized KdV $e = -0.125$ never incur $10^{-6}$ division blow-up. On validation ($H=100$ median relative $L_2$), teacher-conditioned \texttt{FNO-FiLM} improves over identical-capacity \texttt{Unconditioned FNO} from $99.98\% \to 4.40\%$ (\texttt{advection}), $12.26\% \to 0.10\%$ (\texttt{diffusion}), $28.95\% \to 0.67\%$ (\texttt{adv\_diff}), $20.53\% \to 0.47\%$ (\texttt{burgers}), $9.62\% \to 0.15\%$ (\texttt{kdv}), and $10.39\% \to 1.34\%$ (\texttt{ks}). The \texttt{End-to-End 2f-CNN + FNO-FiLM} baseline replaces $\tilde{z}$ with a 4-block periodic circular-dilated 1D ResNet context encoder $E_\phi([y_0, y_1, y_1-y_0, (y_1-y_0)/\Delta t]) \in \R^{16}$ trained jointly at the exact evaluation noise $\sigma$.

\subsection{Shared Support Attribution and the $10\%$-Noise Mean-vs.-Median Diagnostic}
In all 1D two-frame experiments, active equation supports $\hat{m} \in \{0,1\}^{12}$ are supplied identically once per trajectory from pretrained \texttt{UNIDE-2F} (exact support match $1.000$ at $0\%$--$1\%$, $0.969$ at $10\%$, $0.974$ at $40\%$, $0.919$ at $80\%$, and $0.997$ on $10\%$ OOD), strictly isolating two-frame parameter inference and transfer from structure selection. At $10\%$ ID noise, standalone \texttt{WeLD} reduces \emph{mean} 1D parameter error $10.8\times$ below \texttt{WENDy-IRLS} ($82.66\%$ vs.\ $897.26\%$; vs.\ $110.85\%$ \texttt{V0} and $112.81\%$ \texttt{Fourier-OLS}) and cuts all-6 median coefficient error to $20.44\%$ (vs.\ $24.79\%$ \texttt{WENDy-IRLS} and $21.23\%$ \texttt{V0}), largely by curbing $k^4$ noise blow-up on Stabilized KdV ($362.1\%$ mean error vs.\ $5{,}221.7\%$ \texttt{WENDy-IRLS}). Across $10\%$ ID, $40\%$ ID, and $10\%$ OOD, paired bootstrap $95\%$ CIs between \texttt{WeLD} distilled from \texttt{501F Cosine-EIV} vs.\ \texttt{501F WENDy-IRLS} teachers straddle zero on every solver and \texttt{FNO-FiLM} horizon (e.g.\ $10\%$ ID $H{=}100$: $-0.21\%$ $[-0.54, +0.43]$; $40\%$ ID $H{=}100$: $-0.70\%$ $[-2.36, +0.78]$; $10\%$ OOD $H{=}100$: $-0.50\%$ $[-0.97, +0.35]$), verifying complete teacher modularity.

\section{Mechanistic Diagnostics and Controlled \texttt{V0}--\texttt{V5} Ablation Study}
\label{app:ablation}

\begin{figure*}[h]
  \centering
  \includegraphics[width=0.92\textwidth]{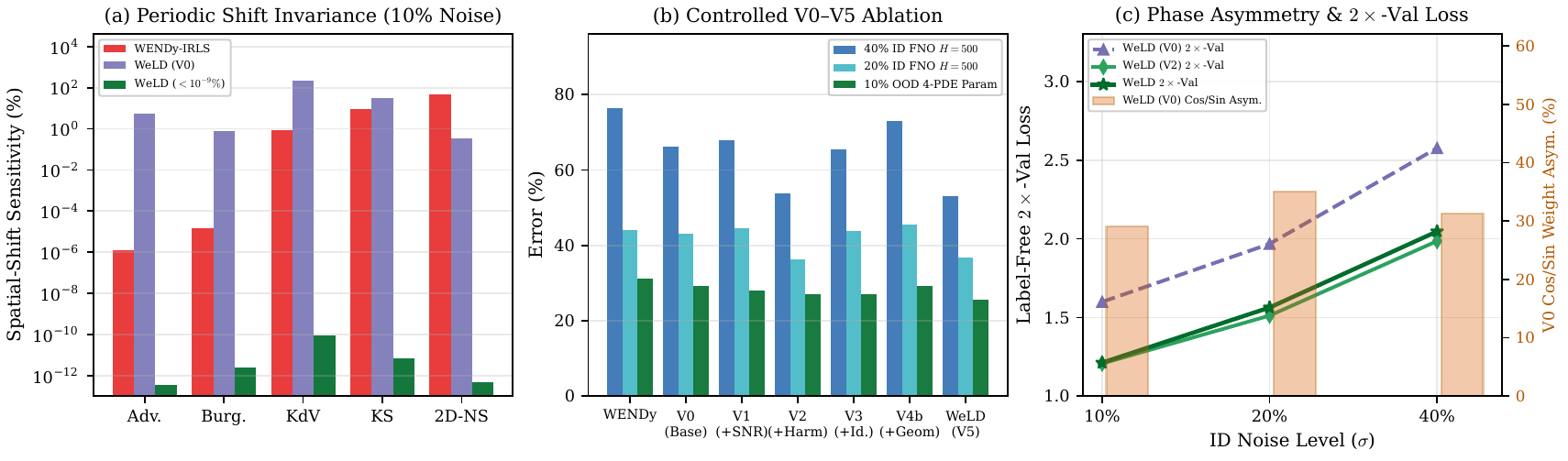}
  \caption{\textbf{Diagnostics and controlled \texttt{V0}--\texttt{V5} ablation (3 seeds).} \textbf{(a)} Circular shift range at $10\%$ noise: un-tied \texttt{WeLD (V0)} varies by $5.4\%$--$221.6\%$ and localized-bump \texttt{WENDy-IRLS} varies by $9.5\%$ (1D KS) to $49.3\%$ (2D NS), whereas harmonic-tied \texttt{WeLD} is shift-invariant to $<10^{-9}\%$. \textbf{(b)} Controlled ablation across \texttt{V0}--\texttt{V5} isolates harmonic tying (\texttt{V2}) as the dominant contributor to \texttt{FNO-FiLM} accuracy, with \texttt{WeLD} (\texttt{V5}: \texttt{+SNR+Harm+Ident}) achieving the best combined ID/OOD balance. \textbf{(c)} Eliminating \texttt{V0}'s $29\%$--$35\%$ mean cosine/sine weight asymmetry cuts the label-free \texttt{val\_2x\_l1} criterion by $\sim 25\%$.}
  \label{fig:ablation}
\end{figure*}

To understand \emph{why} standalone harmonic WeLD achieves these gains without EB, we first ran three training-free diagnostics (Figure~\ref{fig:ablation}):
(1) \textbf{Oracle Positive-Weight Ceiling (\texttt{D1}):} Optimizing positive weights $w \in \R_+^R$ per episode directly against the teacher establishes that the fixed 24-mode Fourier bank already contains an achievable positive-weight ceiling $14.5\times$--$1{,}494\times$ lower than \texttt{WENDy-IRLS} at $40\%$ noise (e.g.\ KS $1.51\%$ vs.\ $118.2\%$; KdV $4.20\%$ vs.\ $6{,}273\%$; Diffusion $1.86\%$ vs.\ $67.8\%$), with harmonic-tied oracle ceilings virtually identical to un-tied oracles ($<1\%$ relative gap)---proving that the bottleneck in \texttt{V0} was architectural feature inductive bias, not positive-weight expressivity.
(2) \textbf{Circular Spatial-Shift Invariance (\texttt{D2}):} Shifting periodic snapshots by arbitrary grid offsets $\delta$ exposes severe phase leakage in un-tied \texttt{V0} ($5.4\%$ Advection, $32.8\%$ KS, and $221.6\%$ KdV median shift range at $10\%$ noise; rising to $19.8\%, 80.7\%$ Burgers, and $342.8\%$ KdV at $40\%$) as well as non-shift-invariant bump placement in \texttt{WENDy-IRLS} ($9.5\%$ 1D KS; $49.3\%$--$198.3\%$ 2D Navier--Stokes across $10\%$--$40\%$ noise). Harmonic-tied WeLD reduces circular shift sensitivity to machine precision ($<10^{-9}\%$ in 1D; $<10^{-12}\%$ in 2D NS), empirically confirming Proposition~\ref{prop:convex}(4).
(3) \textbf{Temporal Quadrature Scaling \& Mode-Weight Profiles (\texttt{D3}):} Doubling $\Delta t$ inflates clean \texttt{Fourier-OLS} error exactly as $\Delta t^2$ ($4.02\times$ Advection, $3.97\times$ KdV), confirming that clean WeLD gains suppress deterministic $O(\Delta t^2)$ quadrature bias. Under $10\%$--$40\%$ noise, inspecting learned student weights reveals that un-tied \texttt{V0} wastes capacity on $29.1\%$--$35.0\%$ mean relative weight asymmetry between cosine and sine rows of the \emph{same} wavenumber (up to $53.3\%$ on Advection and $43.4\%$ on KS), collapsing to flat uniform weights ($N_{\mathrm{eff}} = 24.0/24$) on $40\%$ KS; harmonic tying enforces exact $0.0\%$ phase asymmetry, sustains selective spectral filtering ($N_{\mathrm{eff}} = 18.6$--$20.4/24$), and reduces the label-free $2\times$-rescaled validation criterion (\texttt{val\_2x\_l1}; Appendix~\ref{app:stage3}) by $\sim 25\%$ (Figure~\ref{fig:ablation}c).

\begin{table}[H]
    \caption{\textbf{Controlled \texttt{V0}--\texttt{V5} ablation study (3 seeds, standalone No EB).} All variants share the identical 24-mode Fourier bank (1D) or 36-mode Fourier bank (2D NS) and are evaluated without Empirical Bayes. Metrics: 1D \texttt{FNO-FiLM} all-6 $H{=}500$ median $L_2$ (\%) at $20\%$ and $40\%$ ID; 4-target-PDE explicit-solver $H{=}500$ coverage (\%) at $40\%$ ID; 4-target-PDE parameter Med\% ($\pm$ 3-seed SD) and label-free \texttt{val\_2x\_l1} at $10\%$ OOD; and 2D NS median $\nu$ error (\%) at $10\%$ and $40\%$ ID.}
    \label{tab:weld_ablation}
    \centering
    \setlength{\tabcolsep}{2.6pt}
    \renewcommand{\arraystretch}{0.93}
    \fitwidth{%
        \begin{tabular}{@{}lccccccc@{}}
            \toprule
            Variant (Standalone, No EB) & $20\%$ FNO & $40\%$ FNO & $40\%$ 4-PDE Cov & $10\%$ OOD 4-PDE & OOD \texttt{val\_2x} & 2D NS $10\%$ & 2D NS $40\%$ \\
            \midrule
            Fourier-OLS (step 0, $w{=}\mathbf{1}$) & 58.22 & 109.03 & 64.0 & 29.90 & -- & 8.79 & 31.89 \\
            WENDy-IRLS (localized bumps) & 44.15 & 76.45 & 70.8 & 31.09 & -- & 17.80 & 57.61 \\
            \midrule
            \texttt{V0}: \texttt{unit\_shape} baseline (un-tied) & 43.02 & 66.11 & 69.7 & 29.15$\pm$0.79 & 1.523 & 8.93 & 33.55 \\
            \texttt{V1}: \texttt{V0} + bounded regressor SNR & 44.48 & 67.90 & 67.6 & 28.08$\pm$1.57 & 1.531 & 8.63 & 32.27 \\
            \texttt{V2}: \texttt{V0} + harmonic weight sharing & \textbf{36.20} & 53.69 & \textbf{77.9} & 26.93$\pm$0.80 & \textbf{1.116} & \textbf{7.28} & 31.74 \\
            \texttt{V3}: \texttt{V0} + Gram/leverage identifiability & 43.72 & 65.48 & 68.7 & 26.99$\pm$2.08 & 1.546 & 8.13 & 33.10 \\
            \texttt{V3\_cond}: \texttt{V3} + $\log\kappa$ conditioning reg. & 43.22 & 66.40 & 68.3 & 27.37$\pm$1.98 & 1.548 & 8.13 & 33.10 \\
            \texttt{V4}: \texttt{V0} + Prop.~\ref{prop:loss} teacher-geom.\ loss & 44.94 & 69.01 & 65.8 & 28.24$\pm$1.44 & 1.555 & 8.78 & 32.53 \\
            \texttt{V4\_cons} (\texttt{V4b}): \texttt{V4} + disjoint-win.\ cons. & 45.55 & 73.01 & 65.9 & 29.15$\pm$0.55 & 1.549 & 8.59 & 32.28 \\
            \midrule
            \texttt{V5\_sh}: \texttt{V0} + SNR + harmonic sharing & 36.71 & 53.81 & 75.7 & 28.03$\pm$1.97 & 1.153 & 7.58 & 30.43 \\
            \textbf{WeLD (\texttt{V5}: \texttt{V0} + SNR + Harm.\ + Ident.)} & 36.74 & \textbf{53.17} & 76.1 & \textbf{25.57$\pm$1.45} & 1.159 & 7.50 & \textbf{30.35} \\
            \texttt{V5\_full}: \texttt{V5} + geom./disjoint-win.\ cons. & 37.45 & 57.21 & 73.8 & 29.80$\pm$0.64 & 1.179 & 7.83 & 31.37 \\
            \bottomrule
        \end{tabular}%
    }
\end{table}

To test whether auxiliary training objectives can complement or substitute for architectural inductive bias, Table~\ref{tab:weld_ablation} also benchmarks four regularized variants alongside the four feature/weighting modules (\texttt{V0}--\texttt{V3}) and their compositions (\texttt{V5\_sh}, \texttt{V5}): (i) \texttt{V3\_cond} adds a differentiable weighted-Gram conditioning penalty $0.01\log\kappa(\widetilde{G}^\top W\widetilde{G} + 10^{-6}\mathrm{I}_K)$ for $K{>}1$; (ii) \texttt{V4} augments $\mathcal{L}_{\mathrm{WeLD}}$ with the softly capped dimensionless Proposition~\ref{prop:loss} teacher-geometry loss $\beta\,(\widehat{\theta}_S - \theta_t)^\top H_t(\widehat{\theta}_S - \theta_t)/(\theta_t^\top H_t\theta_t + \varepsilon)$ ($\beta{=}0.25$) using teacher Hessian $H_t = (G^t)^\top W_t G^t$; (iii) \texttt{V4\_cons} (\texttt{V4b}) combines teacher geometry ($\beta{=}0.20$) with a disjoint-window self-consistency relative $L_1$ loss ($\gamma{=}0.10$) matching $\widehat{\theta}_S(y_{t:t+1})$ to $\operatorname{sg}(\widehat{\theta}_S(y_{t':t'+1}))$ on a non-overlapping two-frame slice ($|t'{-}t|\ge 2$) of the same unlabeled trajectory; and (iv) \texttt{V5\_full} adds \texttt{V4\_cons} ($\beta{=}0.10, \gamma{=}0.10$) onto \texttt{V5}. Across 3 seeds without EB, three conclusions emerge cleanly:
(1) \textbf{Harmonic invariance (\texttt{V2}) is the principal driver:} adding harmonic weight sharing alone produces a sharp step-change across every benchmark ($40\%$ \texttt{FNO-FiLM} drops $66.11\% \to 53.69\%$, $40\%$ 4-PDE solver coverage jumps $+8.2$ pts to $77.9\%$, $10\%$ OOD parameter error drops $29.15\% \to 26.93\%$, \texttt{val\_2x\_l1} drops $1.523 \to 1.116$, and 2D NS $10\%$ drops $8.93\% \to 7.28\%$).
(2) \textbf{Pure scale-normalized $L_1$ distillation outperforms auxiliary training regularizers:} adding weighted-Gram conditioning penalties (\texttt{V3\_cond}: $66.40\%$), Proposition~\ref{prop:loss} teacher-geometry loss (\texttt{V4}: $69.01\%$), or teacher geometry plus disjoint-window consistency (\texttt{V4\_cons}: $73.01\%$, $+19.3$ pts worse than \texttt{V2}) consistently degrades $40\%$ \texttt{FNO-FiLM} error and explicit-solver coverage, and adding these auxiliary penalties onto \texttt{V5} (\texttt{V5\_full}) likewise hurts both $40\%$ \texttt{FNO-FiLM} ($53.17\% \to 57.21\%$) and $10\%$ OOD parameter error ($25.57\% \to 29.80\%$). Exact architectural harmonic symmetry under pure relative $L_1$ loss is strictly stronger than soft training-objective regularization.
(3) \textbf{Complementary SNR + identifiability features (\texttt{V5}):} combining bounded regressor SNR (\texttt{V1}) and Gram/leverage identifiability (\texttt{V3}) with harmonic tying (\texttt{V2}) under pure relative $L_1$ loss yields our best overall model (\textbf{WeLD}), attaining the lowest $40\%$ \texttt{FNO-FiLM} error ($53.17\%$), lowest $10\%$ OOD parameter error ($25.57\%$, beating \texttt{V2} by $-1.36\%$), lowest $40\%$ 2D NS error ($30.35\%$), and best non-periodic 2D \texttt{RD-FHN} $10\%$ screening error ($2.73\%$ vs.\ $3.06\%$ \texttt{V0}, where harmonic tying is disabled on Neumann boundaries).

\section{Extreme-OOD Input Normalization and \texttt{FNO-FiLM} Shift Ablation}
\label{app:stage3}

Figure~\ref{fig:app_stage3} and Table~\ref{tab:app_stage3} report the 3-seed evaluation on \emph{Fresh Extreme-OOD} ($360$ newly simulated pairs at $1.45\times$--$2.10\times$ above benchmark parameter ceilings, \texttt{seed = 2027}). All models are trained strictly on the smallest-$70\%$ parameter systems of the 1D benchmark and evaluated zero-shot. To select input representations without labels or OOD test access, the \textbf{label-free $2\times$-rescaled validation criterion} (\texttt{val\_2x\_l1}) exploits linearity of Eq.~\eqref{eq:two-frame} ($G^c(2\theta^\star) = 2b^c$) by scaling unlabeled validation targets $b^c \mapsto 2b^c$ and measuring relative $L_1$ error against $2\theta_t$.

\begin{figure*}[h]
  \centering
  \includegraphics[width=\textwidth]{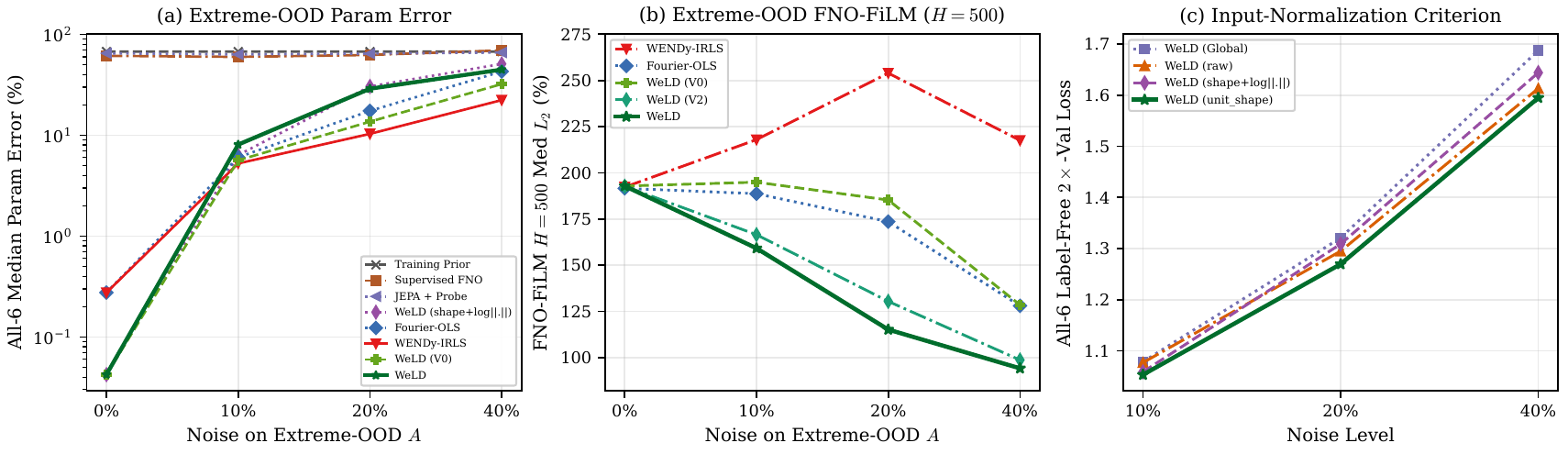}
  \caption{\textbf{Fresh Extreme-OOD input-normalization and \texttt{FNO-FiLM} shift ablation (3 seeds, standalone No EB).} \textbf{(a)} Parameter error on $A$ shows supervised \texttt{FNO} and \texttt{JEPA + Probe} clamping near the prior while scale-safe \texttt{unit\_shape} avoids the $+4\sigma$ to $+6\sigma$ log-norm breakdown of \texttt{shape+log||.||}. \textbf{(b)} Inside frozen \texttt{FNO-FiLM} ($H{=}500$), standalone harmonic \texttt{WeLD} (\texttt{V5}) achieves the lowest error across $10\%$--$40\%$ noise ($159.2\%, 115.2\%, 94.2\%$ vs.\ $218.0\%, 253.9\%, 217.6\%$ \texttt{WENDy-IRLS}). \textbf{(c)} The all-6 label-free $2\times$-rescaled validation criterion reliably selects \texttt{unit\_shape} over \texttt{raw} and \texttt{shape+log||.||}.}
  \label{fig:app_stage3}
\end{figure*}

\begin{table}[h]
    \caption{\textbf{Three-seed Fresh Extreme-OOD results ($A[0{:}2] \to B[0{:}H]$, $N{=}360$).} All-6 parameter median error ($\pm$ 3-seed SD), explicit-solver 500-step coverage (\%), matched common-usable $H{=}100$ (unconditional failure-aware in parentheses) and $H{=}500$ solver $L_2$ (\%), and frozen \texttt{FNO-FiLM} $H{=}500$ $L_2$ (\%).}
    \label{tab:app_stage3}
    \centering
    \setlength{\tabcolsep}{2.8pt}
    \fitwidth{%
        \begin{tabular}{@{}llcccccc@{}}
            \toprule
            Noise & Method & Cov500 & Coef $A$ Med\% & Solv $H{=}100$ (Unc.) & Solv $H{=}500$ & FNO $H{=}500$ & \texttt{val\_2x} \\
            \midrule
            $0\%$ & Training Prior (0 obs.) & 100.0 & 67.48 & 88.17 (88.17) & 136.14 & 105.93 & -- \\
            $0\%$ & Sup.\ FNO / JEPA+Probe & 100.0 & 61.34 / 64.99 & 77.21 / 75.49 & 127.8 / 123.5 & -- & -- \\
            $0\%$ & Fourier-OLS / WENDy-IRLS & 100.0 & 0.28 / 0.28 & 0.12 / 0.22 & 0.32 / 0.66 & 191.6 / 192.3 & -- \\
            $0\%$ & WeLD (\texttt{V0 unit\_shape}) & 100.0 & \textbf{0.04$\pm$0.00} & \textbf{0.04} (0.04) & \textbf{0.10} & 192.87 & 0.0002 \\
            $0\%$ & \textbf{WeLD (\texttt{V5})} / \texttt{+ EB} & \textbf{100.0} & \textbf{0.04$\pm$0.00} / 0.07 & 0.05 / 0.10 & \textbf{0.10} / 0.20 & 192.88 / 256.6 & -- \\
            \midrule
            $10\%$ & Training Prior (0 obs.) & 100.0 & 67.49 & 95.16 (88.16) & 141.06 & 127.18 & -- \\
            $10\%$ & Sup.\ FNO / JEPA+Probe & 100.0 & 59.84 / 63.31 & 78.12 / 75.78 & 127.6 / 124.9 & -- & -- \\
            $10\%$ & Fourier-OLS / \texttt{+ EB} & 89.7/100 & 6.04 / 36.62 & 5.46 (17.2) / 34.35 & 7.68 / 52.78 & 188.7 / 101.1 & -- \\
            $10\%$ & WENDy-IRLS / \texttt{+ EB} & 88.9/100 & \textbf{5.26} / 32.41 & \textbf{4.35} (\textbf{8.35}) / 29.72 & \textbf{5.92} / 47.43 & 218.0 / 101.2 & -- \\
            $10\%$ & WeLD (\texttt{raw}) / (\texttt{shape+log}) & 90.0/90.3 & 5.66 / 6.35 & 5.13 / 5.58 & 6.81 / 7.85 & -- & 1.077/1.059 \\
            $10\%$ & WeLD (\texttt{V0 unit\_shape}) / \texttt{+ EB} & 89.8/100 & 5.64$\pm$0.05 / 30.69 & 4.98 (15.1) / 30.11 & 6.50 / 53.12 & 194.9 / 100.4 & \textbf{1.054} \\
            $10\%$ & \textbf{WeLD (\texttt{V5})} / \texttt{+ EB} & \textbf{90.6}/100 & 8.08$\pm$1.79 / 35.49 & 8.32 (21.4) / 34.25 & 11.54 / 60.55 & \textbf{159.2} / 101.9 & -- \\
            \midrule
            $20\%$ & Sup.\ FNO / JEPA+Probe & 100.0 & 62.55 / 64.55 & 80.05 / 75.89 & 126.7 / 124.9 & -- & -- \\
            $20\%$ & Fourier-OLS / \texttt{+ EB} & 86.7/100 & 17.45 / 49.74 & 14.62 (34.3) / 63.48 & 19.67 / 102.0 & 173.6 / 102.3 & -- \\
            $20\%$ & WENDy-IRLS / \texttt{+ EB} & 86.4/100 & \textbf{10.32} / 49.75 & \textbf{8.09} (\textbf{17.8}) / 53.01 & \textbf{10.39} / 90.49 & 253.9 / 90.48 & -- \\
            $20\%$ & WeLD (\texttt{shape+log}) & 84.7 & 30.50$\pm$0.69 & 27.53 & 38.55 & -- & 1.309 \\
            $20\%$ & WeLD (\texttt{V0 unit\_shape}) / \texttt{+ EB} & 87.4/100 & 13.64$\pm$0.41 / 48.82 & 10.50 (27.4) / 53.82 & 15.13 / 91.51 & 185.3 / 89.32 & \textbf{1.270} \\
            $20\%$ & \textbf{WeLD (\texttt{V5})} / \texttt{+ EB} & \textbf{88.3}/100 & 28.93$\pm$1.75 / 49.39 & 29.85 (45.1) / 61.40 & 45.21 / 97.54 & \textbf{115.2} / 94.76 & -- \\
            \midrule
            $40\%$ & Training Prior (0 obs.) & 100.0 & 67.59 & 113.93 (88.11) & 140.95 & 110.47 & -- \\
            $40\%$ & Sup.\ FNO / JEPA+Probe & 100.0 & 69.34 / 66.17 & 77.90 / 74.80 & 124.5 / 124.3 & -- & -- \\
            $40\%$ & Fourier-OLS / \texttt{+ EB} & 81.4/100 & 42.88 / 56.18 & 36.42 (64.5) / 82.87 & 49.97 / 128.1 & 128.0 / 108.5 & -- \\
            $40\%$ & WENDy-IRLS / \texttt{+ EB} & 80.8/100 & \textbf{22.32} / 52.22 & \textbf{13.82} (\textbf{36.4}) / 77.84 & \textbf{20.37} / 115.4 & 217.6 / 107.0 & -- \\
            $40\%$ & WeLD (\texttt{shape+log}) & 81.7 & 50.92$\pm$3.89 & 41.78 & 58.84 & -- & 1.644 \\
            $40\%$ & WeLD (\texttt{V0 unit\_shape}) / \texttt{+ EB} & 83.4/100 & 32.19$\pm$0.81 / 52.35 & 24.00 (51.9) / 78.61 & 34.10 / 114.8 & 128.5 / 106.2 & \textbf{1.595} \\
            $40\%$ & \textbf{WeLD (\texttt{V5})} / \texttt{+ EB} & \textbf{84.7}/100 & 44.77$\pm$3.47 / 54.16 & 38.16 (58.7) / 82.61 & 53.59 / 116.9 & \textbf{94.2} / 107.9 & -- \\
            \bottomrule
        \end{tabular}%
    }
\end{table}

Table~\ref{tab:app_stage3} highlights three complementary insights: (1) direct neural regressors clamp near training magnitudes ($59.8\%$--$69.3\%$ error across $0\%$--$40\%$ noise), and \texttt{+EB} inflates explicit-solver error $3.5\times$--$6\times$ for every weak method via prior bias; (2) \texttt{unit\_shape} avoids the log-norm breakdown of \texttt{shape+log\_norms} and is selected cleanly by all-6 \texttt{val\_2x\_l1}; and (3) under $20\%$--$40\%$ Extreme-OOD noise, standalone harmonic \texttt{WeLD} (\texttt{V5}) achieves the highest explicit-solver coverage ($88.3\% / 84.7\%$) and substantially lowest frozen \texttt{FNO-FiLM} $H{=}500$ error ($115.2\% / 94.2\%$ vs.\ $253.9\% / 217.6\%$ \texttt{WENDy} and $185.3\% / 128.5\%$ \texttt{V0}---even beating all \texttt{+EB} estimators at $40\%$), whereas localized-bump \texttt{WENDy-IRLS} and un-tied \texttt{V0} retain lower conditional all-6 explicit-solver medians on Advection and Burgers specifically.

\section{Full World Model Cross-Trajectory Transfer Summary Tables}
\label{app:full_results}

\begin{figure*}[h]
  \centering
  \includegraphics[width=\textwidth]{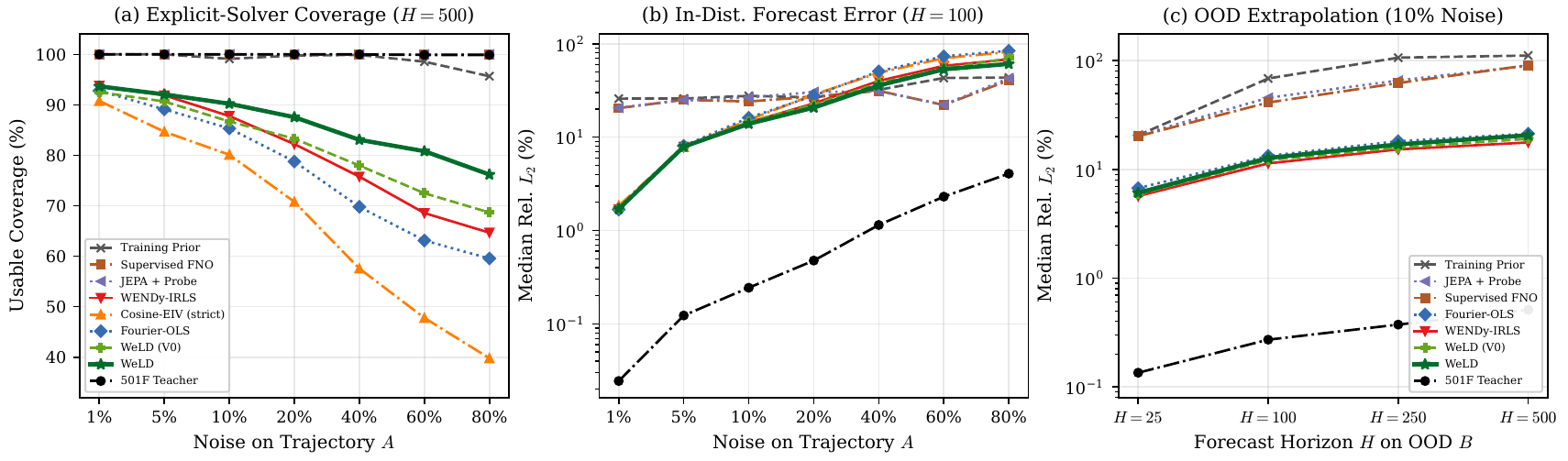}
  \caption{\textbf{1D explicit-solver cross-trajectory transfer ($A[0{:}2] \to B[0{:}H]$).} \textbf{(a)} \texttt{WeLD} sustains $100\%$ defined parameters and the highest weak-form usable coverage across $10\%$--$80\%$ noise ($+2.4$pp--$+12.2$pp over \texttt{WENDy-IRLS}; up to $+36.4$pp over strict \texttt{Cosine-EIV}). \textbf{(b)} ID $H{=}100$ error tracks the prior crossover near $25\%$--$30\%$ noise while supervised \texttt{FNO} and \texttt{JEPA + Probe} hover near the prior. \textbf{(c)} On $10\%$ OOD extrapolation, \texttt{WeLD} beats \texttt{Prior}, \texttt{FNO}, and \texttt{JEPA + Probe} by $3\times$--$5\times$.}
  \label{fig:stage1_full}
\end{figure*}

Tables~\ref{tab:app_stage1_full} and~\ref{tab:app_stage2_full}, and Figures~\ref{fig:stage1_full} and~\ref{fig:stage1_full} report the complete sweep ($\sigma \in \{0\%, 1\%, 5\%, 10\%, 20\%, 40\%, 60\%, 80\%\}$) plus $10\%$ OOD coefficient-extrapolation results for explicit-solver and frozen \texttt{FNO-FiLM} world models.

\begin{figure*}[h]
  \centering
  \includegraphics[width=\textwidth]{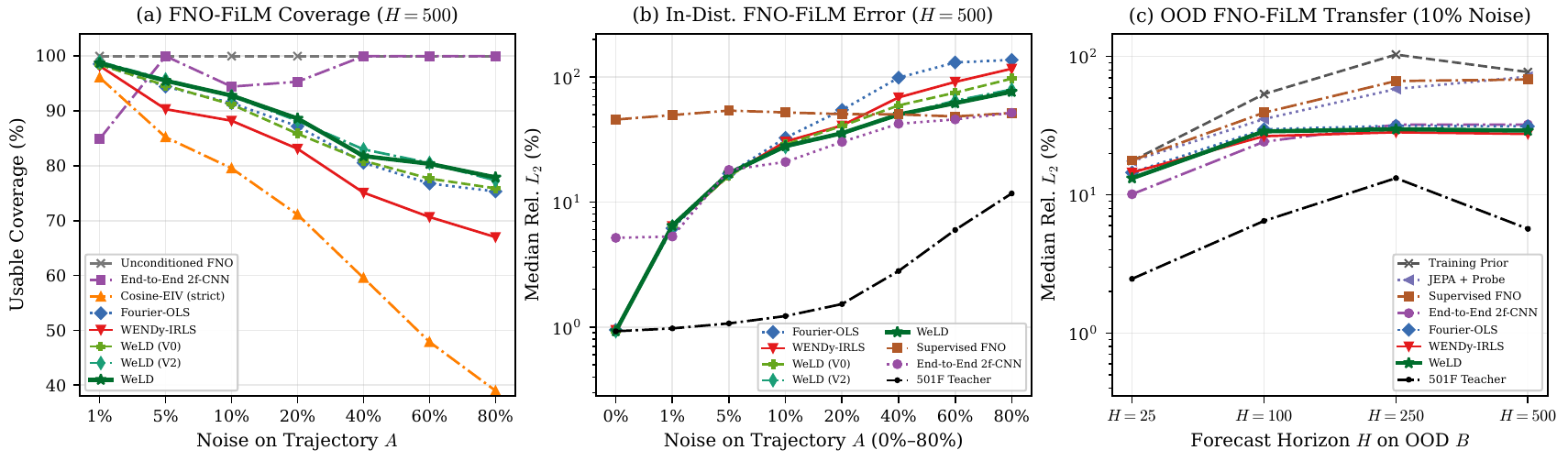}
  \caption{\textbf{1D frozen \texttt{FNO-FiLM} neural world-model transfer ($A[0{:}2] \to B[0{:}H]$).} \textbf{(a)} \texttt{WeLD} maintains the highest usable coverage of all weak estimators across $10\%$--$80\%$ noise. \textbf{(b)} Across $20\%$--$80\%$ ID noise, \texttt{WeLD} significantly outperforms \texttt{WENDy-IRLS} ($-5.3\%$ to $-38.3\%$), un-tied \texttt{WeLD (V0)} ($-5.9\%$ to $-21.5\%$), and \texttt{Fourier-OLS} ($-18.9\%$ to $-66.3\%$). \textbf{(c)} On $10\%$ OOD shift, \texttt{WeLD} ($29.13\%$ $H{=}500$) beats \texttt{Training Prior}, \texttt{Supervised FNO}, \texttt{JEPA + Probe}, and \texttt{End-to-End 2f-CNN} with highest weak-form coverage.}
  \label{fig:stage2_full}
\end{figure*}

\begin{table}[H]
    \caption{\textbf{Full 1D explicit-solver cross-trajectory transfer sweep ($A[0{:}2] \to B[0{:}H]$).} Entries report (\texttt{Cov500} \%), common-usable median relative $L_2$ (\%) at $H\in\{25,100,250,500\}$ (\texttt{Cosine-EIV strict} on its usable subset, defined\% in parentheses), and propagating sensor arrival error (\%). \texttt{C/W-T}: distilled from \texttt{501F Cosine-EIV} / \texttt{WENDy-IRLS} teacher.}
    \label{tab:app_stage1_full}
    \centering
    \setlength{\tabcolsep}{2.5pt}
    \renewcommand{\arraystretch}{0.90}
    \fitwidth{%
        \begin{tabular}{@{}llcccccc@{}}
            \toprule
            Split & Method (No EB) & Cov500 & $H{=}25$ & $H{=}100$ & $H{=}250$ & $H{=}500$ & Arr\% \\
            \midrule
            ID $0\%$ & Training Prior (0 obs.) & 100.0 & 11.23 & 22.71 & 35.27 & 49.19 & 0.62 \\
            ID $0\%$ & Sup.\ FNO / JEPA+Probe & 100.0 & 7.42/9.94 & 18.72/20.88 & 31.59/34.59 & 44.93/48.00 & 0.10/0.61 \\
            ID $0\%$ & Fourier-OLS (unif.) & 100.0 & 0.01 & 0.03 & 0.04 & 0.05 & 0.00 \\
            ID $0\%$ & WENDy-IRLS & 100.0 & 0.02 & 0.04 & 0.06 & 0.07 & 0.00 \\
            ID $0\%$ & Cosine-EIV strict (100\%) & 100.0 & 0.01 & 0.03 & 0.04 & 0.06 & 0.00 \\
            ID $0\%$ & WeLD (\texttt{V0}, w/o Harm./SNR) & 100.0 & \textbf{0.00} & \textbf{0.00} & \textbf{0.01} & \textbf{0.01} & \textbf{0.00} \\
            ID $0\%$ & \textbf{WeLD (No EB)} & \textbf{100.0} & \textbf{0.00} & \textbf{0.00} & \textbf{0.01} & \textbf{0.01} & \textbf{0.00} \\
            \midrule
            ID $1\%$ & Training Prior (0 obs.) & 100.0 & 13.21 & 25.87 & 41.42 & 59.25 & 3.17 \\
            ID $1\%$ & Sup.\ FNO / JEPA+Probe & 100.0 & 7.77/9.61 & 20.47/20.61 & 34.56/35.15 & 49.40/48.03 & 0.20/0.77 \\
            ID $1\%$ & Fourier-OLS (unif.) & 92.8 & \textbf{0.73} & \textbf{1.68} & \textbf{2.44} & 3.17 & 0.04 \\
            ID $1\%$ & WENDy-IRLS & \textbf{93.8} & 0.77 & 1.69 & 2.49 & \textbf{3.12} & 0.03 \\
            ID $1\%$ & Cosine-EIV strict (97\%) & 90.8 & 0.80 & 1.84 & 2.76 & 3.53 & \textbf{0.02} \\
            ID $1\%$ & WeLD (\texttt{V0}, w/o Harm./SNR) & 92.5 & 0.76 & 1.72 & 2.53 & 3.23 & 0.03 \\
            ID $1\%$ & \textbf{WeLD (No EB)} & 93.7 & 0.75 & 1.70 & 2.45 & 3.21 & 0.03 \\
            \midrule
            ID $5\%$ & Training Prior (0 obs.) & 100.0 & 13.36 & 25.95 & 40.33 & 54.91 & 3.47 \\
            ID $5\%$ & Sup.\ FNO / JEPA+Probe & 100.0 & 10.61/11.73 & 25.10/25.06 & 40.02/38.74 & 54.87/51.20 & 1.83/1.99 \\
            ID $5\%$ & Fourier-OLS (unif.) & 89.1 & 3.43 & 8.07 & 11.58 & 14.50 & 0.20 \\
            ID $5\%$ & WENDy-IRLS & 91.9 & 3.51 & 7.91 & 11.23 & 14.24 & \textbf{0.19} \\
            ID $5\%$ & Cosine-EIV strict (90\%) & 84.7 & 3.60 & 7.85 & 11.44 & 14.63 & 0.21 \\
            ID $5\%$ & WeLD (\texttt{V0}, w/o Harm./SNR) & 90.7 & \textbf{3.35} & \textbf{7.77} & \textbf{10.73} & \textbf{13.86} & 0.21 \\
            ID $5\%$ & \textbf{WeLD (No EB)} & \textbf{92.1} & 3.41 & 7.91 & 11.12 & 14.33 & 0.22 \\
            \midrule
            ID $10\%$ & Training Prior (0 obs.) & 99.1 & 13.94 & 27.69 & 45.64 & 61.33 & 4.20 \\
            ID $10\%$ & Sup.\ FNO / JEPA+Probe & 100.0 & 10.91/12.94 & 24.10/26.58 & 40.58/40.37 & 53.43/54.53 & 2.07/2.52 \\
            ID $10\%$ & Fourier-OLS (unif.) & 85.3 & 7.07 & 16.12 & 21.53 & 28.68 & 0.49 \\
            ID $10\%$ & WENDy-IRLS & 87.8 & 6.49 & 14.42 & 20.70 & 25.45 & 0.54 \\
            ID $10\%$ & Cosine-EIV strict (89\%) & 80.1 & 7.05 & 15.33 & 23.00 & 29.12 & \textbf{0.47} \\
            ID $10\%$ & WeLD (\texttt{V0}, w/o Harm./SNR) & 86.7 & 6.31 & 14.61 & 20.02 & 24.60 & 0.52 \\
            ID $10\%$ & \textbf{WeLD (C/W-T)} & \textbf{90.2}/90.1 & \textbf{6.23}/6.31 & 13.90/\textbf{13.88} & \textbf{19.62}/19.91 & \textbf{23.80}/24.07 & 0.50/0.50 \\
            \midrule
            ID $20\%$ & Training Prior (0 obs.) & 99.8 & 13.93 & 26.66 & 38.62 & 52.11 & 5.21 \\
            ID $20\%$ & Sup.\ FNO / JEPA+Probe & 100.0 & 12.56/14.85 & 27.17/30.43 & 39.54/44.43 & 52.51/58.67 & 2.92/4.18 \\
            ID $20\%$ & Fourier-OLS (unif.) & 78.8 & 12.42 & 27.80 & 40.02 & 50.05 & 1.79 \\
            ID $20\%$ & WENDy-IRLS & 82.2 & 11.38 & 22.96 & 33.12 & 39.90 & 1.13 \\
            ID $20\%$ & Cosine-EIV strict (85\%) & 70.8 & 12.75 & 28.54 & 40.41 & 49.71 & \textbf{1.09} \\
            ID $20\%$ & WeLD (\texttt{V0}, w/o Harm./SNR) & 83.3 & 10.49 & 22.37 & 33.29 & 39.30 & 1.39 \\
            ID $20\%$ & \textbf{WeLD (No EB)} & \textbf{87.6} & \textbf{9.99} & \textbf{20.71} & \textbf{29.14} & \textbf{36.07} & 1.47 \\
            \midrule
            ID $40\%$ & Training Prior (0 obs.) & 99.9 & 15.21 & 32.17 & 52.94 & 70.90 & 5.96 \\
            ID $40\%$ & Sup.\ FNO / JEPA+Probe & 100.0 & 16.06/14.92 & 31.34/31.09 & 45.83/48.66 & 56.19/69.06 & 4.30/5.93 \\
            ID $40\%$ & Fourier-OLS (unif.) & 69.8 & 22.13 & 50.65 & 78.70 & 93.56 & 4.36 \\
            ID $40\%$ & WENDy-IRLS & 75.8 & 19.43 & 40.03 & 56.93 & 68.65 & \textbf{2.84} \\
            ID $40\%$ & Cosine-EIV strict (77\%) & 57.6 & 24.10 & 48.92 & 68.39 & 78.45 & 3.83 \\
            ID $40\%$ & WeLD (\texttt{V0}, w/o Harm./SNR) & 78.0 & 17.70 & 38.08 & 53.15 & 64.21 & 3.07 \\
            ID $40\%$ & \textbf{WeLD (C/W-T)} & \textbf{83.1}/83.1 & \textbf{16.43}/16.83 & \textbf{35.80}/35.98 & 49.56/\textbf{49.09} & 62.15/\textbf{61.75} & 3.47/3.67 \\
            \midrule
            ID $60\%$ & Training Prior (0 obs.) & 98.6 & 19.35 & 43.06 & 67.56 & 86.62 & 8.40 \\
            ID $60\%$ & Sup.\ FNO / JEPA+Probe & 100.0 & 10.33/10.22 & 22.10/22.27 & 36.44/36.78 & 49.67/54.31 & 1.08/1.21 \\
            ID $60\%$ & Fourier-OLS (unif.) & 63.1 & 33.88 & 73.49 & 99.73 & 116.43 & 8.16 \\
            ID $60\%$ & WENDy-IRLS & 68.6 & 28.73 & 58.04 & 77.73 & 89.74 & 5.68 \\
            ID $60\%$ & Cosine-EIV strict (69\%) & 47.8 & 37.64 & 70.16 & 88.55 & 96.52 & 7.92 \\
            ID $60\%$ & WeLD (\texttt{V0}, w/o Harm./SNR) & 72.5 & 24.65 & 54.31 & 80.22 & 93.68 & \textbf{5.56} \\
            ID $60\%$ & \textbf{WeLD (No EB)} & \textbf{80.8} & \textbf{23.83} & \textbf{53.28} & \textbf{76.10} & \textbf{89.22} & 5.86 \\
            \midrule
            ID $80\%$ & Training Prior (0 obs.) & 95.7 & 20.77 & 43.52 & 73.72 & 91.35 & 9.17 \\
            ID $80\%$ & Sup.\ FNO / JEPA+Probe & 100.0 & 21.48/19.53 & 40.62/42.70 & 66.59/66.85 & 95.86/92.48 & 8.98/6.91 \\
            ID $80\%$ & Fourier-OLS (unif.) & 59.6 & 40.59 & 84.38 & 116.03 & 136.92 & 10.16 \\
            ID $80\%$ & WENDy-IRLS & 64.7 & 34.49 & 68.18 & \textbf{90.75} & \textbf{95.92} & 8.24 \\
            ID $80\%$ & Cosine-EIV strict (60\%) & 39.8 & 49.66 & 81.77 & 97.13 & 99.03 & 10.81 \\
            ID $80\%$ & WeLD (\texttt{V0}, w/o Harm./SNR) & 68.7 & 30.25 & 69.99 & 92.95 & 103.52 & 9.33 \\
            ID $80\%$ & \textbf{WeLD (No EB)} & \textbf{76.2} & \textbf{27.15} & \textbf{60.94} & 90.88 & 100.53 & \textbf{7.78} \\
            \midrule
            OOD $10\%$ & Training Prior (0 obs.) & 99.7 & 20.58 & 68.53 & 106.47 & 111.37 & 12.53 \\
            OOD $10\%$ & Sup.\ FNO / JEPA+Probe & 100.0 & 20.17/20.50 & 41.18/45.55 & 62.17/65.72 & 90.83/89.65 & 4.29/7.08 \\
            OOD $10\%$ & Fourier-OLS (unif.) & 85.6 & 6.73 & 13.31 & 18.17 & 21.30 & 0.54 \\
            OOD $10\%$ & WENDy-IRLS & 87.8 & \textbf{5.69} & \textbf{11.36} & \textbf{15.27} & \textbf{17.70} & \textbf{0.38} \\
            OOD $10\%$ & Cosine-EIV strict (87\%) & 79.4 & 6.45 & 12.67 & 16.68 & 19.62 & 0.44 \\
            OOD $10\%$ & WeLD (\texttt{V0}, w/o Harm./SNR) & 87.6 & 5.90 & 12.18 & 15.85 & 19.10 & 0.47 \\
            OOD $10\%$ & \textbf{WeLD (C/W-T)} & \textbf{88.6}/88.5 & 6.09/6.21 & 12.72/12.61 & 16.97/17.08 & 20.62/20.78 & 0.48/0.46 \\
            \bottomrule
        \end{tabular}%
    }
\end{table}

\begin{table}[H]
    \caption{\textbf{Full 1D frozen \texttt{FNO-FiLM} transfer sweep across all noise levels ($A[0{:}2] \to B[0{:}H]$).} Medians evaluated over the matched common-usable intersection of standalone always-defined methods ($n_{\mathrm{common}} = 900, 866, 780, 731, 671, 600, 545, 504$ of $900$ ID and $251/360$ OOD). \textbf{Bold}: best standalone two-frame weak estimator in each noise block.}
    \label{tab:app_stage2_full}
    \centering
    \setlength{\tabcolsep}{2.4pt}
    \renewcommand{\arraystretch}{1}
    \fitwidth{%
        \begin{tabular}{@{}llcccccc@{}}
            \toprule
            Split & Forecaster (Standalone, No EB) & Cov500 & $H{=}25$ & $H{=}100$ & $H{=}250$ & $H{=}500$ & Arr\% \\
            \midrule
            ID $0\%$ & Unconditioned FNO (w/o FiLM) & 100.0 & 8.33 & 19.25 & 31.34 & 48.45 & 0.74 \\
            ID $0\%$ & FNO-FiLM + Sup.\ FNO / JEPA & 100.0/100.0 & 7.44/10.05 & 18.82/20.89 & 31.56/35.04 & 45.68/48.61 & 0.12/0.59 \\
            ID $0\%$ & End-to-End 2f-CNN + FNO-FiLM & 99.9 & 1.03 & 2.28 & 3.88 & 5.17 & 0.00 \\
            ID $0\%$ & FNO-FiLM + Fourier-OLS & 100.0 & 0.44 & 0.69 & 0.79 & 0.95 & 0.00 \\
            ID $0\%$ & FNO-FiLM + WENDy-IRLS & 100.0 & 0.44 & 0.69 & 0.79 & 0.95 & 0.00 \\
            ID $0\%$ & FNO-FiLM + WeLD (\texttt{V0}) & 100.0 & \textbf{0.44} & \textbf{0.69} & \textbf{0.79} & \textbf{0.92} & \textbf{0.00} \\
            ID $0\%$ & \textbf{FNO-FiLM + WeLD (No EB)} & \textbf{100.0} & \textbf{0.44} & \textbf{0.69} & \textbf{0.79} & 0.93 & \textbf{0.00} \\
            \midrule
            ID $1\%$ & Unconditioned FNO (w/o FiLM) & 100.0 & 8.33 & 19.28 & 31.44 & 48.58 & 0.77 \\
            ID $1\%$ & FNO-FiLM + Sup.\ FNO / JEPA & 100.0/100.0 & 7.60/9.61 & 20.32/20.65 & 34.62/35.05 & 49.59/48.43 & 0.20/0.73 \\
            ID $1\%$ & End-to-End 2f-CNN + FNO-FiLM & 84.9 & 1.61 & 3.86 & 6.09 & 5.30 & 0.00 \\
            ID $1\%$ & FNO-FiLM + Fourier-OLS & 98.6 & 1.43 & 3.40 & \textbf{6.28} & \textbf{6.17} & 0.11 \\
            ID $1\%$ & FNO-FiLM + WENDy-IRLS & 98.2 & \textbf{1.40} & \textbf{3.36} & 6.49 & 6.41 & 0.11 \\
            ID $1\%$ & FNO-FiLM + WeLD (\texttt{V0}) & 98.4 & 1.44 & 3.54 & 6.35 & 6.40 & 0.12 \\
            ID $1\%$ & \textbf{FNO-FiLM + WeLD (No EB)} & \textbf{98.7} & 1.45 & 3.51 & 6.56 & 6.47 & \textbf{0.09} \\
            \midrule
            ID $5\%$ & Unconditioned FNO (w/o FiLM) & 100.0 & 8.33 & 19.75 & 31.80 & 48.30 & 1.20 \\
            ID $5\%$ & FNO-FiLM + Sup.\ FNO / JEPA & 99.9/100.0 & 8.67/9.64 & 22.17/21.66 & 37.74/37.29 & 53.88/53.39 & 0.73/0.88 \\
            ID $5\%$ & End-to-End 2f-CNN + FNO-FiLM & 100.0 & 3.21 & 8.00 & 13.65 & 18.07 & 0.07 \\
            ID $5\%$ & FNO-FiLM + Fourier-OLS & 94.4 & 4.94 & 11.47 & 15.82 & 16.88 & 0.49 \\
            ID $5\%$ & FNO-FiLM + WENDy-IRLS & 90.3 & 5.14 & 11.95 & 15.63 & 16.35 & 0.47 \\
            ID $5\%$ & FNO-FiLM + WeLD (\texttt{V0}) & 94.7 & 4.82 & \textbf{11.38} & \textbf{14.77} & \textbf{16.23} & 0.47 \\
            ID $5\%$ & \textbf{FNO-FiLM + WeLD (No EB)} & \textbf{95.5} & \textbf{4.75} & 11.59 & 16.01 & 16.96 & \textbf{0.40} \\
            \midrule
            ID $10\%$ & Unconditioned FNO (w/o FiLM) & 100.0 & 8.50 & 20.28 & 32.03 & 45.38 & 1.92 \\
            ID $10\%$ & FNO-FiLM + Sup.\ FNO / JEPA & 100.0/100.0 & 8.23/10.28 & 20.57/22.63 & 37.46/38.78 & 52.07/54.15 & 0.92/1.30 \\
            ID $10\%$ & End-to-End 2f-CNN + FNO-FiLM & 94.4 & 4.50 & 10.74 & 16.93 & 20.91 & 0.19 \\
            ID $10\%$ & FNO-FiLM + Fourier-OLS & 91.4 & 10.01 & 24.44 & 31.25 & 32.63 & 1.11 \\
            ID $10\%$ & FNO-FiLM + WENDy-IRLS & 88.2 & 10.26 & 22.82 & 27.52 & 30.46 & \textbf{0.78} \\
            ID $10\%$ & FNO-FiLM + WeLD (\texttt{V0}) & 91.2 & 9.20 & 21.36 & 27.44 & 28.87 & 1.09 \\
            ID $10\%$ & \textbf{FNO-FiLM + WeLD (C/W-T)} & \textbf{92.8}/92.6 & 9.15/\textbf{9.06} & 20.79/\textbf{20.78} & \textbf{25.64}/25.67 & 28.02/\textbf{27.92} & 0.99/0.98 \\
            \midrule
            ID $20\%$ & Unconditioned FNO (w/o FiLM) & 100.0 & 8.68 & 20.94 & 32.03 & 43.58 & 2.35 \\
            ID $20\%$ & FNO-FiLM + Sup.\ FNO / JEPA & 100.0/100.0 & 8.58/11.40 & 22.55/25.73 & 37.25/41.59 & 50.48/56.61 & 1.48/2.15 \\
            ID $20\%$ & End-to-End 2f-CNN + FNO-FiLM & 95.3 & 6.53 & 15.35 & 26.43 & 30.26 & 0.65 \\
            ID $20\%$ & FNO-FiLM + Fourier-OLS & 87.2 & 18.63 & 41.60 & 50.25 & 54.52 & 2.00 \\
            ID $20\%$ & FNO-FiLM + WENDy-IRLS & 83.1 & 17.82 & 35.27 & 40.62 & 40.95 & 1.46 \\
            ID $20\%$ & FNO-FiLM + WeLD (\texttt{V0}) & 85.9 & 15.95 & 33.37 & 38.99 & 40.60 & 1.57 \\
            ID $20\%$ & \textbf{FNO-FiLM + WeLD (No EB)} & \textbf{88.6} & \textbf{14.58} & \textbf{29.99} & \textbf{34.68} & \textbf{35.54} & \textbf{1.39} \\
            \midrule
            ID $40\%$ & Unconditioned FNO (w/o FiLM) & 100.0 & 8.94 & 21.76 & 31.55 & 43.58 & 2.84 \\
            ID $40\%$ & FNO-FiLM + Sup.\ FNO / JEPA & 99.9/100.0 & 10.57/10.41 & 26.39/25.27 & 39.05/43.20 & 50.24/53.03 & 2.04/2.99 \\
            ID $40\%$ & End-to-End 2f-CNN + FNO-FiLM & 100.0 & 8.47 & 21.23 & 33.17 & 42.28 & 1.40 \\
            ID $40\%$ & FNO-FiLM + Fourier-OLS & 80.6 & 32.85 & 65.19 & 86.37 & 98.70 & 4.38 \\
            ID $40\%$ & FNO-FiLM + WENDy-IRLS & 75.1 & 31.28 & 58.06 & 64.31 & 68.66 & 3.21 \\
            ID $40\%$ & FNO-FiLM + WeLD (\texttt{V0}) & 80.9 & 25.81 & 47.43 & 53.45 & 59.26 & 2.84 \\
            ID $40\%$ & \textbf{FNO-FiLM + WeLD (C/W-T)} & 81.8/\textbf{82.0} & 23.09/\textbf{22.91} & 42.61/\textbf{41.76} & \textbf{45.81}/45.95 & \textbf{50.08}/50.56 & \textbf{2.62}/2.80 \\
            \midrule
            ID $60\%$ & Unconditioned FNO (w/o FiLM) & 100.0 & 9.05 & 21.89 & 31.71 & 41.69 & 3.05 \\
            ID $60\%$ & FNO-FiLM + Sup.\ FNO / JEPA & 100.0/100.0 & 10.35/10.14 & 21.88/22.17 & 35.53/36.63 & 48.36/52.21 & 1.10/0.87 \\
            ID $60\%$ & End-to-End 2f-CNN + FNO-FiLM & 100.0 & 9.02 & 23.88 & 37.07 & 45.79 & 2.24 \\
            ID $60\%$ & FNO-FiLM + Fourier-OLS & 76.8 & 40.16 & 86.27 & 117.27 & 130.69 & 6.40 \\
            ID $60\%$ & FNO-FiLM + WENDy-IRLS & 70.7 & 42.70 & 73.99 & 84.11 & 91.35 & 6.25 \\
            ID $60\%$ & FNO-FiLM + WeLD (\texttt{V0}) & 77.7 & 33.50 & 60.07 & 69.30 & 74.94 & 4.74 \\
            ID $60\%$ & \textbf{FNO-FiLM + WeLD (No EB)} & \textbf{80.4} & \textbf{29.12} & \textbf{51.91} & \textbf{57.38} & \textbf{61.80} & \textbf{4.17} \\
            \midrule
            ID $80\%$ & Unconditioned FNO (w/o FiLM) & 100.0 & 8.88 & 21.72 & 31.71 & 40.76 & 3.64 \\
            ID $80\%$ & FNO-FiLM + Sup.\ FNO / JEPA & 100.0/100.0 & 11.61/11.27 & 27.10/26.09 & 41.86/45.03 & 51.53/61.03 & 5.12/4.08 \\
            ID $80\%$ & End-to-End 2f-CNN + FNO-FiLM & 100.0 & 8.72 & 23.35 & 38.87 & 51.68 & 2.86 \\
            ID $80\%$ & FNO-FiLM + Fourier-OLS & 75.3 & 45.37 & 98.29 & 127.99 & 137.07 & 8.17 \\
            ID $80\%$ & FNO-FiLM + WENDy-IRLS & 67.0 & 53.17 & 90.78 & 107.18 & 116.46 & 8.95 \\
            ID $80\%$ & FNO-FiLM + WeLD (\texttt{V0}) & 75.9 & 39.80 & 73.11 & 82.63 & 97.01 & 6.53 \\
            ID $80\%$ & \textbf{FNO-FiLM + WeLD (No EB)} & \textbf{77.9} & \textbf{34.99} & \textbf{57.18} & \textbf{62.43} & \textbf{76.25} & \textbf{5.33} \\
            \midrule
            OOD $10\%$ & Unconditioned FNO (w/o FiLM) & 100.0 & 15.65 & 31.87 & 56.43 & 67.89 & 6.08 \\
            OOD $10\%$ & FNO-FiLM + Sup.\ FNO / JEPA & 94.2/96.1 & 17.72/17.49 & 39.28/35.31 & 66.51/58.24 & 68.18/71.55 & 5.83/5.44 \\
            OOD $10\%$ & End-to-End 2f-CNN + FNO-FiLM & 83.3 & 10.10 & 24.20 & 32.13 & 32.22 & 4.12 \\
            OOD $10\%$ & FNO-FiLM + Fourier-OLS & 83.3 & 14.52 & 29.76 & 31.57 & 31.28 & 1.68 \\
            OOD $10\%$ & FNO-FiLM + WENDy-IRLS & 75.8 & 14.49 & \textbf{26.54} & \textbf{28.33} & \textbf{27.55} & 1.66 \\
            OOD $10\%$ & FNO-FiLM + WeLD (\texttt{V0}) & 82.1 & 13.21 & 28.11 & 29.19 & 28.65 & \textbf{1.45} \\
            OOD $10\%$ & \textbf{FNO-FiLM + WeLD (C/W-T)} & \textbf{83.4}/83.2 & \textbf{13.18}/13.23 & 28.76/29.58 & 29.80/29.54 & 29.13/28.91 & 1.49/1.55 \\
            \bottomrule
        \end{tabular}%
    }
\end{table}

\section{Complete 2D FitzHugh--Nagumo and 2D Navier--Stokes $0\%$--$80\%$ Sweeps}
\label{app:rd2d_ns2d}

\textbf{5-Fold \texttt{LOIO} Unlabeled Adaptation Protocol.} In each fold of the 2D Leave-One-IC-Out (\texttt{LOIO}) benchmarks (Sections~\ref{sec:stage45}--\ref{sec:ns2d}), \texttt{WeLD (zero-shot)} is trained solely on the four seen initial-condition (IC) families while holding out the fifth IC family entirely. Because WeLD requires no ground-truth parameter labels $\theta^\star$, \texttt{WeLD (adapt.)} adapts the student to the held-out IC family using only \emph{unlabeled} full trajectories from that family's training and validation splits (strictly disjoint from the test and OOD evaluation episodes). Specifically, we run the frozen classical full-trajectory weak teacher (99-frame cosine teacher on \texttt{RD-FHN}; 64-frame temporal-bump teacher on \texttt{2D-NS}) on those unlabeled trajectories to generate detached teacher targets $\theta_t$, initialize from the zero-shot checkpoint while holding its input standardization statistics fixed, and fine-tune only the student weighting MLP $f_\omega$ for $50$ epochs with Adam ($\text{lr} = 10^{-5}$ on \texttt{RD-FHN}; $2\times 10^{-4}$ on \texttt{2D-NS}) under the same scale-normalized $L_1$ distillation loss $\mathcal{L}_{\mathrm{WeLD}}$, selecting the best checkpoint on the unlabeled held-out-IC validation split. At test time, inference still uses only two snapshots and the analytical WLS solve; supervised baselines (\texttt{FNO}, \texttt{JEPA + Probe}) cannot perform this step without ground-truth $\theta^\star$ labels on the new IC family.

\begin{figure*}[h]
  \centering
  \includegraphics[width=\textwidth]{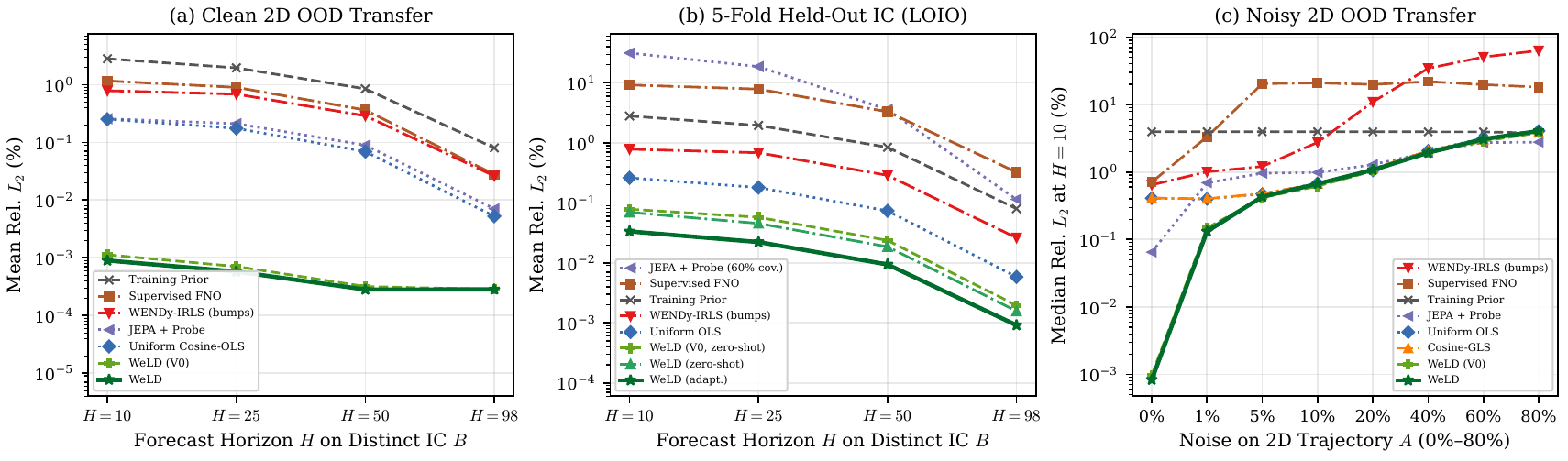}
  \caption{\textbf{2D FitzHugh--Nagumo cross-IC transfer ($\mathrm{IC}_A[0{:}2] \to \mathrm{IC}_B[0{:}H]$).} \textbf{(a)} Clean OOD shows $280\times$--$1{,}290\times$ lower forecast error for \texttt{WeLD} over \texttt{Uniform Cosine-OLS}, \texttt{JEPA + Probe}, \texttt{WENDy-IRLS}, and \texttt{Supervised FNO}. \textbf{(b)} Across 5-fold \texttt{LOIO}, \texttt{FNO} and \texttt{JEPA + Probe} degrade by orders of magnitude while zero-shot and adapted \texttt{WeLD} stay sub-percent. \textbf{(c)} Across $0\%$--$80\%$ noise, \texttt{FNO} and \texttt{WENDy-IRLS} degrade sharply, whereas global-cosine \texttt{WeLD} tracks cleanly.}
  \label{fig:rd2d}
\end{figure*}

\begin{figure*}[h]
  \centering
  \includegraphics[width=0.9\textwidth]{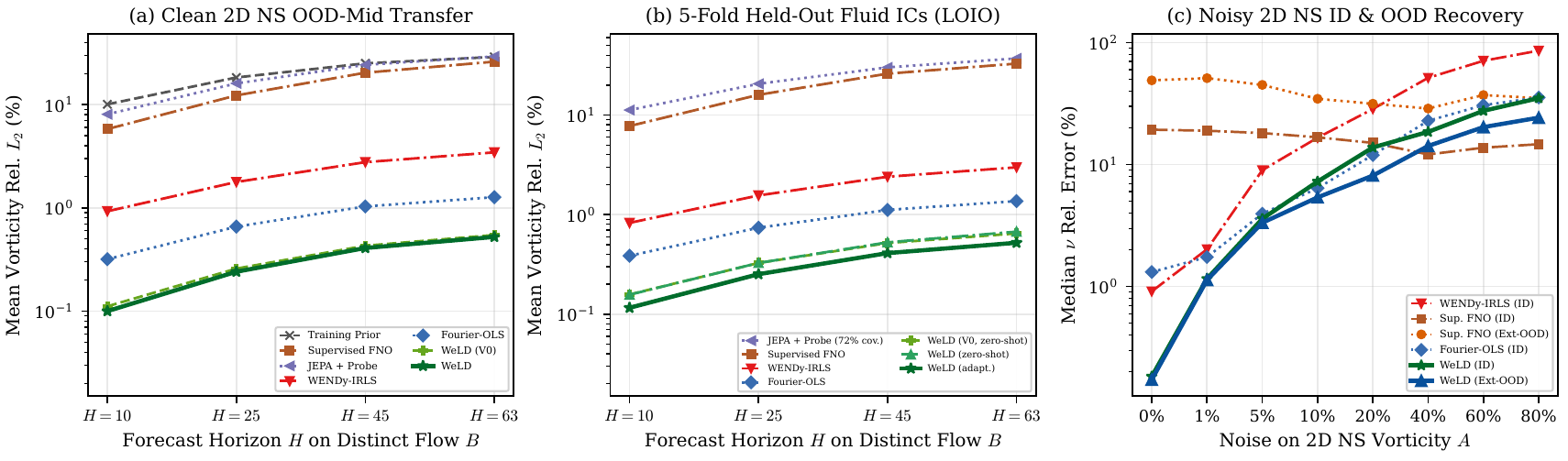}
  \caption{\textbf{Unforced 2D Navier--Stokes cross-trajectory transfer ($A[0{:}2] \to B[0{:}H]$).} \textbf{(a)} On clean \texttt{OOD-Mid}, harmonic \texttt{WeLD} cuts vorticity rollout error substantially below same-bank \texttt{Fourier-OLS}, \texttt{WENDy-IRLS}, \texttt{FNO}, and \texttt{JEPA + Probe}. \textbf{(b)} Across 5-fold \texttt{LOIO}, zero-shot and adapted \texttt{WeLD} outperform \texttt{WeLD (V0)} and classical solvers while \texttt{Supervised FNO} and \texttt{JEPA + Probe} degrade sharply. \textbf{(c)} Across $0\%$--$80\%$ noise, \texttt{WeLD} beats \texttt{WENDy-IRLS} by $2\times$--$3\times$ and beats \texttt{Supervised FNO} at every noise level on \texttt{OOD-Extreme}.}
  \label{fig:ns2d}
\end{figure*}

Tables~\ref{tab:app_rd2d_noisy} and~\ref{tab:app_ns2d_noisy} report the full 8-noise-level ($0\%$--$80\%$) cross-trajectory transfer sweeps on 2D FitzHugh--Nagumo and unforced 2D Navier--Stokes.

\begin{table}[h]
    \caption{\textbf{Full noisy 2D FitzHugh--Nagumo seen-IC cross-trajectory transfer sweep ($0\%$--$80\%$ noise, standalone No EB).} Valid $\widehat{D}_u \ge 0$ rate is $99\%$--$100\%$ across all methods except \texttt{WENDy-IRLS} at $40\%/60\%/80\%$ noise ($96\%/81\%/77\%$ ID; $94\%/84\%/79\%$ OOD). Entries report median $D_u$ relative error (\%) on $A$ / median $H{=}10$ forecast relative $L_2$ (\%) on $B$.}
    \label{tab:app_rd2d_noisy}
    \centering
    \setlength{\tabcolsep}{2.6pt}
    \fitwidth{%
        \begin{tabular}{@{}lccccccc@{}}
            \toprule
            Noise & Prior (0 obs.) & Sup.\ FNO (lbl) & JEPA+Probe (lbl) & WENDy-IRLS & Uniform OLS & WeLD (\texttt{V0}) & \textbf{WeLD} \\
            \midrule
            \multicolumn{8}{@{}l}{\textit{In-Distribution Seen-IC Test ($N{=}100$ pairs; Median $D_u$\% / Median $H{=}10\ L_2$\%)}} \\
            $0\%$  & 29.9 / 7.05 & 2.19 / 0.43 & 0.19 / 0.04 & 3.05 / 0.66 & 1.26 / 0.23 & 0.01 / 0.00 & \textbf{0.00 / 0.00} \\
            $1\%$  & 29.9 / 7.05 & 12.6 / 3.19 & 3.94 / 0.78 & 3.62 / 0.88 & 1.24 / 0.28 & 0.64 / 0.14 & \textbf{0.59 / 0.14} \\
            $5\%$  & 29.9 / 7.05 & 52.5 / 14.0 & 8.65 / 1.76 & 4.94 / 1.21 & 1.88 / 0.39 & \textbf{1.58 / 0.36} & 1.64 / 0.37 \\
            $10\%$ & 29.9 / 7.05 & 53.2 / 16.1 & 9.18 / 2.02 & 12.4 / 2.70 & 2.83 / 0.70 & \textbf{2.66 / 0.62} & 2.70 / \textbf{0.62} \\
            $20\%$ & 29.9 / 7.05 & 50.1 / 13.3 & 9.87 / 2.37 & 48.8 / 11.3 & 5.59 / 1.25 & \textbf{5.13} / 1.27 & 5.22 / \textbf{1.21} \\
            $40\%$ & 30.0 / 7.05 & 59.1 / 16.3 & 16.4 / 3.41 & 83.2 / 29.8 & 11.7 / \textbf{2.41} & \textbf{11.1} / 2.47 & 11.2 / 2.51 \\
            $60\%$ & 30.0 / 7.04 & 57.1 / 16.1 & 14.7 / 3.34 & 91.1 / 38.2 & 17.5 / \textbf{3.54} & 16.5 / 3.80 & \textbf{15.6} / 3.73 \\
            $80\%$ & 29.6 / 6.95 & 48.5 / 13.5 & 18.0 / 4.13 & 94.4 / 45.8 & 23.1 / 5.01 & 21.8 / 5.02 & \textbf{20.9 / 4.80} \\
            \midrule
            \multicolumn{8}{@{}l}{\textit{Out-of-Distribution Seen-IC Band ($N{=}100$ pairs; Median $D_u$\% / Median $H{=}10\ L_2$\%)}} \\
            $0\%$  & 10.4 / 3.95 & 2.89 / 0.71 & 0.24 / 0.06 & 2.87 / 0.64 & 1.58 / 0.41 & \textbf{0.00 / 0.00} & \textbf{0.00 / 0.00} \\
            $1\%$  & 10.4 / 3.95 & 21.4 / 3.32 & 2.59 / 0.69 & 3.55 / 1.01 & 1.54 / 0.40 & 0.64 / 0.15 & \textbf{0.56 / 0.13} \\
            $5\%$  & 10.4 / 3.95 & 58.6 / 20.4 & 4.45 / 0.96 & 4.81 / 1.21 & 1.84 / 0.47 & \textbf{1.64 / 0.42} & \textbf{1.64} / 0.43 \\
            $10\%$ & 10.4 / 3.95 & 54.2 / 21.0 & 4.29 / 0.98 & 10.6 / 2.75 & 2.69 / 0.68 & \textbf{2.38 / 0.62} & 2.50 / 0.67 \\
            $20\%$ & 10.4 / 3.95 & 50.3 / 19.9 & 5.31 / 1.29 & 43.8 / 11.0 & 5.13 / 1.06 & \textbf{4.14 / 1.03} & 4.40 / 1.07 \\
            $40\%$ & 10.4 / 3.95 & 56.5 / 21.9 & 8.29 / 1.97 & 84.5 / 34.4 & 8.39 / 2.07 & 7.51 / 1.94 & \textbf{6.87 / 1.93} \\
            $60\%$ & 10.4 / 3.94 & 50.7 / 19.8 & 11.2 / 2.73 & 92.5 / 50.8 & 11.4 / 3.16 & \textbf{9.55 / 2.86} & 10.5 / 3.08 \\
            $80\%$ & 10.0 / 3.78 & 50.4 / 18.2 & 14.1 / 2.78 & 95.8 / 63.2 & 14.5 / 4.05 & \textbf{12.6 / 3.81} & 13.4 / 4.05 \\
            \bottomrule
        \end{tabular}%
    }
\end{table}

\begin{table}[h]
    \caption{\textbf{Full noisy unforced 2D Navier--Stokes (\texttt{PDEInvBench} \texttt{2dns}) cross-trajectory transfer \& matched \texttt{+EB} sweep ($0\%$--$80\%$ noise).} Entries report median $\nu$ relative error (\%) on $A$ / median $H{=}25$ vorticity forecast relative $L_2$ (\%) on $B$.}
    \label{tab:app_ns2d_noisy}
    \centering
    \setlength{\tabcolsep}{2.4pt}
    \fitwidth{%
        \begin{tabular}{@{}lcccccccc@{}}
            \toprule
            Noise & Prior & Sup.\ FNO (lbl) & JEPA+Probe & WENDy-IRLS / +EB & Fourier-OLS / +EB & WeLD (\texttt{V0}) & \textbf{WeLD} & \textbf{WeLD + EB} \\
            \midrule
            \multicolumn{9}{@{}l}{\textit{In-Distribution Seen-IC Test ($N{=}100$ pairs; Median $\nu$\% / Median $H{=}25\ L_2$\%)}} \\
            $0\%$  & 66.3/29.0 & 19.3/4.81 & 53.4/19.4 & 0.91/0.32 \;\textbar\; 0.95/0.30 & 1.31/0.45 \;\textbar\; 1.30/0.45 & 0.28/0.07 & \textbf{0.18 / 0.05} & \textbf{0.18 / 0.05} \\
            $1\%$  & 66.3/29.0 & 18.9/5.12 & 54.5/19.6 & 2.02/0.78 \;\textbar\; 2.08/0.77 & 1.74/0.57 \;\textbar\; 1.82/0.57 & 1.51/0.43 & 1.16 / \textbf{0.39} & \textbf{1.15 / 0.39} \\
            $5\%$  & 66.3/29.0 & 18.1/4.79 & 53.3/19.8 & 8.99/3.12 \;\textbar\; 9.37/2.97 & 3.95/1.29 \;\textbar\; 3.97/1.21 & 4.49/1.39 & \textbf{3.59 / 1.20} & 3.88 / 1.26 \\
            $10\%$ & 66.3/29.0 & 16.7/4.42 & 51.9/19.8 & 16.6/5.57 \;\textbar\; 17.1/7.19 & \textbf{6.41}/2.42 \;\textbar\; 6.41/2.44 & 6.56/2.32 & 7.26 / 2.40 & 7.48 / \textbf{2.30} \\
            $20\%$ & 66.3/29.0 & 15.1/4.35 & 45.7/16.3 & 28.6/8.43 \;\textbar\; 37.8/12.1 & \textbf{12.0}/4.62 \;\textbar\; 12.6/\textbf{3.91} & 12.1/4.60 & 13.8 / 4.64 & 14.0 / 4.35 \\
            $40\%$ & 66.3/29.0 & \textbf{12.1/3.47} & 34.5/12.6 & 51.4/16.5 \;\textbar\; 51.0/20.7 & 22.8/6.71 \;\textbar\; 24.7/7.35 & 21.3/6.05 & \textbf{18.5 / 5.36} & 24.1 / 7.53 \\
            $60\%$ & 66.3/29.0 & \textbf{13.8/3.63} & 36.5/10.8 & 70.9/23.2 \;\textbar\; 58.3/23.8 & 30.7/7.64 \;\textbar\; 30.1/10.2 & 28.7/\textbf{7.03} & \textbf{27.6} / 7.60 & 29.1 / 9.54 \\
            $80\%$ & 66.2/29.0 & \textbf{14.7/3.51} & 26.3/8.23 & 85.9/24.1 \;\textbar\; 60.2/24.5 & 35.5/9.85 \;\textbar\; 38.5/11.9 & 36.7/9.59 & \textbf{35.0 / 8.97} & 38.2 / 11.8 \\
            \midrule
            \multicolumn{9}{@{}l}{\textit{OOD-Mid Interpolation Band ($N{=}100$ pairs, $\nu \in [10^{-3.2}, 10^{-2.8}]$; Median $\nu$\% / Median $H{=}25\ L_2$\%)}} \\
            $0\%$  & 82.9/16.5 & 31.7/9.32 & 41.8/13.6 & 2.56/0.59 \;\textbar\; 2.59/0.58 & 1.43/0.39 \;\textbar\; 1.46/0.39 & 0.24/0.06 & \textbf{0.21 / 0.05} & \textbf{0.21 / 0.05} \\
            $1\%$  & 82.9/16.5 & 33.7/8.82 & 41.4/13.6 & 4.72/1.32 \;\textbar\; 4.90/1.33 & 2.04/0.54 \;\textbar\; 2.01/0.54 & \textbf{1.59/0.44} & 1.66 / \textbf{0.44} & 1.67 / \textbf{0.44} \\
            $5\%$  & 82.9/16.5 & 30.5/9.03 & 39.1/10.6 & 17.1/4.50 \;\textbar\; 16.5/4.55 & 5.82/1.66 \;\textbar\; 5.97/1.64 & \textbf{5.67}/1.52 & 5.75 / \textbf{1.48} & 5.72 / 1.50 \\
            $10\%$ & 82.9/16.5 & 28.9/7.98 & 33.5/9.75 & 32.4/7.94 \;\textbar\; 30.0/7.65 & 10.7/2.92 \;\textbar\; 10.7/2.92 & \textbf{10.1/2.76} & 11.0 / 2.92 & 11.1 / 2.95 \\
            $20\%$ & 82.9/16.5 & 25.8/6.99 & 34.7/9.62 & 57.0/15.2 \;\textbar\; 43.2/11.2 & 20.8/\textbf{5.55} \;\textbar\; 20.3/5.65 & 19.8/5.88 & 19.8 / 5.66 & \textbf{19.4} / 5.78 \\
            $40\%$ & 83.0/16.5 & \textbf{24.9/6.39} & 44.2/11.8 & 78.9/23.8 \;\textbar\; 52.6/13.4 & 32.8/8.36 \;\textbar\; 33.5/9.11 & 33.0/\textbf{8.09} & 34.0 / 8.61 & \textbf{31.1} / 8.60 \\
            $60\%$ & 83.0/16.5 & \textbf{28.3/7.71} & 58.0/11.9 & 126/30.4 \;\textbar\; 58.6/14.0 & 47.9/11.3 \;\textbar\; \textbf{40.0/10.7} & 47.0/11.1 & 45.9 / 11.6 & 40.2 / 11.2 \\
            $80\%$ & 83.1/16.5 & \textbf{29.7/7.36} & 51.0/11.9 & 218/31.4 \;\textbar\; 68.7/14.0 & 59.0/15.0 \;\textbar\; 48.6/13.4 & 57.0/14.6 & 56.9 / 13.1 & \textbf{48.6 / 12.6} \\
            \midrule
            \multicolumn{9}{@{}l}{\textit{OOD-Extreme Tails ($N{=}96$ pairs, $\mathrm{Re} \in [80, 127] \cup [5{,}050, 8{,}000]$; Median $\nu$\% / Median $H{=}25\ L_2$\%)}} \\
            $0\%$  & 581/47.1 & 49.0/16.9 & 76.4/34.4 & 0.53/0.28 \;\textbar\; 0.45/0.24 & 1.45/0.72 \;\textbar\; 1.42/0.60 & 0.23/0.17 & \textbf{0.17 / 0.11} & \textbf{0.17 / 0.11} \\
            $1\%$  & 581/47.1 & 51.1/17.7 & 76.7/34.6 & 3.73/1.93 \;\textbar\; 3.57/2.19 & 1.75/0.89 \;\textbar\; 1.69/0.84 & 1.29/0.68 & \textbf{1.13} / 0.67 & \textbf{1.13 / 0.66} \\
            $5\%$  & 581/47.1 & 45.0/16.2 & 76.8/35.9 & 5.05/2.68 \;\textbar\; 4.97/3.58 & 3.57/1.71 \;\textbar\; \textbf{3.03/1.69} & 3.64/1.92 & 3.33 / 1.85 & 3.34 / 1.79 \\
            $10\%$ & 581/47.1 & 34.6/13.1 & 78.2/35.6 & 9.43/4.64 \;\textbar\; 12.7/8.02 & \textbf{5.25}/3.04 \;\textbar\; 6.07/2.79 & 5.26/2.82 & 5.38 / 3.03 & 5.65 / \textbf{2.69} \\
            $20\%$ & 581/47.1 & 31.5/12.2 & 72.5/36.0 & 17.0/8.77 \;\textbar\; 31.2/18.1 & \textbf{8.01}/4.46 \;\textbar\; 9.43/\textbf{4.28} & 8.48/4.61 & 8.12 / 4.98 & 9.98 / 4.81 \\
            $40\%$ & 581/47.1 & 28.8/11.5 & 58.6/29.3 & 35.3/17.0 \;\textbar\; 62.2/35.2 & 14.4/7.95 \;\textbar\; 16.3/9.67 & 14.8/8.16 & \textbf{14.2} / 8.11 & 15.4 / \textbf{7.65} \\
            $60\%$ & 582/47.1 & 37.1/10.7 & 63.8/31.0 & 52.7/24.3 \;\textbar\; 158/39.7 & 21.2/\textbf{9.31} \;\textbar\; 28.9/16.9 & \textbf{20.2}/9.99 & 20.3 / 10.0 & 27.2 / 15.5 \\
            $80\%$ & 582/47.1 & 35.0/\textbf{10.3} & 50.6/23.7 & 69.1/30.5 \;\textbar\; 278/44.0 & \textbf{23.2}/10.4 \;\textbar\; 40.2/26.0 & 24.0/10.9 & 24.2 / 11.7 & 41.1 / 24.9 \\
            \bottomrule
        \end{tabular}%
    }
\end{table}

\section{Optional Teacher-Calibrated Empirical-Bayes Regularization (\texttt{+EB})}
\label{app:eb}

While the main paper focuses on standalone WeLD without parameter-prior shrinkage, severe in-distribution observation noise ($\sigma \ge 20\%$ on 1D fourth-order KdV/KS) can induce two-frame estimation variance $\sigma_{\mathrm{est},k}^2$ exceeding the prior spread $\tau_k^2$. Here we isolate the complementary role and failure mode of \emph{teacher-calibrated Empirical-Bayes shrinkage} (\texttt{+EB}), applied identically across WeLD and all classical weak baselines.

\textbf{Formulation and Bias--Variance Decomposition.} From unlabeled training and validation full-trajectory teacher targets $\theta_t$, any two-frame estimator $\widehat{\theta}_k$ can calibrate $\widehat{\mu}_k = \operatorname{mean}_{\mathrm{tr}}(\theta_{t,k})$, $\widehat{\tau}_k^2 = \operatorname{var}_{\mathrm{tr}}(\theta_{t,k})$, and $\widehat{\sigma}_{\mathrm{est},k}^2 = \operatorname{median}_{\mathrm{val}}((\widehat{\theta}_k - \theta_{t,k})^2)/0.4549$ \citep{efron1973stein} without ground-truth labels:
\begin{equation}
  \widehat{\theta}_k^{\mathrm{EB}}(A) = \alpha_k \widehat{\theta}_k(A) + (1 - \alpha_k)\widehat{\mu}_k, \qquad
  \alpha_k = \frac{\widehat{\tau}_k^2}{\widehat{\tau}_k^2 + \widehat{\sigma}_{\mathrm{est},k}^2} \in [0, 1],
  \label{eq:eb-shrinkage}
\end{equation}
yielding the exact error decomposition
\begin{equation}
  \widehat{\theta}_k^{\mathrm{EB}} - \theta_k^\star = \alpha_k\bigl(\widehat{\theta}_k - \theta_k^\star\bigr) + (1 - \alpha_k)\bigl(\widehat{\mu}_k - \theta_k^\star\bigr).
  \label{eq:eb-decomp}
\end{equation}
Equation~\eqref{eq:eb-decomp} predicts two opposite effects: (i) under \emph{severe in-distribution noise} ($\theta^\star \sim \text{prior}$, large $\widehat{\sigma}_{\mathrm{est},k}^2$), shrinkage $\alpha_k < 1$ suppresses observation variance and prevents \texttt{FNO-FiLM} out-of-range blow-ups; (ii) under \emph{parameter distribution shifts} ($|\widehat{\mu}_k - \theta_k^\star| \gg 0$), shrinkage injects systematic bias $(1-\alpha_k)(\widehat{\mu}_k - \theta_k^\star)$ that degrades extrapolation.

\begin{figure*}[h]
  \centering
  \includegraphics[width=0.92\textwidth]{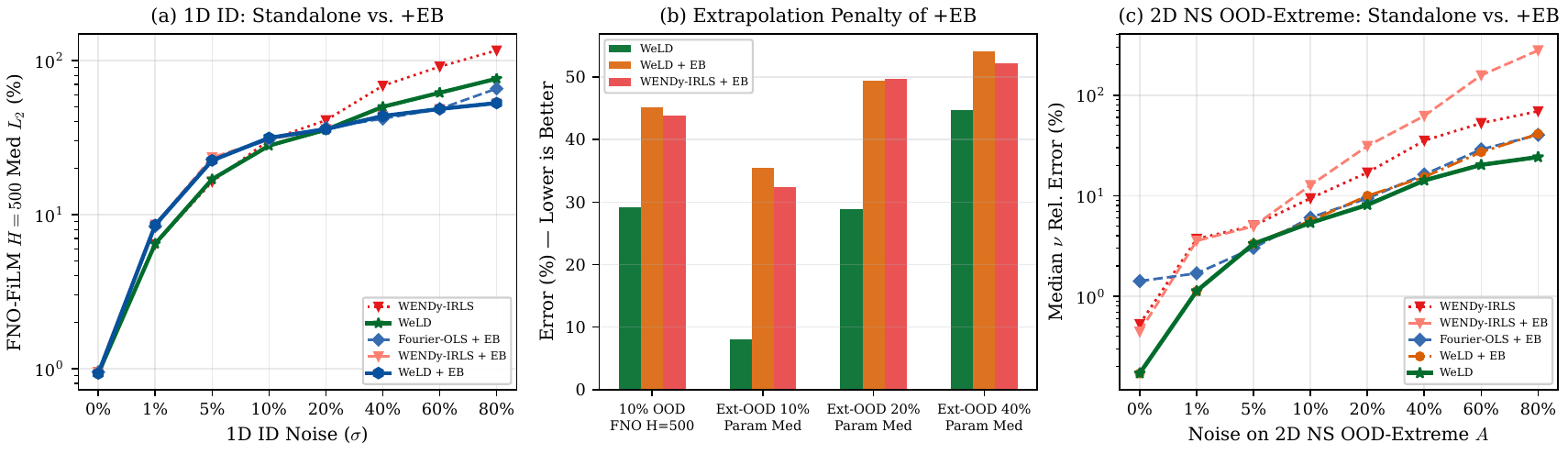}
  \caption{\textbf{Complementary Empirical-Bayes regularization (\texttt{+EB}) vs.\ standalone WeLD.} \textbf{(a)} On heavy-noise 1D ID \texttt{FNO-FiLM} ($20\%$--$80\%$), matched \texttt{+EB} stabilizes rollouts ($96\%$--$100\%$ coverage) and largely equalizes classical and WeLD weak estimators. \textbf{(b)} Under $10\%$ Coef-OOD and \emph{Fresh Extreme-OOD} parameter shifts, \texttt{+EB} injects severe prior bias ($29.1\% \to 45.2\%$ on $10\%$ OOD \texttt{FNO-FiLM}; $3.5\times$--$6\times$ higher Extreme-OOD parameter error). \textbf{(c)} On 2D Navier--Stokes \texttt{OOD-Extreme}, \texttt{+EB} similarly inflates viscosity error at $40\%$--$80\%$ noise, whereas standalone \texttt{WeLD} extrapolates cleanly.}
  \label{fig:eb_disentangle}
\end{figure*}

\begin{table}[h]
\caption{\textbf{Controlled matched \texttt{+EB} ablation inside frozen 1D \texttt{FNO-FiLM} ($A[0{:}2] \to B[0{:}H]$).} All weak estimators use identical 501-frame teacher EB calibration (zero labels); \texttt{Sup.\ FNO + EB} and \texttt{JEPA + EB} receive oracle-label EB calibration. Medians are evaluated over the matched common-usable intersection of always-defined \texttt{+EB} methods ($n_{\mathrm{common}} = 900, 898, 897, 890, 880, 769$ of $900$ ID and $327/360$ OOD; strict \texttt{Cosine-EIV + EB} on its defined subset).}
\label{tab:app_eb_1d}
\centering
\scriptsize
\setlength{\tabcolsep}{2.3pt}
\renewcommand{\arraystretch}{0.92}
\fitwidth{%
\begin{tabular}{@{}lcccccccc@{}}
\toprule
Method (\texttt{FNO-FiLM + EB}) & $0\%$ $H_{500}$ & $10\%$ $H_{100}/H_{500}$ & $20\%$ $H_{100}/H_{500}$ & $40\%$ $H_{100}/H_{500}$ & $40\%$ Cov & $60\%$ $H_{500}$ & $80\%$ $H_{500}$ & $10\%$ OOD $H_{100}/H_{500}$ \\
\midrule
Sup.\ FNO + EB (labels) & 39.89 & 18.62/44.84 & 19.58/44.26 & 20.50/44.50 & \textbf{100.0} & -- & -- & 36.96/81.56 \\
JEPA + Probe + EB (labels) & 50.67 & 21.13/53.28 & 20.80/52.83 & 20.49/51.76 & \textbf{100.0} & -- & -- & 35.01/92.73 \\
\midrule
Weak-OLS + EB & \textbf{0.92} & 15.16/33.24 & 18.82/42.04 & 21.40/46.50 & \textbf{100.0} & 51.38 & \textbf{52.71} & 28.88/61.83 \\
Fourier-OLS + EB & 0.95 & 12.39/30.74 & 17.49/36.61 & 20.14/\textbf{41.94} & 99.9 & 48.57 & 65.75 & 23.85/53.18 \\
Cosine-GLS + EB & 0.95 & 12.30/30.81 & 17.24/36.31 & 20.14/42.45 & \textbf{100.0} & 47.93 & 64.18 & 23.53/53.04 \\
Cosine-EIV (strict) + EB & 0.95 & 12.21/\textit{26.18} & 16.72/\textit{32.93} & 21.90/\textit{40.33} & \textit{76.3} & \textit{47.51} & \textit{76.18} & \textit{20.69/30.01} \\
WENDy-IRLS + EB & 0.95 & \textbf{11.79}/30.75 & \textbf{15.82}/36.01 & 20.02/43.69 & \textbf{100.0} & 48.53 & 52.73 & \textbf{21.86/43.80} \\
WeLD (\texttt{V0}) + EB & 0.93 & 12.02/\textbf{30.69} & 15.94/36.05 & 20.20/43.59 & 99.9 & 49.21 & 54.99 & 22.31/49.95 \\
\textbf{WeLD + EB} & 0.93 & 11.95/31.47 & 16.42/\textbf{35.87} & \textbf{19.70}/43.67 & 99.9 & \textbf{48.50} & 52.97 & 22.91/45.20 \\
\bottomrule
\end{tabular}%
}
\end{table}

Figure~\ref{fig:eb_disentangle} and Table~\ref{tab:app_eb_1d} confirm both sides of Eq.~\eqref{eq:eb-decomp}. Under heavy in-distribution 1D noise ($20\%$--$80\%$), adding \texttt{+EB} lifts \texttt{FNO-FiLM} coverage to $97\%$--$100\%$ and reduces $H{=}500$ error from $50.1\% \to 43.7\%$ ($40\%$) and $76.3\% \to 53.0\%$ ($80\%$); once variance regularization dominates, \texttt{WeLD+EB} and \texttt{WENDy+EB} perform comparably (all paired $95\%$ CIs straddle zero, while \texttt{WeLD+EB} still significantly beats \texttt{Fourier-OLS+EB} at $80\%$ by $-12.33\%$, CI $[-17.81, -6.79]$, and beats \texttt{Sup.\ FNO+EB} / \texttt{JEPA+EB} by $\sim 2\times$ on $10\%$ OOD). Conversely, under parameter shifts, \texttt{+EB} actively degrades extrapolation: on $10\%$ Coef-OOD \texttt{FNO-FiLM}, $H{=}500$ error worsens from $29.13\%$ (standalone \texttt{WeLD}) to $45.20\%$ (\texttt{WeLD+EB}); on Fresh Extreme-OOD (Table~\ref{tab:app_stage3}), \texttt{+EB} inflates parameter error $3.5\times$--$6\times$ for every estimator; and on 2D \texttt{RD-FHN} (Table~\ref{tab:app_rd2d_eb}) and 2D Navier--Stokes \texttt{OOD-Extreme} (Table~\ref{tab:app_ns2d_noisy}), \texttt{+EB} degrades high-noise tail accuracy while collapsing localized-bump \texttt{WENDy-IRLS} $90\%$ toward the prior.

\begin{table}[h]
\caption{\textbf{Matched Empirical-Bayes (\texttt{+EB}) calibration on 2D FitzHugh--Nagumo ($0\%$--$80\%$ noise).} All weak estimators use identical 99-frame teacher EB calibration (zero labels). Entries report calibrated $\widehat{\alpha}$ and raw$\to$\texttt{+EB} median $D_u$ relative error (\%) on Seen-IC ID Test ($N{=}100$, prior $29.9\%$) and Held-Out OOD Band ($N{=}100$, prior $10.4\%$).}
\label{tab:app_rd2d_eb}
\centering
\setlength{\tabcolsep}{3.2pt}
\fitwidth{%
\begin{tabular}{@{}lccccc@{}}
\toprule
Noise & WENDy-IRLS & Uniform OLS & Cosine-GLS & WeLD (\texttt{V0}) & \textbf{WeLD} \\
\midrule
\textit{Calib.\ $\widehat{\alpha}$ ($0/1/10/20/40/80\%$)} & \textit{.99/.99/.85/.29/.11/.10} & \textit{1.0/1.0/.99/.96/.86/.63} & \textit{1.0/1.0/.99/.96/.88/.63} & \textit{1.0/1.0/.99/.96/.87/.64} & \textit{1.0/1.0/.99/.96/.87/.65} \\
\midrule
\multicolumn{6}{@{}l}{\textit{In-Distribution Seen-IC Test ($N{=}100$; Raw $\to$ \texttt{+EB} Median $D_u$ Error \%)}} \\
$0\%$  & 3.05 $\to$ 2.85 & 1.26 $\to$ 1.28 & 1.26 $\to$ 1.28 & 0.01 $\to$ 0.01 & \textbf{0.00 $\to$ 0.00} \\
$1\%$  & 3.62 $\to$ 3.49 & 1.24 $\to$ 1.21 & 1.27 $\to$ 1.28 & 0.64 $\to$ 0.66 & \textbf{0.59 $\to$ 0.61} \\
$10\%$ & 12.4 $\to$ 16.8 & 2.83 $\to$ 3.05 & 2.92 $\to$ 3.16 & \textbf{2.66} $\to$ 2.93 & 2.70 $\to$ \textbf{2.82} \\
$20\%$ & 48.8 $\to$ 38.8 & 5.59 $\to$ 5.93 & 5.87 $\to$ \textbf{5.41} & \textbf{5.13} $\to$ 6.01 & 5.22 $\to$ 5.88 \\
$40\%$ & 83.2 $\to$ 35.0 & 11.7 $\to$ 11.9 & 11.6 $\to$ \textbf{10.5} & \textbf{11.1} $\to$ 11.9 & 11.2 $\to$ 12.1 \\
$80\%$ & 94.4 $\to$ 35.1 & 23.1 $\to$ 21.8 & \textbf{20.7} $\to$ 19.8 & 21.8 $\to$ 19.8 & 20.9 $\to$ \textbf{19.2} \\
\midrule
\multicolumn{6}{@{}l}{\textit{Out-of-Distribution Band ($N{=}100$; Raw $\to$ \texttt{+EB} Median $D_u$ Error \%)}} \\
$0\%$  & 2.87 $\to$ 2.92 & 1.58 $\to$ 1.59 & 1.58 $\to$ 1.59 & \textbf{0.00 $\to$ 0.00} & \textbf{0.00 $\to$ 0.00} \\
$1\%$  & 3.55 $\to$ 3.65 & 1.54 $\to$ 1.54 & 1.54 $\to$ 1.54 & 0.64 $\to$ 0.64 & \textbf{0.56 $\to$ 0.56} \\
$10\%$ & 10.6 $\to$ 10.7 & 2.69 $\to$ 2.76 & 2.55 $\to$ 2.59 & \textbf{2.38 $\to$ 2.41} & 2.50 $\to$ 2.52 \\
$20\%$ & 43.8 $\to$ 20.5 & 5.13 $\to$ 4.75 & \textbf{4.06} $\to$ 4.20 & 4.14 $\to$ \textbf{4.18} & 4.40 $\to$ 4.38 \\
$40\%$ & 84.5 $\to$ 18.1 & 8.39 $\to$ 8.35 & 7.46 $\to$ 7.36 & 7.51 $\to$ \textbf{7.19} & \textbf{6.87} $\to$ 7.34 \\
$80\%$ & 95.8 $\to$ 19.4 & 14.5 $\to$ 12.4 & 13.6 $\to$ 12.2 & \textbf{12.6} $\to$ 11.6 & 13.4 $\to$ \textbf{11.4} \\
\bottomrule
\end{tabular}%
}
\end{table}

\section{Extreme-OOD Input Normalization and \texttt{FNO-FiLM} Shift Ablation}
\label{app:stage3}

Figure~\ref{fig:app_stage3} and Table~\ref{tab:app_stage3} report the 3-seed evaluation on \emph{Fresh Extreme-OOD} ($360$ newly simulated pairs at $1.45\times$--$2.10\times$ above benchmark parameter ceilings, \texttt{seed = 2027}). All models are trained strictly on the smallest-$70\%$ parameter systems of the 1D benchmark and evaluated zero-shot. To select input representations without labels or OOD test access, the \textbf{label-free $2\times$-rescaled validation criterion} (\texttt{val\_2x\_l1}) exploits linearity of Eq.~\eqref{eq:two-frame} ($G^c(2\theta^\star) = 2b^c$) by scaling unlabeled validation targets $b^c \mapsto 2b^c$ and measuring relative $L_1$ error against $2\theta_t$.

\begin{figure*}[h]
  \centering
  \includegraphics[width=0.95\textwidth]{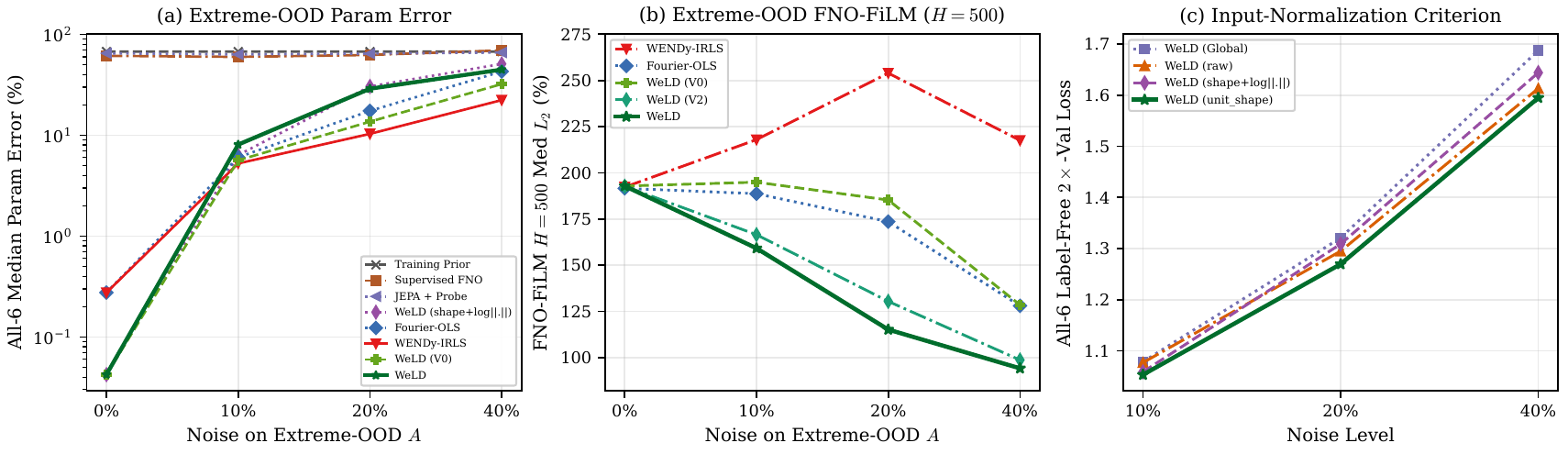}
  \caption{\textbf{Fresh Extreme-OOD input-normalization and \texttt{FNO-FiLM} shift ablation (3 seeds, standalone No EB).} \textbf{(a)} Parameter error on $A$ shows supervised \texttt{FNO} and \texttt{JEPA + Probe} clamping near the prior while scale-safe \texttt{unit\_shape} avoids the $+4\sigma$ to $+6\sigma$ log-norm breakdown of \texttt{shape+log||.||}. \textbf{(b)} Inside frozen \texttt{FNO-FiLM} ($H{=}500$), standalone harmonic \texttt{WeLD} (\texttt{V5}) achieves the lowest error across $10\%$--$40\%$ noise ($159.2\%, 115.2\%, 94.2\%$ vs.\ $218.0\%, 253.9\%, 217.6\%$ \texttt{WENDy-IRLS}). \textbf{(c)} The all-6 label-free $2\times$-rescaled validation criterion reliably selects \texttt{unit\_shape} over \texttt{raw} and \texttt{shape+log||.||}.}
  \label{fig:app_stage3}
\end{figure*}

\begin{table}[h]
\caption{\textbf{Three-seed Fresh Extreme-OOD results ($A[0{:}2] \to B[0{:}H]$, $N{=}360$).} All-6 parameter median error ($\pm$ 3-seed SD), explicit-solver 500-step coverage (\%), matched common-usable $H{=}100$ (unconditional failure-aware in parentheses) and $H{=}500$ solver $L_2$ (\%), and frozen \texttt{FNO-FiLM} $H{=}500$ $L_2$ (\%).}
\label{tab:app_stage3}
\centering
\scriptsize
\setlength{\tabcolsep}{2.8pt}
\fitwidth{%
\begin{tabular}{@{}llcccccc@{}}
\toprule
Noise & Method & Cov500 & Coef $A$ Med\% & Solv $H{=}100$ (Unc.) & Solv $H{=}500$ & FNO $H{=}500$ & \texttt{val\_2x} \\
\midrule
$0\%$ & Training Prior (0 obs.) & 100.0 & 67.48 & 88.17 (88.17) & 136.14 & 105.93 & -- \\
$0\%$ & Sup.\ FNO / JEPA+Probe & 100.0 & 61.34 / 64.99 & 77.21 / 75.49 & 127.8 / 123.5 & -- & -- \\
$0\%$ & Fourier-OLS / WENDy-IRLS & 100.0 & 0.28 / 0.28 & 0.12 / 0.22 & 0.32 / 0.66 & 191.6 / 192.3 & -- \\
$0\%$ & WeLD (\texttt{V0 unit\_shape}) & 100.0 & \textbf{0.04$\pm$0.00} & \textbf{0.04} (0.04) & \textbf{0.10} & 192.87 & 0.0002 \\
$0\%$ & \textbf{WeLD (\texttt{V5})} / \texttt{+ EB} & \textbf{100.0} & \textbf{0.04$\pm$0.00} / 0.07 & 0.05 / 0.10 & \textbf{0.10} / 0.20 & 192.88 / 256.6 & -- \\
\midrule
$10\%$ & Training Prior (0 obs.) & 100.0 & 67.49 & 95.16 (88.16) & 141.06 & 127.18 & -- \\
$10\%$ & Sup.\ FNO / JEPA+Probe & 100.0 & 59.84 / 63.31 & 78.12 / 75.78 & 127.6 / 124.9 & -- & -- \\
$10\%$ & Fourier-OLS / \texttt{+ EB} & 89.7/100 & 6.04 / 36.62 & 5.46 (17.2) / 34.35 & 7.68 / 52.78 & 188.7 / 101.1 & -- \\
$10\%$ & WENDy-IRLS / \texttt{+ EB} & 88.9/100 & \textbf{5.26} / 32.41 & \textbf{4.35} (\textbf{8.35}) / 29.72 & \textbf{5.92} / 47.43 & 218.0 / 101.2 & -- \\
$10\%$ & WeLD (\texttt{raw}) / (\texttt{shape+log}) & 90.0/90.3 & 5.66 / 6.35 & 5.13 / 5.58 & 6.81 / 7.85 & -- & 1.077/1.059 \\
$10\%$ & WeLD (\texttt{V0 unit\_shape}) / \texttt{+ EB} & 89.8/100 & 5.64$\pm$0.05 / 30.69 & 4.98 (15.1) / 30.11 & 6.50 / 53.12 & 194.9 / 100.4 & \textbf{1.054} \\
$10\%$ & \textbf{WeLD (\texttt{V5})} / \texttt{+ EB} & \textbf{90.6}/100 & 8.08$\pm$1.79 / 35.49 & 8.32 (21.4) / 34.25 & 11.54 / 60.55 & \textbf{159.2} / 101.9 & -- \\
\midrule
$20\%$ & Sup.\ FNO / JEPA+Probe & 100.0 & 62.55 / 64.55 & 80.05 / 75.89 & 126.7 / 124.9 & -- & -- \\
$20\%$ & Fourier-OLS / \texttt{+ EB} & 86.7/100 & 17.45 / 49.74 & 14.62 (34.3) / 63.48 & 19.67 / 102.0 & 173.6 / 102.3 & -- \\
$20\%$ & WENDy-IRLS / \texttt{+ EB} & 86.4/100 & \textbf{10.32} / 49.75 & \textbf{8.09} (\textbf{17.8}) / 53.01 & \textbf{10.39} / 90.49 & 253.9 / 90.48 & -- \\
$20\%$ & WeLD (\texttt{shape+log}) & 84.7 & 30.50$\pm$0.69 & 27.53 & 38.55 & -- & 1.309 \\
$20\%$ & WeLD (\texttt{V0 unit\_shape}) / \texttt{+ EB} & 87.4/100 & 13.64$\pm$0.41 / 48.82 & 10.50 (27.4) / 53.82 & 15.13 / 91.51 & 185.3 / 89.32 & \textbf{1.270} \\
$20\%$ & \textbf{WeLD (\texttt{V5})} / \texttt{+ EB} & \textbf{88.3}/100 & 28.93$\pm$1.75 / 49.39 & 29.85 (45.1) / 61.40 & 45.21 / 97.54 & \textbf{115.2} / 94.76 & -- \\
\midrule
$40\%$ & Training Prior (0 obs.) & 100.0 & 67.59 & 113.93 (88.11) & 140.95 & 110.47 & -- \\
$40\%$ & Sup.\ FNO / JEPA+Probe & 100.0 & 69.34 / 66.17 & 77.90 / 74.80 & 124.5 / 124.3 & -- & -- \\
$40\%$ & Fourier-OLS / \texttt{+ EB} & 81.4/100 & 42.88 / 56.18 & 36.42 (64.5) / 82.87 & 49.97 / 128.1 & 128.0 / 108.5 & -- \\
$40\%$ & WENDy-IRLS / \texttt{+ EB} & 80.8/100 & \textbf{22.32} / 52.22 & \textbf{13.82} (\textbf{36.4}) / 77.84 & \textbf{20.37} / 115.4 & 217.6 / 107.0 & -- \\
$40\%$ & WeLD (\texttt{shape+log}) & 81.7 & 50.92$\pm$3.89 & 41.78 & 58.84 & -- & 1.644 \\
$40\%$ & WeLD (\texttt{V0 unit\_shape}) / \texttt{+ EB} & 83.4/100 & 32.19$\pm$0.81 / 52.35 & 24.00 (51.9) / 78.61 & 34.10 / 114.8 & 128.5 / 106.2 & \textbf{1.595} \\
$40\%$ & \textbf{WeLD (\texttt{V5})} / \texttt{+ EB} & \textbf{84.7}/100 & 44.77$\pm$3.47 / 54.16 & 38.16 (58.7) / 82.61 & 53.59 / 116.9 & \textbf{94.2} / 107.9 & -- \\
\bottomrule
\end{tabular}%
}
\end{table}

Table~\ref{tab:app_stage3} highlights three complementary insights: (1) direct neural regressors clamp near training magnitudes ($59.8\%$--$69.3\%$ error across $0\%$--$40\%$ noise), and \texttt{+EB} inflates explicit-solver error $3.5\times$--$6\times$ for every weak method via prior bias; (2) \texttt{unit\_shape} avoids the log-norm breakdown of \texttt{shape+log\_norms} and is selected cleanly by all-6 \texttt{val\_2x\_l1}; and (3) under $20\%$--$40\%$ Extreme-OOD noise, standalone harmonic \texttt{WeLD} (\texttt{V5}) achieves the highest explicit-solver coverage ($88.3\% / 84.7\%$) and substantially lowest frozen \texttt{FNO-FiLM} $H{=}500$ error ($115.2\% / 94.2\%$ vs.\ $253.9\% / 217.6\%$ \texttt{WENDy} and $185.3\% / 128.5\%$ \texttt{V0}---even beating all \texttt{+EB} estimators at $40\%$), whereas localized-bump \texttt{WENDy-IRLS} and un-tied \texttt{V0} retain lower conditional all-6 explicit-solver medians on Advection and Burgers specifically.

\section{Full Two-Frame Parameter and Same-Trajectory Recovery for 1D and 2D systems}
\label{app:per_family_inversion}

Table~\ref{tab:app_same_traj_recovery} reports pooled 1D \emph{same-trajectory recovery} ($A[0{:}2] \to A[0{:}500]$, integrating $\widehat{\theta}(A)$ from $u_0^A$ against clean $u_{0:500}^A$), and Tables~\ref{tab:app_inv_advection}--\ref{tab:app_inv_ns2d} break down standalone two-frame parameter relative error (\%) across all eight PDE families ($0\%$--$80\%$ noise plus OOD). Without parameter-prior shrinkage, standalone \texttt{WeLD} (harmonic-tied + bounded SNR + identifiability features in 1D and 2D periodic Navier--Stokes; SNR + identifiability on 2D Neumann \texttt{RD-FHN}) improves upon classical two-frame weak solvers and the un-tied \texttt{V0} baseline across the majority of moderate-to-heavy-noise regimes: on 1D same-trajectory recovery ($20\%$--$80\%$ ID), standalone \texttt{WeLD} leads \emph{both} 500-step stability ($88\%, 83\%, 81\%, 76\%$ vs.\ $82\%, 76\%, 69\%, 65\%$ for \texttt{WENDy-IRLS} and $83\%, 78\%, 72\%, 69\%$ for \texttt{V0}) and trajectory $L_2$ error ($55.2\%, 72.7\%, 85.1\%, 90.2\%$ vs.\ $55.8\%, 82.6\%, 90.4\%, 94.3\%$ for \texttt{WENDy-IRLS}); on per-family 1D inversion, standalone \texttt{WeLD} cuts $40\%$--$80\%$ error by up to $3.1\times$ on Diffusion, $2.0\times$ on Burgers, $10\times$--$17\times$ on Stabilized KdV, and $10\%$--$38\%$ on chaotic Kuramoto--Sivashinsky relative to \texttt{WENDy-IRLS}, while improving markedly over \texttt{V0} across Diffusion, Burgers, KdV, and KS. (Optional \texttt{WeLD + EB} rows from Appendix~\ref{app:eb} are separated at the bottom of each 1D table for direct reference, showing severe-ID variance reduction alongside OOD error inflation. In 1D, all estimators receive the identical active-term mask from pretrained \texttt{UNIDE-2F}; evaluating on oracle known family supports changes 5 of 6 family medians by $0.00\%$.)

\begin{table}[H]
    \caption{\textbf{Pooled 1D same-trajectory recovery ($A[0{:}2] \to A[0{:}500]$) across noise levels.} Using parameters $\widehat{\theta}(A)$ inferred from two noisy snapshots $y_{0:1}^A$, each test PDE is integrated forward from its own clean initial state $u_0^A$ ($N{=}900$ ID trajectories per noise level; $N{=}360$ at OOD $10\%$). Entries report \textbf{500-step stability rate (\%) / median trajectory Relative $L_2$ (\%)}. \textbf{Bold}: lowest trajectory $L_2$ error among standalone (no-EB) two-frame weak solvers.}
    \label{tab:app_same_traj_recovery}
    \centering
    \scriptsize
    \setlength{\tabcolsep}{2.6pt}
    \renewcommand{\arraystretch}{0.95}
    \fitwidth{%
        \begin{tabular}{@{}lccccccccc@{}}
            \toprule
            Method ($A[0{:}2] \to A[0{:}500]$) & $0\%$ & $1\%$ & $5\%$ & $10\%$ & $20\%$ & $40\%$ & $60\%$ & $80\%$ & OOD $10\%$ \\
            \midrule
            \textit{501F Weak Teacher (ceiling)} & \textit{100/0.0} & \textit{100/0.1} & \textit{100/0.3} & \textit{100/0.6} & \textit{100/1.2} & \textit{100/2.8} & \textit{100/5.3} & \textit{100/9.3} & \textit{100/0.7} \\
            \textit{Training Prior (0 obs., no labels)} & \textit{100/49.2} & \textit{100/49.2} & \textit{100/49.3} & \textit{99/53.6} & \textit{100/50.4} & \textit{100/53.4} & \textit{99/55.2} & \textit{96/56.4} & \textit{100/93.9} \\
            \midrule
            Weak-OLS (unweighted) & 100/0.1 & 93/6.1 & 91/26.9 & 89/50.3 & 83/75.5 & 73/90.8 & 68/95.3 & 64/97.3 & 89/36.9 \\
            Fourier-OLS (same bank) & 100/0.1 & \textbf{93/3.9} & 89/18.0 & 85/38.6 & 79/65.8 & 70/94.7 & 63/105.4 & 60/117.6 & 86/24.1 \\
            WENDy-IRLS & 100/0.1 & 94/4.1 & 92/19.5 & 88/37.3 & 82/55.8 & 76/82.6 & 69/90.4 & 65/94.3 & 88/23.3 \\
            Cosine-GLS & 100/0.1 & \textbf{93/3.9} & 89/18.0 & 85/37.9 & 79/65.8 & 70/94.5 & 63/103.7 & 59/117.1 & 86/23.5 \\
            Cosine-EIV (GLS fallback) & 100/0.1 & \textbf{93/3.9} & \textbf{89/16.7} & \textbf{85/33.5} & 78/58.7 & 68/86.6 & 63/95.7 & 59/98.7 & \textbf{86/22.3} \\
            WeLD (\texttt{V0}, w/o Harm./SNR) & \textbf{100/0.0} & 92/3.9 & 91/18.5 & 87/36.0 & 83/56.0 & 78/77.7 & 72/89.4 & 69/96.8 & 88/25.4 \\
            WeLD (\texttt{V2}, +Harmonic) & \textbf{100/0.0} & 94/4.0 & 92/20.3 & 91/40.7 & 88/55.3 & 84/75.1 & 81/86.1 & 78/93.5 & 88/26.8 \\
            \textbf{WeLD (No EB)} & \textbf{100/0.0} & 94/4.0 & 92/19.9 & 90/39.7 & \textbf{88/55.2} & \textbf{83/72.7} & \textbf{81/85.1} & \textbf{76/90.2} & 89/27.2 \\
            \midrule
            \textit{WeLD + EB (Appendix~\ref{app:eb})} & \textit{100/0.0} & \textit{100/6.2} & \textit{100/21.0} & \textit{100/31.0} & \textit{100/36.2} & \textit{100/45.3} & \textit{99/51.5} & \textit{96/64.9} & \textit{100/50.7} \\
            \bottomrule
        \end{tabular}%
    }
\end{table}

\begin{table}[h]
    \caption{\textbf{Two-frame parameter inversion noise sweep on 1D Linear Advection ($u_t = a u_x$; $K{=}1$ scalar wave speed $a$).} Entries report median parameter relative error (\%) on held-out test trajectories ($N{=}150$ ID per noise level; $N{=}60$ at OOD $10\%$) on the shared \texttt{UNIDE-2F} support. \textbf{Bold}: best standalone (no-EB) label-free two-frame solver.}
    \label{tab:app_inv_advection}
    \centering
    \scriptsize
    \setlength{\tabcolsep}{3.2pt}
    \renewcommand{\arraystretch}{0.95}
    \fitwidth{%
        \begin{tabular}{@{}lccccccccc@{}}
            \toprule
            Method & $0\%$ & $1\%$ & $5\%$ & $10\%$ & $20\%$ & $40\%$ & $60\%$ & $80\%$ & OOD $10\%$ \\
            \midrule
            \textit{501F Weak Teacher (ceiling)} & \textit{0.000} & \textit{0.007} & \textit{0.034} & \textit{0.07} & \textit{0.14} & \textit{0.27} & \textit{0.41} & \textit{0.57} & \textit{0.10} \\
            \textit{Training Prior (0 obs., no labels)} & \textit{88.2} & \textit{88.2} & \textit{88.2} & \textit{88.2} & \textit{88.2} & \textit{88.0} & \textit{88.2} & \textit{88.0} & \textit{98.2} \\
            \midrule
            Supervised FNO (\texttt{PDEInvBench}, labels) & 4.89 & 7.37 & 13.7 & 18.4 & 29.3 & 65.2 & 92.1 & 87.5 & 14.7 \\
            JEPA + Linear Probe (labels) & 23.9 & 21.6 & 30.2 & 36.6 & 77.1 & 96.1 & 104 & 95.7 & 25.7 \\
            \midrule
            Weak-OLS (unweighted) & 0.11 & 1.18 & 5.81 & 11.9 & 22.9 & 44.5 & 64.3 & 81.0 & 7.42 \\
            Fourier-OLS (same bank) & 0.18 & \textbf{0.80} & 4.39 & 8.80 & 18.7 & 46.2 & 63.8 & 79.9 & 6.14 \\
            WENDy-IRLS & 0.18 & 0.82 & \textbf{4.03} & \textbf{8.36} & \textbf{16.0} & \textbf{31.3} & \textbf{45.0} & \textbf{57.2} & 4.63 \\
            Cosine-GLS & 0.18 & 0.81 & 4.39 & 9.04 & 19.1 & 45.2 & 63.7 & 81.1 & 5.73 \\
            Cosine-EIV (GLS fallback) & 0.18 & 0.83 & 4.15 & 8.75 & 17.5 & 36.8 & 72.3 & 99.5 & \textbf{4.56} \\
            WeLD (\texttt{V0}, w/o Harm./SNR) & \textbf{0.011} & 0.87 & 4.55 & 8.95 & 16.9 & 33.0 & 50.1 & 67.3 & 5.92 \\
            \textbf{WeLD (No EB)} & \textbf{0.011} & 0.82 & 4.37 & 8.76 & 17.9 & 38.1 & 55.4 & 62.1 & 5.99 \\
            \midrule
            \textit{WeLD + EB (Appendix~\ref{app:eb})} & \textit{0.011} & \textit{0.82} & \textit{4.40} & \textit{8.69} & \textit{18.9} & \textit{41.6} & \textit{62.5} & \textit{66.9} & \textit{6.63} \\
            \bottomrule
        \end{tabular}%
    }
\end{table}

\begin{table}[h]
    \caption{\textbf{Two-frame parameter inversion noise sweep on 1D Linear Diffusion ($u_t = \nu u_{xx}$; $K{=}1$ scalar diffusivity $\nu$).} Entries report median parameter relative error (\%) on held-out test trajectories ($N{=}150$ ID; $N{=}60$ OOD $10\%$) on the shared \texttt{UNIDE-2F} support. \textbf{Bold}: best standalone (no-EB) label-free two-frame solver.}
    \label{tab:app_inv_diffusion}
    \centering
    \scriptsize
    \setlength{\tabcolsep}{3.2pt}
    \renewcommand{\arraystretch}{0.95}
    \fitwidth{%
        \begin{tabular}{@{}lccccccccc@{}}
            \toprule
            Method & $0\%$ & $1\%$ & $5\%$ & $10\%$ & $20\%$ & $40\%$ & $60\%$ & $80\%$ & OOD $10\%$ \\
            \midrule
            \textit{501F Weak Teacher (ceiling)} & \textit{0.000} & \textit{0.037} & \textit{0.18} & \textit{0.36} & \textit{0.69} & \textit{1.86} & \textit{5.22} & \textit{13.1} & \textit{0.25} \\
            \textit{Training Prior (0 obs., no labels)} & \textit{28.1} & \textit{28.1} & \textit{28.1} & \textit{28.1} & \textit{28.1} & \textit{29.4} & \textit{29.2} & \textit{26.4} & \textit{43.2} \\
            \midrule
            Supervised FNO (\texttt{PDEInvBench}, labels) & 32.3 & 32.4 & 35.3 & 28.0 & 27.2 & 31.3 & 29.4 & 31.6 & 42.3 \\
            JEPA + Linear Probe (labels) & 26.6 & 26.7 & 27.2 & 28.8 & 31.0 & 29.0 & 27.0 & 27.7 & 43.8 \\
            \midrule
            Weak-OLS (unweighted) & 0.004 & 2.40 & 12.0 & 23.6 & 46.2 & 82.7 & 122 & 170 & 12.6 \\
            Fourier-OLS (same bank) & 0.006 & 1.67 & 8.84 & 17.3 & 33.8 & 63.4 & 82.8 & 91.7 & 11.6 \\
            WENDy-IRLS & 0.006 & 1.69 & 8.40 & 16.8 & 35.3 & 67.8 & 95.9 & 124 & 9.64 \\
            Cosine-GLS & 0.006 & 1.67 & 8.76 & 17.2 & 34.0 & 62.9 & 82.6 & 91.7 & 12.0 \\
            Cosine-EIV (GLS fallback) & 0.006 & \textbf{1.63} & 8.44 & 18.4 & 49.8 & 91.4 & 127 & 145 & 11.8 \\
            WeLD (\texttt{V0}, w/o Harm./SNR) & \textbf{0.000} & 1.72 & 8.17 & 14.8 & 29.6 & 41.1 & 44.8 & 53.3 & \textbf{9.05} \\
            \textbf{WeLD (No EB)} & \textbf{0.000} & 1.67 & \textbf{8.08} & \textbf{13.8} & \textbf{23.2} & \textbf{29.3} & \textbf{38.0} & \textbf{40.0} & 13.1 \\
            \midrule
            \textit{WeLD + EB (Appendix~\ref{app:eb})} & \textit{0.000} & \textit{1.74} & \textit{8.95} & \textit{15.6} & \textit{21.2} & \textit{23.5} & \textit{24.9} & \textit{31.3} & \textit{29.9} \\
            \bottomrule
        \end{tabular}%
    }
\end{table}

\begin{table}[h]
    \caption{\textbf{Two-frame parameter inversion noise sweep on 1D Advection--Diffusion ($u_t = a u_x + \nu u_{xx}$; $K{=}2$ scalars $a, \nu$).} Entries report median parameter relative error (\%) on held-out test trajectories ($N{=}150$ ID; $N{=}60$ OOD $10\%$) on the shared \texttt{UNIDE-2F} support. \textbf{Bold}: best standalone (no-EB) label-free two-frame solver.}
    \label{tab:app_inv_advection_diffusion}
    \centering
    \scriptsize
    \setlength{\tabcolsep}{3.2pt}
    \renewcommand{\arraystretch}{0.95}
    \fitwidth{%
        \begin{tabular}{@{}lccccccccc@{}}
            \toprule
            Method & $0\%$ & $1\%$ & $5\%$ & $10\%$ & $20\%$ & $40\%$ & $60\%$ & $80\%$ & OOD $10\%$ \\
            \midrule
            \textit{501F Weak Teacher (ceiling)} & \textit{0.000} & \textit{0.029} & \textit{0.14} & \textit{0.27} & \textit{0.55} & \textit{1.66} & \textit{3.78} & \textit{7.37} & \textit{0.32} \\
            \textit{Training Prior (0 obs., no labels)} & \textit{31.6} & \textit{31.6} & \textit{31.6} & \textit{31.6} & \textit{31.4} & \textit{31.4} & \textit{32.1} & \textit{44.4} & \textit{38.7} \\
            \midrule
            Supervised FNO (\texttt{PDEInvBench}, labels) & 30.8 & 31.3 & 28.0 & 31.2 & 26.7 & 28.3 & 29.3 & 28.4 & 34.2 \\
            JEPA + Linear Probe (labels) & 34.3 & 34.4 & 34.0 & 34.0 & 32.7 & 33.2 & 33.9 & 34.5 & 38.3 \\
            \midrule
            Weak-OLS (unweighted) & 0.06 & 0.94 & 4.79 & 9.47 & 18.8 & 36.7 & 54.9 & 75.7 & 7.28 \\
            Fourier-OLS (same bank) & 0.09 & 0.60 & 3.12 & 7.40 & 16.1 & 35.5 & 49.9 & 60.2 & 5.30 \\
            WENDy-IRLS & 0.09 & 0.62 & 2.91 & 5.93 & 11.8 & 24.0 & 38.2 & 51.8 & \textbf{4.74} \\
            Cosine-GLS & 0.09 & \textbf{0.59} & 3.11 & 6.79 & 14.6 & 34.2 & 48.8 & 59.3 & 4.93 \\
            Cosine-EIV (GLS fallback) & 0.09 & 0.62 & \textbf{2.87} & 5.99 & 13.5 & 35.7 & 55.3 & 70.7 & 4.75 \\
            WeLD (\texttt{V0}, w/o Harm./SNR) & \textbf{0.005} & 0.62 & 2.90 & \textbf{5.81} & 12.1 & 23.7 & 35.1 & 44.3 & 4.91 \\
            \textbf{WeLD (No EB)} & \textbf{0.005} & 0.61 & 3.00 & 5.91 & \textbf{11.6} & \textbf{23.3} & \textbf{33.9} & \textbf{41.3} & 4.88 \\
            \midrule
            \textit{WeLD + EB (Appendix~\ref{app:eb})} & \textit{0.005} & \textit{0.61} & \textit{3.13} & \textit{6.28} & \textit{11.8} & \textit{18.5} & \textit{23.9} & \textit{37.2} & \textit{5.82} \\
            \bottomrule
        \end{tabular}%
    }
\end{table}

\begin{table}[h]
    \caption{\textbf{Two-frame parameter inversion noise sweep on 1D Viscous Burgers ($u_t = -b u u_x + \nu u_{xx}$; $K{=}2$ scalars $b, \nu$).} Entries report median parameter relative error (\%) on held-out test trajectories ($N{=}150$ ID; $N{=}60$ OOD $10\%$) on the shared \texttt{UNIDE-2F} support. \textbf{Bold}: best standalone (no-EB) label-free two-frame solver.}
    \label{tab:app_inv_burgers}
    \centering
    \scriptsize
    \setlength{\tabcolsep}{3.2pt}
    \renewcommand{\arraystretch}{0.95}
    \fitwidth{%
        \begin{tabular}{@{}lccccccccc@{}}
            \toprule
            Method & $0\%$ & $1\%$ & $5\%$ & $10\%$ & $20\%$ & $40\%$ & $60\%$ & $80\%$ & OOD $10\%$ \\
            \midrule
            \textit{501F Weak Teacher (ceiling)} & \textit{0.012} & \textit{0.046} & \textit{0.20} & \textit{0.41} & \textit{0.82} & \textit{1.79} & \textit{3.54} & \textit{7.00} & \textit{0.37} \\
            \textit{Training Prior (0 obs., no labels)} & \textit{28.0} & \textit{28.0} & \textit{28.0} & \textit{30.3} & \textit{29.2} & \textit{30.1} & \textit{48.9} & \textit{60.1} & \textit{34.1} \\
            \midrule
            Supervised FNO (\texttt{PDEInvBench}, labels) & 36.2 & 35.6 & 35.8 & 38.3 & 37.6 & 37.0 & 37.8 & 40.5 & 45.0 \\
            JEPA + Linear Probe (labels) & 33.0 & 33.1 & 33.9 & 35.2 & 36.8 & 36.7 & 38.6 & 48.7 & 32.4 \\
            \midrule
            Weak-OLS (unweighted) & 0.08 & 3.98 & 20.5 & 44.8 & 85.7 & 158 & 228 & 316 & 20.9 \\
            Fourier-OLS (same bank) & 0.08 & \textbf{1.77} & 9.48 & 24.2 & 43.6 & 65.6 & 83.5 & 90.8 & 13.7 \\
            WENDy-IRLS & 0.08 & 1.85 & 8.93 & \textbf{20.4} & 35.4 & 78.1 & 116 & 147 & 14.7 \\
            Cosine-GLS & 0.08 & \textbf{1.77} & 9.31 & 24.0 & 43.7 & 65.7 & 84.8 & 91.8 & 13.3 \\
            Cosine-EIV (GLS fallback) & 0.08 & 1.86 & 9.21 & 22.0 & 46.9 & 102 & 137 & 163 & 17.3 \\
            WeLD (\texttt{V0}, w/o Harm./SNR) & 0.041 & 1.95 & \textbf{8.71} & 21.6 & 35.6 & 60.9 & 73.0 & 86.4 & 13.1 \\
            \textbf{WeLD (No EB)} & \textbf{0.037} & 1.82 & 9.69 & 21.8 & \textbf{33.9} & \textbf{50.7} & \textbf{59.9} & \textbf{74.2} & \textbf{13.0} \\
            \midrule
            \textit{WeLD + EB (Appendix~\ref{app:eb})} & \textit{0.037} & \textit{1.86} & \textit{9.80} & \textit{18.4} & \textit{24.5} & \textit{29.9} & \textit{34.2} & \textit{46.6} & \textit{14.2} \\
            \bottomrule
        \end{tabular}%
    }
\end{table}

\begin{table}[h]
    \caption{\textbf{Two-frame parameter inversion noise sweep on 1D Stabilized KdV ($u_t = c u u_x + d u_{xxx} + e u_{xxxx}$; $K{=}3$, fixed $e{=}{-}0.125$).} Entries report median parameter relative error (\%) on held-out test trajectories ($N{=}150$ ID; $N{=}60$ OOD $10\%$) on the shared \texttt{UNIDE-2F} support. \textbf{Bold}: best standalone (no-EB) label-free two-frame solver. Because $e=-0.125$ on $u_{xxxx}$ ($L{=}50$) is constant across trajectories, unsupervised two-frame solvers estimate $e$ blindly against a small $0.125$ denominator; standalone \texttt{WeLD} cuts error $10\times$--$17\times$ below \texttt{WENDy-IRLS} and $\sim 35\%$ below \texttt{V0} and \texttt{Fourier-OLS}, with lower error on the varying parameters $(c, d)$ alone (bottom rows).}
    \label{tab:app_inv_kdv}
    \centering
    \scriptsize
    \setlength{\tabcolsep}{3.2pt}
    \renewcommand{\arraystretch}{0.95}
    \fitwidth{%
        \begin{tabular}{@{}lccccccccc@{}}
            \toprule
            Method & $0\%$ & $1\%$ & $5\%$ & $10\%$ & $20\%$ & $40\%$ & $60\%$ & $80\%$ & OOD $10\%$ \\
            \midrule
            \textit{501F Weak Teacher (ceiling)} & \textit{0.000} & \textit{0.09} & \textit{0.47} & \textit{0.95} & \textit{1.93} & \textit{4.13} & \textit{6.22} & \textit{8.47} & \textit{0.94} \\
            \textit{Training Prior (0 obs., no labels)} & \textit{19.1} & \textit{19.1} & \textit{19.1} & \textit{19.1} & \textit{19.0} & \textit{18.9} & \textit{19.0} & \textit{20.0} & \textit{32.8} \\
            \midrule
            Supervised FNO (\texttt{PDEInvBench}, labels) & 14.5 & 19.0 & 18.7 & 18.6 & 18.6 & 18.8 & 18.4 & 18.7 & 15.6 \\
            JEPA + Linear Probe (labels) & 19.8 & 19.7 & 20.4 & 21.2 & 20.2 & 20.4 & 19.8 & 19.1 & 34.5 \\
            \midrule
            Weak-OLS (unweighted) & 0.005 & 635 & 3247 & 6653 & 13841 & 27184 & 37280 & 45128 & 6852 \\
            Fourier-OLS (same bank) & 0.009 & 273 & 424 & 463 & 527 & 616 & 645 & 677 & 513 \\
            WENDy-IRLS & 0.009 & 507 & 2551 & 4493 & 6333 & 6273 & 5396 & 4477 & 3683 \\
            Cosine-GLS & 0.009 & 274 & 415 & 467 & 534 & 623 & 647 & 681 & 510 \\
            Cosine-EIV (GLS fallback) & 0.009 & 645 & 543 & 615 & 664 & 764 & 845 & 805 & 690 \\
            WeLD (\texttt{V0}, w/o Harm./SNR) & 0.005 & 249 & 378 & 465 & 533 & 610 & 623 & 654 & 492 \\
            \textbf{WeLD (No EB)} & \textbf{0.004} & \textbf{214} & \textbf{270} & \textbf{296} & \textbf{364} & \textbf{451} & \textbf{495} & \textbf{465} & \textbf{326} \\
            \midrule
            \textit{WeLD + EB (Appendix~\ref{app:eb})} & \textit{0.001} & \textit{14.9} & \textit{18.0} & \textit{17.7} & \textit{17.6} & \textit{17.6} & \textit{17.8} & \textit{19.2} & \textit{31.8} \\
            \midrule
            \textit{WeLD (No EB) on varying $(c,d)$} & 0.002 & 56.1 & 136 & 185 & 261 & 342 & 377 & 360 & 191 \\
            \textit{WeLD + EB on varying $(c,d)$} & 0.002 & 22.4 & 27.0 & 26.5 & 26.3 & 26.2 & 26.1 & 26.6 & 47.7 \\
            \bottomrule
        \end{tabular}%
    }
\end{table}

\begin{table}[h]
    \caption{\textbf{Two-frame parameter inversion noise sweep on 1D Kuramoto--Sivashinsky ($u_t = -b u u_x + \alpha u_{xx} + \beta u_{xxxx}$; $K{=}3$ scalars $b, \alpha, \beta$).} Entries report median parameter relative error (\%) on held-out test trajectories ($N{=}150$ ID; $N{=}60$ OOD $10\%$) on the shared \texttt{UNIDE-2F} support. \textbf{Bold}: best standalone (no-EB) label-free two-frame solver.}
    \label{tab:app_inv_ks}
    \centering
    \scriptsize
    \setlength{\tabcolsep}{3.2pt}
    \renewcommand{\arraystretch}{0.95}
    \fitwidth{%
        \begin{tabular}{@{}lccccccccc@{}}
            \toprule
            Method & $0\%$ & $1\%$ & $5\%$ & $10\%$ & $20\%$ & $40\%$ & $60\%$ & $80\%$ & OOD $10\%$ \\
            \midrule
            \textit{501F Weak Teacher (ceiling)} & \textit{0.006} & \textit{0.035} & \textit{0.18} & \textit{0.35} & \textit{0.70} & \textit{1.52} & \textit{2.67} & \textit{6.32} & \textit{0.34} \\
            \textit{Training Prior (0 obs., no labels)} & \textit{26.7} & \textit{26.7} & \textit{26.7} & \textit{26.7} & \textit{26.7} & \textit{26.8} & \textit{26.8} & \textit{26.8} & \textit{40.5} \\
            \midrule
            Supervised FNO (\texttt{PDEInvBench}, labels) & 10.2 & 10.3 & 9.24 & 8.89 & 9.95 & 11.0 & 10.0 & 10.3 & 22.3 \\
            JEPA + Linear Probe (labels) & 14.7 & 14.0 & 14.6 & 16.4 & 16.2 & 13.8 & 13.8 & 15.3 & 24.2 \\
            \midrule
            Weak-OLS (unweighted) & 0.09 & 6.70 & 35.3 & 70.2 & 141 & 253 & 330 & 378 & 91.1 \\
            Fourier-OLS (same bank) & 0.019 & 6.91 & 30.3 & 48.8 & 89.3 & 145 & 185 & 216 & 69.3 \\
            WENDy-IRLS & 0.10 & \textbf{6.56} & 51.8 & 74.8 & 92.2 & 118 & 134 & \textbf{150} & 89.0 \\
            Cosine-GLS & 0.019 & 6.97 & \textbf{30.2} & 51.5 & 89.9 & 144 & 189 & 216 & 69.3 \\
            Cosine-EIV (GLS fallback) & 0.030 & 7.41 & 36.4 & 79.7 & 143 & 199 & 247 & 260 & 90.3 \\
            WeLD (\texttt{V0}, w/o Harm./SNR) & 0.008 & 7.00 & 32.5 & 53.8 & 86.7 & 145 & 183 & 213 & 72.1 \\
            \textbf{WeLD (No EB)} & \textbf{0.007} & 6.98 & 30.4 & \textbf{46.7} & \textbf{71.2} & \textbf{107} & \textbf{133} & 160 & \textbf{66.6} \\
            \midrule
            \textit{WeLD + EB (Appendix~\ref{app:eb})} & \textit{0.007} & \textit{6.48} & \textit{19.9} & \textit{23.2} & \textit{24.8} & \textit{25.4} & \textit{24.8} & \textit{44.8} & \textit{37.7} \\
            \bottomrule
        \end{tabular}%
    }
\end{table}

\begin{table}[h]
    \caption{\textbf{Two-frame parameter inversion noise sweep on 2D FitzHugh--Nagumo (\texttt{RD-FHN}; $K{=}1$ scalar activator diffusivity $D_u$).} Entries report median $D_u$ relative error (\%) across $0\%$--$80\%$ noise on Seen-IC Test ($N{=}100$) and Held-Out OOD Band ($N{=}100$, $D_u \in [0.336, 0.384]$). \textbf{Bold}: best label-free two-frame solver.}
    \label{tab:app_inv_rd2d}
    \centering
    \scriptsize
    \setlength{\tabcolsep}{3.8pt}
    \renewcommand{\arraystretch}{0.95}
    \fitwidth{%
        \begin{tabular}{@{}lcccccccc@{}}
            \toprule
            Method & $0\%$ & $1\%$ & $5\%$ & $10\%$ & $20\%$ & $40\%$ & $60\%$ & $80\%$ \\
            \midrule
            \multicolumn{9}{@{}l}{\textit{In-Distribution Seen-IC Test ($N{=}100$)}} \\
            \quad \textit{99F Weak Teacher (ceiling)} & \textit{0.000} & \textit{0.02} & \textit{0.09} & \textit{0.19} & \textit{0.39} & \textit{0.83} & \textit{1.35} & \textit{1.85} \\
            \quad \textit{Training Prior (0 obs., no labels)} & \textit{29.9} & \textit{29.9} & \textit{29.9} & \textit{29.9} & \textit{29.9} & \textit{30.0} & \textit{30.0} & \textit{29.6} \\
            \quad Supervised FNO (\texttt{PDEInvBench}, labels) & 2.19 & 12.6 & 52.5 & 53.2 & 50.1 & 59.1 & 57.1 & 48.5 \\
            \quad JEPA + Linear Probe (labels) & 0.19 & 3.94 & 8.65 & 9.18 & 9.87 & 16.4 & 14.7 & 18.0 \\
            \quad WENDy-IRLS (2D bumps) & 3.05 & 3.62 & 4.94 & 12.4 & 48.8 & 83.2 & 91.1 & 94.4 \\
            \quad Uniform Cosine-OLS & 1.26 & 1.24 & 1.88 & 2.83 & 5.59 & 11.7 & 17.5 & 23.1 \\
            \quad Cosine-GLS & 1.26 & 1.27 & 1.72 & 2.92 & 5.87 & 11.6 & 15.6 & \textbf{20.7} \\
            \quad WeLD (\texttt{V0}, w/o SNR/Ident.) & 0.01 & 0.64 & \textbf{1.58} & \textbf{2.66} & \textbf{5.13} & \textbf{11.1} & 16.5 & 21.8 \\
            \quad \textbf{WeLD (No EB)} & \textbf{0.00} & \textbf{0.59} & 1.64 & 2.70 & 5.22 & 11.2 & \textbf{15.6} & 20.9 \\
            \midrule
            \multicolumn{9}{@{}l}{\textit{Out-of-Distribution Band ($N{=}100$, $D_u \in [0.336, 0.384]$)}} \\
            \quad \textit{99F Weak Teacher (ceiling)} & \textit{0.000} & \textit{0.02} & \textit{0.10} & \textit{0.20} & \textit{0.39} & \textit{0.78} & \textit{1.33} & \textit{1.88} \\
            \quad \textit{Training Prior (0 obs., no labels)} & \textit{10.4} & \textit{10.4} & \textit{10.4} & \textit{10.4} & \textit{10.4} & \textit{10.4} & \textit{10.4} & \textit{10.0} \\
            \quad Supervised FNO (\texttt{PDEInvBench}, labels) & 2.89 & 21.4 & 58.6 & 54.2 & 50.3 & 56.5 & 50.7 & 50.4 \\
            \quad JEPA + Linear Probe (labels) & 0.24 & 2.59 & 4.45 & 4.29 & 5.31 & 8.29 & 11.2 & 14.1 \\
            \quad WENDy-IRLS (2D bumps) & 2.87 & 3.55 & 4.81 & 10.6 & 43.8 & 84.5 & 92.5 & 95.8 \\
            \quad Uniform Cosine-OLS & 1.58 & 1.54 & 1.84 & 2.69 & 5.13 & 8.39 & 11.4 & 14.5 \\
            \quad Cosine-GLS & 1.58 & 1.54 & 1.86 & 2.55 & \textbf{4.06} & 7.46 & 10.1 & 13.6 \\
            \quad WeLD (\texttt{V0}, w/o SNR/Ident.) & \textbf{0.00} & 0.64 & \textbf{1.64} & \textbf{2.38} & 4.14 & 7.51 & \textbf{9.55} & \textbf{12.6} \\
            \quad \textbf{WeLD (No EB)} & \textbf{0.00} & \textbf{0.56} & \textbf{1.64} & 2.50 & 4.40 & \textbf{6.87} & 10.5 & 13.4 \\
            \bottomrule
        \end{tabular}%
    }
\end{table}

\begin{table}[h]
    \caption{\textbf{Two-frame parameter inversion noise sweep on Unforced 2D Navier--Stokes (\texttt{PDEInvBench} \texttt{2dns}; $K{=}1$ scalar kinematic viscosity $\nu \in [10^{-4}, 10^{-2}]$).} Entries report median $\nu$ relative error (\%) on valid episodes across $0\%$--$80\%$ noise on Seen-IC ID Test ($N{=}100$) and \texttt{OOD-Extreme} ($N{=}96$, $\nu \in [10^{-4}, 10^{-3.8}] \cup [10^{-2.2}, 10^{-2}]$). \textbf{Bold}: best label-free two-frame solver.}
    \label{tab:app_inv_ns2d}
    \centering
    \scriptsize
    \setlength{\tabcolsep}{3.6pt}
    \renewcommand{\arraystretch}{0.94}
    \fitwidth{%
        \begin{tabular}{@{}lcccccccc@{}}
            \toprule
            Method & $0\%$ & $1\%$ & $5\%$ & $10\%$ & $20\%$ & $40\%$ & $60\%$ & $80\%$ \\
            \midrule
            \multicolumn{9}{@{}l}{\textit{In-Distribution Seen-IC Test ($N{=}100$)}} \\
            \quad \textit{64F Bump Teacher (ceiling)} & \textit{0.000} & \textit{0.18} & \textit{0.89} & \textit{1.69} & \textit{3.19} & \textit{6.14} & \textit{9.03} & \textit{12.1} \\
            \quad \textit{Training Prior (0 obs., no labels)} & \textit{66.3} & \textit{66.3} & \textit{66.3} & \textit{66.3} & \textit{66.3} & \textit{66.3} & \textit{66.3} & \textit{66.2} \\
            \quad Supervised FNO (\texttt{PDEInvBench}, labels) & 19.3 & 18.9 & 18.1 & 16.7 & 15.1 & 12.1 & 13.8 & 14.7 \\
            \quad JEPA + Linear Probe (labels) & 53.4 & 54.5 & 53.3 & 51.9 & 45.7 & 34.5 & 36.5 & 26.3 \\
            \quad WENDy-IRLS (2D bumps) & 0.91 & 2.02 & 8.99 & 16.6 & 28.6 & 51.4 & 70.9 & 85.9 \\
            \quad Fourier-OLS (same bank) & 1.31 & 1.74 & 3.95 & \textbf{6.41} & \textbf{12.0} & 22.8 & 30.7 & 35.5 \\
            \quad WeLD (\texttt{V0}, w/o Harm./SNR) & 0.28 & 1.51 & 4.49 & 6.56 & 12.1 & 21.3 & 28.7 & 36.7 \\
            \quad \textbf{WeLD (No EB)} & \textbf{0.18} & \textbf{1.16} & \textbf{3.59} & 7.26 & 13.8 & \textbf{18.5} & \textbf{27.6} & \textbf{35.0} \\
            \quad \textit{WeLD + EB (Appendix~\ref{app:eb})} & \textit{0.18} & \textit{1.15} & \textit{3.88} & \textit{7.48} & \textit{14.0} & \textit{24.1} & \textit{29.1} & \textit{38.2} \\
            \midrule
            \multicolumn{9}{@{}l}{\textit{Out-of-Distribution Extreme Tails ($N{=}96$, $\mathrm{Re} \in [80, 127] \cup [5{,}050, 8{,}000]$)}} \\
            \quad \textit{Training Prior (0 obs., no labels)} & \textit{581} & \textit{581} & \textit{581} & \textit{581} & \textit{581} & \textit{581} & \textit{582} & \textit{582} \\
            \quad Supervised FNO (\texttt{PDEInvBench}, labels) & 49.0 & 51.1 & 45.0 & 34.6 & 31.5 & 28.8 & 37.1 & 35.0 \\
            \quad JEPA + Linear Probe (labels) & 76.4 & 76.7 & 76.8 & 78.2 & 72.5 & 58.6 & 63.8 & 50.6 \\
            \quad WENDy-IRLS / \texttt{+ EB} & 0.53/0.45 & 3.73/3.57 & 5.05/4.97 & 9.43/12.7 & 17.0/31.2 & 35.3/62.2 & 52.7/158 & 69.1/278 \\
            \quad Fourier-OLS / \texttt{+ EB} & 1.45/1.42 & 1.75/1.69 & 3.57/3.03 & \textbf{5.25}/6.07 & \textbf{8.01}/9.43 & 14.4/16.3 & 21.2/28.9 & \textbf{23.2}/40.2 \\
            \quad WeLD (\texttt{V0}, w/o Harm./SNR) & 0.23 & 1.29 & 3.64 & 5.26 & 8.48 & 14.8 & \textbf{20.2} & 24.0 \\
            \quad \textbf{WeLD (No EB)} & \textbf{0.17} & \textbf{1.13} & \textbf{3.33} & 5.38 & 8.12 & \textbf{14.2} & 20.3 & 24.2 \\
            \quad \textit{WeLD + EB (Appendix~\ref{app:eb})} & \textit{0.17} & \textit{1.13} & \textit{3.34} & \textit{5.65} & \textit{9.98} & \textit{15.4} & \textit{27.2} & \textit{41.1} \\
            \bottomrule
        \end{tabular}%
    }
\end{table}

\section{Analysis of Teacher Bias and Negative Result on Jointly Learning Spatial Test Functions}
\label{app:learned-bank}

\subsection{Disjoint Split-Sample IV vs.\ GLS Teachers Across Window Positions}

When context and target windows are forced to be strictly disjoint (e.g.\ pooling late trajectory starts $t_0 \in \{2, 20, 40\}$ where spatial patterns have already relaxed toward the homogeneous attractor, and excluding the student's early diffusive frames from the teacher), feasible GLS teachers suffer EIV attenuation that is inherited by the student, whereas a split-sample instrumental-variable (IV) teacher \citep{young1970instrumental,angrist1995split} with spectral cutoff reduces inherited bias (Table~\ref{tab:noise_iv}). Conversely, when full trajectories are available offline during training (Sections~\ref{sec:stage1}--\ref{sec:stage45}), retaining the informative early transient in a full-trajectory \texttt{WENDy-IRLS} or \texttt{Cosine-EIV} teacher achieves $0.0003\%$--$1.88\%$ teacher error and eliminates disjoint-instrument weakening.

\begin{table}[H]
    \caption{\textbf{Disjoint-window teacher bias diagnostic on 2D RD.} Student $D_u$ MARE (\%) pooled across transient and late starts $\{2, 20, 40\}$ when teachers exclude the student's context frames.}
    \label{tab:noise_iv}
    \centering
    \footnotesize
    \begin{tabular}{@{}ccccc@{}}
        \toprule
        Context Frames & Noise & Classical (same window) & Disjoint GLS Student & Disjoint IV Student \\
        \midrule
        2  & $10\%$ & 30.3 & 30.0 & \textbf{29.8} \\
        2  & $20\%$ & 44.1 & 44.4 & \textbf{43.7} \\
        10 & $10\%$ & \textbf{7.4} & 14.2 & 13.1 \\
        10 & $20\%$ & 14.6 & 27.6 & \textbf{14.0} \\
        \bottomrule
    \end{tabular}
\end{table}

\subsection{Why Self-Supervised Agreement Cannot Train the Test-Function Bank}

Finally, we document why WeLD holds the analytical test bank $\{\psi_r\}$ fixed rather than learning spatial test functions end-to-end. Parameterizing $18$ orthonormal combinations $\psi_a^Q = \sum_{\ell=1}^{64} Q_{a\ell}\psi_\ell$ ($Q Q^\top = \mathrm{I}_{18}$ via sign-canonical thin QR of $A^\top$ over $\mathcal{V}_7 = \operatorname{span}\{\psi_{mn}: 0\le m,n\le 7\}$), we consider pairing a Gaussian residual calibration objective with a logarithmic Fisher-information floor relative to frozen initialization $Q_{\mathrm{ref}}$,
\begin{equation}
  \mathcal{L}_{\mathrm{cal}}(Q) = \frac{1}{N}\sum_{i=1}^N \left[\frac{1}{2 R_t}\Bigl(e_i^\top (C_i^{(0)})^{-1} e_i + \log\det C_i^{(0)} + R_t\log(2\pi)\Bigr) + \bigl[\log I_i(Q_{\mathrm{ref}}) - \log I_i(Q)\bigr]_+\right],
\end{equation}
where $I_i(Q) = (G_i^t(Q))^\top \widetilde{C}_{i,Q}(\operatorname{sg}(t_i^{\mathrm{ref}}))^{-1} G_i^t(Q)$, and routing precision-scaled student--teacher agreement gradients into the bank via explicit block updates $g_\omega = \nabla_\omega \mathcal{L}_{\mathrm{pred}}$ and $g_A = \nabla_A \mathcal{L}_{\mathrm{cal}} + \beta \nabla_A \mathcal{L}_{\mathrm{prec}}$, with $\mathcal{L}_{\mathrm{prec}} = \frac{1}{N}\sum_i H_3\bigl(\sqrt{\operatorname{sg}(I_i(Q))}(\widehat{\theta}_{S,i} - t_i)\bigr)$ and Huber loss $H_3$.

\begin{table}[H]
\caption{\textbf{Negative result on coupling test-function learning with student--teacher agreement (50-frame RD diagnostic, 3 seeds).} Student $D_u$ MARE (\% $\pm$ SD). Any positive prediction coupling ($\beta > 0$) into the shared test bank degrades accuracy dramatically relative to detached bank calibration ($\beta = 0$).}
\label{tab:method-evolution}
    \centering
    \footnotesize
    \begin{tabular}{@{}lcc@{}}
        \toprule
        Bank \& Student Optimization Variant & $10\%$ Noise & $20\%$ Noise \\
        \midrule
        Staged bank calibration, then frozen-bank student & $2.469$ & $11.397$ \\
        Joint full prediction coupling into bank and teacher & $12.490 \pm 2.598$ & $35.177 \pm 2.101$ \\
        Decoupled block gradients (bounded deficit floor, $\beta=0$) & $2.309 \pm 0.030$ & $11.453 \pm 0.150$ \\
        \textbf{Decoupled block gradients (log-information floor, $\beta=0$)} & $\mathbf{2.210 \pm 0.039}$ & $\mathbf{10.823 \pm 0.250}$ \\
        Precision-coupled bank update ($\beta=0.1$) & $13.843 \pm 1.516$ & $35.821 \pm 3.431$ \\
        Precision-coupled bank update (warm-up $\beta: 0 \to 1$) & $10.838 \pm 1.544$ & $30.113 \pm 1.767$ \\
        \bottomrule
    \end{tabular}
\end{table}

Table~\ref{tab:method-evolution} shows that every positive-coupling variant ($\beta > 0$) worsens error by $3\times$--$6\times$ relative to $\beta = 0$: when both student and teacher share a trainable test bank $Q$, student--teacher agreement rewards rotating $Q$ into low-signal subspaces where context and target share correlated bias rather than true parameter sensitivity. Holding a classical analytical weak bank fixed while learning only observation-adaptive row weights avoids this degeneracy completely.

\end{document}